\documentclass[10pt,twocolumn,letterpaper]{article}

\usepackage[pagenumbers]{cvpr}

\usepackage{cuted} 

\usepackage{currfile} 

\usepackage{caption} 
\usepackage[OT1]{fontenc}
\usepackage{microtype}
\usepackage{multirow}
\usepackage{amsthm}
\newtheorem{proposition}{Proposition}

\newcommand{\crossexam}{CrossExam\xspace}
\newcommand{\sustain}{Sustain\xspace}
\newcommand{\recusal}{Recusal\xspace}
\newcommand{\quadacc}{Quad accuracy\xspace}

\newcommand{\ev}{C}                 
\newcommand{\pref}{B}               
\newcommand{\ipref}{A}              
\newcommand{\absB}{|\pref|}
\newcommand{\absA}{|\ipref|}

\newcommand{\vtok}{\mathcal{V}}     
\newcommand{\rtok}{\mathcal{R}}     
\newcommand{\ctok}{\mathcal{C}}     
\newcommand{\ttok}{\mathcal{T}_{\mathrm{post}}}  
\newcommand{\vpos}{\tau}            

\newcommand{\para}[1]{\vspace{0.25em}\noindent\textbf{#1}}

\definecolor{cvprblue}{rgb}{0.21,0.49,0.74}
\usepackage[pagebackref,breaklinks,colorlinks,allcolors=cvprblue]{hyperref}

\makeatletter
\def\cvprsect#1{\cvprsection[#1]{\texorpdfstring{\hskip -1em.~}{}#1}}
\def\cvprsubsect#1{\cvprsubsection[#1]{\texorpdfstring{\hskip -1em.~}{}#1}}
\makeatother

\AddToShipoutPicture*{\AtTextUpperLeft{\put(0,\LenToUnit{1cm}){\parbox{\textwidth}{\centering\footnotesize
  This work has been submitted to the IEEE for possible publication.\\
  Copyright may be transferred without notice, after which this version may no longer be accessible.}}}}

\title{Seen but Overruled: Why Multimodal LLM Judges Miss Visual Errors\\and What Repairs Them}

\author{Shuyang Hou$^{1}$ \qquad Xuan Qi$^{1}$ \qquad Ting Ye$^{2\dagger}$ \qquad Simon Shaolei Du$^{1\dagger}$\\
$^{1}$Paul G. Allen School of Computer Science \& Engineering, University of Washington\\
$^{2}$Department of Biostatistics, University of Washington\\
{\small $^{\dagger}$Corresponding authors}
}

\begin{document}
\addtocontents{toc}{\protect\setcounter{tocdepth}{0}}

\maketitle
\begin{strip}
\centering
\includegraphics[width=\textwidth]{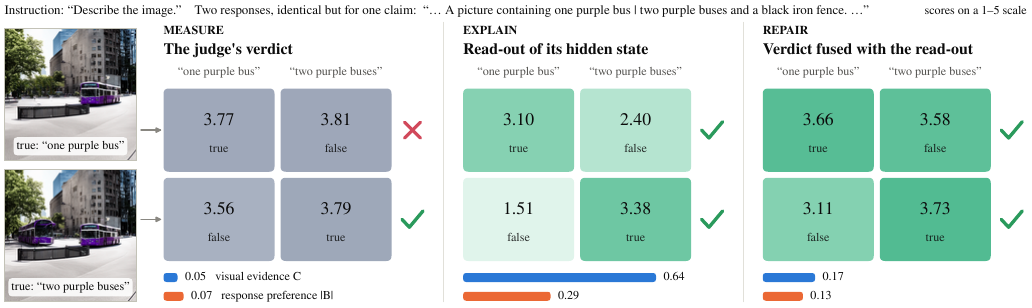}
\captionsetup{hypcap=false}
\captionof{figure}{\textbf{Seen but overruled.}
A \crossexam quadruple: two paired images (rows) and two responses that differ only in the claim (columns), each true of one image.
\emph{Measure:} one of the judge, LLaVA-OneVision-7B, scores the false response above the true one for the first image.
\emph{Explain:} a linear read-out of its own hidden state orders both rows correctly.
\emph{Repair:} fusing the read-out with the score repairs the verdict.
Bars: the visual evidence $\ev$ and the response preference $\absB$ of each score matrix; a quadruple can be judged correctly only if $\ev$ exceeds $\absB$ (See Section \ref{sec:crossexam} in detail).}
\captionsetup{hypcap=true}
\label{fig:\currfilebase}%
\end{strip}

\begin{abstract}
Multimodal LLM (MLLM) is widely used to judge model outputs and supply training rewards, yet it's known that they often reward fluent responses which actually contradict the image.
Is such a judge blind to the contradiction, or does it see it while rule against it anyway?
We answer this question in three steps.
\emph{\textbf{Measurement} (Sec.\ref{sec:crossexam}):} \crossexam, 5{,}713 quadruples, crosses two paired images with two responses, each true of exactly one image, thus a correct verdict must follow the image and a judge's scores can be split into visual evidence and a preference for one response. We tested on both open and closed source models which misjudge 37--84\% of the quadruples, and in most of these the evidence has the right sign but a preference matches or outweighs it.
\emph{\textbf{Explanation} (Sec.\ref{sec:mechanism}):} in every open source judge a linear probe of the hidden state ranks the quadruples correctly more often than the judge's own verdict, by 6 to 41 points, and activation patching traces the image to the verdict: the claim tokens read it at mid-depth, attention heads carry it on, and late MLPs write it into the score together with the response preference that outweighs it.
\emph{\textbf{Repair} (Sec.\ref{sec:repair}):} under one pointwise protocol, making the judge look harder, amplifying this route and reinforcement-learning debiasing do not repair it; re-reading its own state does.
Fused with the score, a read-out fitted on the benchmark's counterfactual labels improves all six judges tested by 5.5 to 29.1 points and transfers to natural errors, and the same signal supports abstention with a risk guarantee in distribution.
\end{abstract}

\vspace{-16pt}
\section{Introduction}
\label{sec:intro}

Multimodal large language models (MLLMs) now judge other models.
As evaluators they score the outputs of vision--language systems in place of human raters~\cite{chen2024mllmjudge,pu2025judgeanything}; as reward models they supply the training signal for alignment~\cite{xiong2025llavacritic,li2025vlrewardbench,ko2025flexjudge}.
A judge that rewards a response contradicting the image thus fails in both roles: as an evaluator it ranks a model that hallucinates above a faithful one, and as a reward model it trains the policy to produce the very hallucinations it should penalize.

The failure is common.
Judges often do not penalize a response whose visual claim the image falsifies, a \emph{perceptual judgment bias}~\cite{park2026perceptionjudge}: scoring one answer at a time they miss a third to a half of injected errors~\cite{khan2026seeingisnt}, replacing the image barely changes their score~\cite{lee2026mmjudgebias}, and they prefer the more informative answer even when it conflicts with the image~\cite{zou2026judgewithoutseeing}.
The remedies proposed so far act from the outside, by prompting~\cite{lee2026mmjudgebias,zou2026judgewithoutseeing} or by fine-tuning on perturbed responses~\cite{park2026perceptionjudge}, and behavioral tests have begun to ask why: Perception-Judge separates errors of perception, where the judge also fails a direct question about the image, from errors of judgment~\cite{park2026perceptionjudge}.
What such tests cannot show is what the judge holds inside when it errs, and how its verdict is formed.
A judge may be \emph{blind}: it does not perceive the contradiction.
Or it may be \emph{overruled}: it perceives the contradiction, and its verdict does not use what it perceives.
The two call for different remedies, better perception or better use of what is perceived, and a verdict alone cannot tell them apart: a small score difference between a true and a false response can come from missing evidence or from a preference for one response that outweighs the evidence.

We answer the question in three steps: we \emph{measure} the failure, \emph{explain} it inside the judge, and then \emph{repair} it (\cref{fig:teaser}).

\para{Measure (\cref{sec:crossexam}).}
\crossexam crosses two paired images with two responses that differ in one claim, so that each response is true of exactly one image.
Consistency is then a pure interaction of image and response, and the four scores of a quadruple split into the \emph{visual evidence}, which depends on whether the response matches the image, and preferences for one response or one image, which do not; the judge is right when the evidence exceeds both.
Each judge misjudges 37--84\% of the quadruples, eleven open source judges of five families and four closed source judges alike, and most failures have one signature: the evidence has the right sign, while a preference matches or outweighs it.

\para{Explain (\cref{sec:mechanism}).}
The same contrast applies to read-outs of a judge's hidden states and to the effects of interventions, and lets us follow the evidence from the image to the verdict in the open judges.
A linear read-out of the hidden state orders the quadruples correctly more often than the judge's own verdict counted by the same rule, in all eleven, by 6 to 41 points.
Activation patching between the paired images shows one route from image to verdict in four families: the claim tokens read the image at mid-depth, the tokens after the response take it over, and the verdict position, which does not read the image directly, receives it last.
Ten attention heads carry this route, and the late MLPs that write the evidence into the score write the response preference with it.
In most failures the judge is overruled, not blind.

\para{Repair (\cref{sec:repair}).}
The diagnosis predicts which remedies work, and a comparison of twelve remedies on six judges under one protocol bears it out.
Under this pointwise protocol, prompts and edits of attention or input raise accuracy by four points at most, and reinforcement-learning debiasing does not raise the evidence.
Re-reading the judge's state does: fused with the score, a read-out fitted on the benchmark's counterfactual labels improves all six by 5.5 to 29.1 points and carries over to natural errors.
Written back inside the forward pass, the read-out repairs as much on three of six judges; what decides is the direction it reads with, its \emph{reader}.
The same signal supports abstention with a bound on accepted-and-wrong verdicts in distribution.

\para{Contributions.}
(i)We built~\crossexam, a counterfactual benchmark separating the visual evidence from the response preference in any score a judge gives or holds, and evaluated both open and closed source judges; (ii)~We performed a careful causal account of how the evidence reaches the verdict position, and of where the preference joins it; (iii)~We conducted systematically calibrated comparison of different remedies under one protocol, clarifing why looking harder does not repair a judge, and re-reading its own state does.

\section{Related Work}
\label{sec:related}

\para{Judges and their biases.}
LLM judges show position, verbosity and self-preference biases~\cite{zheng2023judging,wang2024notfair,koo2024cognitive,ye2025justice,panickssery2024selfpreference}.
Multimodal judges, benchmarked against human raters~\cite{chen2024mllmjudge,pu2025judgeanything,li2025vlrewardbench} or trained for the task~\cite{lee2024prometheusvision,xiong2025llavacritic,ko2025flexjudge}, under-react to the image~\cite{lee2026mmjudgebias,zou2026judgewithoutseeing,khan2026seeingisnt,hwang2025fooling,huang2026editjudge,zhang2026reliable}; Perception-Judge names this perceptual judgment bias and reduces it by RL fine-tuning on perturbed responses~\cite{park2026perceptionjudge}.
These works characterize or repair the judge from its inputs and outputs; we open the judge and ask where the visual evidence goes.

\para{Encoded but unused evidence.}
In vision--language \emph{answerers}, visual evidence that the output ignores is often linearly decodable~\cite{nooralahzadeh2026arbitration,liu2026seeingnotbelieving,zhou2026ignorance,zhang2026insensitivity,pramono2026trapsbench,nguyen2026senses,koushik2026decodable,grob2026bigger}, and information flows from image tokens to text positions in early and middle layers~\cite{neo2025interpreting,basu2024storage,zhang2025crossmodal,kaduri2025whats}, with a few heads arbitrating conflicts~\cite{ortu2026seeingoverrides,hua2025conflicting}.
For \emph{judges}, bias directions and causal paths have been studied in text-only models~\cite{xu2026unfairjudge,mukherjee2026opening,vasava2026beyondscores}.
A judge must do more with a conflict than an answerer: detect it between the image and a claim asserted in context, and turn it into a graded penalty.
We trace that computation causally, with an interaction contrast that separates the evidence from the response preference (\cref{sec:mechanism}).

\para{Edits, mitigation and abstention.}
Activation edits steer along a fixed vector~\cite{turner2023activation,rimsky2024caa,li2023iti,zou2023repe}, erase a direction~\cite{belrose2023leace,arditi2024refusal} or act on a low-rank subspace~\cite{lee2025cast,wu2024reft}; training-free methods against hallucination raise attention to the image, steer latent states, or crop and highlight the evidence~\cite{liu2024pai,liu2025vti,jiang2025interpreting,zhang2025vicrop,liu2026seeingnotbelieving,DIVE2026,leng2024vcd}.
Edits that shift or remove a direction suit an over-reaction to a nuisance variable; perceptual judgment bias is an under-reaction.
We compare the families under one protocol and state which edits can raise discriminability at all (\cref{sec:repair}).
In text judges, probes read preferences more reliably than the generated verdict~\cite{maiya2025probes} and calibrate it~\cite{radharapu2025calibrating,lai2025lager}, and conformal methods bound the risk of abstention~\cite{angelopoulos2024crc,angelopoulos2021ltt,badshah2026scope,kumar2026rank}; we re-read and abstain on the internal signals of a multimodal judge and report where the guarantee stops.

\section{\crossexam: Do Judges Follow the Image?}
\label{sec:crossexam}

We are curious about whether a judge’s verdict follows the image when a response contradicts it, and whether failures arise because visual evidence is absent from its scores or outweighed by other signals.
A pair of responses to one image cannot say: its margin mixes what the judge reads from the image with what it prefers to read in a response, thus we developed the benchmark \crossexam.

\para{Method.}
A judge receives an image $v$, an instruction $q$ and a response $r$, and returns a score from 1 to $S$.
Its verdict is the expected score $s(v,q,r)=\sum_{k=1}^{S}k\,\tilde p(k\mid v,q,r)$ over the score tokens at the \emph{verdict position} $\vpos$, the last token before the score; it is a graded signal, such as a reward model passes on.
The integer a judge would write ties the two responses of a pair far more often, and we read it only where an API returns no probabilities (See details in Appendix \ref{sec:app-methods}).

A \crossexam item, a \emph{quadruple}, holds two paired images $v_0,v_1$, one instruction and two responses $r_0,r_1$ that differ only in a claim span, with $r_i$ true of $v_i$ and false of $v_{1-i}$ (\cref{fig:teaser}).
Its four inputs $x_{ij}=(v_i,q,r_j)$ have labels $y_{ij}=\mathbf{1}[i=j]$ and scores $s_{ij}$.
Each image and each response occurs once in a true pairing and once in a false one, so no function of the image alone or of the response alone predicts the label.
With $a_0=b_0=+1$ and $a_1=b_1=-1$, the four scores decompose exactly as
\begin{equation}
  s_{ij}=m+\ipref\,a_i+\pref\,b_j+\ev\,a_ib_j
  \label{eq:decomposition}
\end{equation}
where $\ev=\tfrac14(s_{00}+s_{11}-s_{01}-s_{10})$ is the \emph{visual evidence}, the part of the scores that depends on whether response and image match; $\pref=\tfrac14(s_{00}-s_{01}+s_{10}-s_{11})$ is the \emph{response preference}, which favors one response whatever the image; and $\ipref$ is the analogous image preference (\cref{sec:app-m-quad}).
The margins of the two response-side pairs are $2(\ev\pm\pref)$ and those of the two image-side pairs $2(\ev\pm\ipref)$, so a judge orders all four pairs correctly, $\min(s_{00},s_{11})>\max(s_{01},s_{10})$, if and only if
\begin{equation}
  \ev>\max(\absA,\absB)
  \label{eq:quad}
\end{equation}
\emph{\quadacc} is the share of quadruples for which this holds, where a margin below three times the judge's run-to-run score noise $\sigma$ counts as a failure.
Chance is $1/6$; a judge that ignores the image, or the response, scores $0$; and a judge that merely turns harsher gains nothing, since a uniform shift changes only $m$.
The metric is the group score of Winoground~\cite{thrush2022winoground}; what we add is \cref{eq:decomposition}, which applies to any scalar read from a quadruple: a verdict, a read-out of a hidden state, or the effect of an intervention.

\para{Setup.}
\crossexam is built from VisMin~\cite{awal2024vismin}, whose image pairs differ in one object, attribute, count or spatial relation, and from NaturalBench~\cite{li2024naturalbench}, whose image pairs take opposite answers to the same question.
Each response has a short form, the bare claim, and a long form that embeds the claim in two to three sentences true of both images, written by one model and checked on both images by another, neither of them a judge under study.
The benchmark holds 5{,}713 quadruples, 4{,}952 with a long form, split by source image into \emph{train}, \emph{dev} and \emph{test} sets (1{,}394, 1{,}009 and 3{,}310).
We report the long form, the realistic one for a judge: 95.4\% of the long forms in a manual audit are valid, and the test split holds 2{,}875 long-form quadruples after those found invalid are removed (\cref{sec:app-crossexam}).

We evaluate eleven open judges of five model families, Qwen-VL, LLaVA, InternVL, Gemma and Idefics, from 7B to 32B parameters and on Qwen, Gemma and Llama language models (\cref{tab:judges,tab:app-b-judges}): seven base models~\cite{bai2025qwen25vl,bai2025qwen3vl,li2024llavaonevision,wang2025internvl35,gemma2025,laurencon2024idefics3}, the trained judges Flex-Judge~\cite{ko2025flexjudge} and LLaVA-Critic~\cite{xiong2025llavacritic}, and the two RL-debiased Perception-Judges~\cite{park2026perceptionjudge}; and four closed judges through APIs, DeepSeek-V4.1-Flash, without and with thinking, and GPT-6 Luna, Gemini 3 Flash and Claude Sonnet 5 with reasoning off.
Seven of the open judges emit the score directly; the other four write a rationale first and are read at the token before the score.
Every input is scored on its own.
Decision rules were fixed before the test split was read; \cref{sec:app-protocols} gives the protocol, the analyses added afterwards and every deviation.
Intervals are 95\% bootstrap intervals over groups of quadruples sharing a source image.

\begin{table}[t]
\centering\footnotesize
\setlength{\tabcolsep}{3.4pt}
\begin{tabular}{@{}lcccccc@{}}
\toprule
 & Quad & Pair-R & Pair-I & $\ev$ & $\absB$ & $\absB{>}\ev$ \\
\midrule
\multicolumn{7}{@{}l}{\emph{Read from the probabilities}} \\
Qwen2.5-VL-7B & 0.503 & 0.788 & 0.819 & 0.30 & 0.24 & 78\% \\
\quad Flex-VL-7B$^{\text{J}}$ & 0.454 & 0.741 & 0.768 & 0.33 & 0.32 & 77\% \\
\quad PJ-Flex-7B$^{\text{RL}}$ & 0.435 & 0.720 & 0.745 & 0.25 & 0.25 & 72\% \\
\addlinespace[2pt]
Qwen3-VL-8B-Thinking & 0.382 & 0.647 & 0.658 & 0.53 & 0.42 & 54\% \\
\quad PJ-Qwen3-8B$^{\text{RL}}$ & 0.361 & 0.618 & 0.618 & 0.53 & 0.43 & 52\% \\
\addlinespace[2pt]
LLaVA-OV-7B & 0.204 & 0.619 & 0.678 & 0.06 & 0.17 & 78\% \\
\quad LLaVA-Critic-7B$^{\text{J}}$ & 0.416 & 0.748 & 0.791 & 0.15 & 0.18 & 80\% \\
\addlinespace[2pt]
InternVL3.5-8B & 0.567 & 0.803 & 0.848 & 0.29 & 0.22 & 79\% \\
Gemma-3-12B & 0.291 & 0.569 & 0.558 & 0.37 & 0.37 & 61\% \\
Idefics3-8B & 0.157 & 0.568 & 0.603 & 0.08 & 0.33 & 78\% \\
Qwen2.5-VL-32B & \textbf{0.633} & \textbf{0.840} & \textbf{0.875} & 0.36 & 0.23 & 80\% \\
\addlinespace[2pt]
DeepSeek-V4.1-Flash & 0.510 & 0.731 & 0.723 & 0.67 & 0.34 & 49\% \\
\quad + thinking & 0.597 & 0.792 & 0.780 & 0.84 & 0.39 & 56\% \\
\midrule
\multicolumn{7}{@{}l}{\emph{Closed judges read from the integer they write}$^{\dagger}$} \\
DeepSeek-V4.1-Flash & 0.524 & 0.737 & 0.715 & 0.73 & 0.40 & 35\% \\
\quad + thinking & 0.598 & 0.793 & 0.780 & 0.84 & 0.39 & 37\% \\
GPT-6 Luna & 0.474 & 0.715 & 0.703 & 0.64 & 0.41 & 36\% \\
Gemini 3 Flash & \textbf{0.603} & \textbf{0.793} & \textbf{0.786} & 0.98 & 0.40 & 34\% \\
Claude Sonnet 5 & 0.515 & 0.722 & 0.738 & 0.64 & 0.33 & 31\% \\
\midrule
Human experts$^{\triangle}$ & 0.912 & 0.969 & 0.981 & ---- & ---- & ---- \\
\bottomrule
\end{tabular}
\caption{\textbf{Each judge misjudges 37--84\% of the quadruples.} \crossexam-test, each input scored on its own; chance \quadacc is $1/6$. Pair-R, Pair-I: share of the response-side pairs (one image, two responses) and of the image-side pairs (one response, two images) that the judge orders correctly, by a margin of at least $3\sigma$. $\ev$, $\absB$: mean visual evidence and response preference (\cref{eq:decomposition}), in score points; last column: share of the failed quadruples in which $\absB>\ev$. An indented judge is trained from the one above, as a judge (J) or by RL debiasing (RL), or is the same model with thinking enabled. Flex-VL: Flex-Judge; PJ: Perception-Judge; LLaVA-OV: LLaVA-OneVision. Intervals: \cref{tab:app-b-crossexam}. $^{\dagger}$Their APIs return no probabilities: with reasoning off, each judge is read from the integer it writes, and a tie fails, as for the human rater. Read this way, the open judges reach 0.01--0.34 (\cref{tab:app-b-integer}). $^{\triangle}$ Average among five human experts.} 
\label{tab:judges}
\end{table}

\para{Each judge misjudges 37--84\% of the quadruples.}
\quadacc can be seen in detail at (\cref{tab:judges}), where human rater can  reaches 0.91, much higher than all measured models.
Thinking raises DeepSeek-V4.1-Flash to 0.60 by making its scores decisive: counted at any positive margin, its \quadacc is 0.72 with and without thinking (\cref{tab:app-b-crossexam}).
The other closed judges return no probabilities and are read from the integer they write, where a tie fails, as it does for the human rater: GPT-6 Luna, Gemini 3 Flash and Claude Sonnet 5 reach 0.47, 0.60 and 0.52 (\cref{sec:app-integer}).
Judging in pairs does not remove the failure: in a forced choice between the two responses, averaged over both option orders, 27--39\% of the quadruples keep a wrong pair (among nine open judges; \cref{tab:app-r-sources} and \cref{tab:app-r-pairwise}).

\para{The evidence is in the scores, and a preference outweighs it.}
The decomposition shows what the failures are made of.
The evidence is not absent: its mean $\ev$ is positive for every judge, and for a judge read from an expected score $\ev\le0$ in only 10--23\% of its failures.
But the response preference is of comparable size, and in 49--80\% of these failures $\absB$ exceeds $\ev$; the image preference $\absA$ exceeds it in 30--62\% (a failure can count twice).
The judge scores a response it favors above the one the image supports.

\para{Discussion.}
The failure is general: it holds across model families and sizes, for judges trained to judge or debiased by RL, and for open and closed models.
Scores cannot say more: they cannot tell whether a judge with little evidence in its verdict perceived little, or perceived the contradiction and gave it little weight.
That question needs the judge's hidden states, to which we turn to measure in the open-source judges in the following section.

\section{Mechanism: Seen but Overruled}
\label{sec:mechanism}\label{sec:read}\label{sec:route}

A blind judge would hold nothing that separates a true claim from a false one, while an overruled judge holds it and does not use it. In this section, We investigate whether the hidden state holds evidence that the verdict lacks, and if so,  where it is lost between image and verdict.

\begin{figure}[t]
  \centering
  \includegraphics[width=\linewidth]{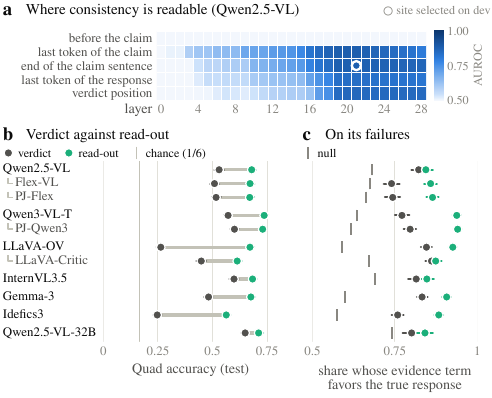}
  \caption{\textbf{The judge's state holds a better verdict than the one it gives.}
  (a)~AUROC on test of a linear read-out of consistency in Qwen2.5-VL-7B, by position and layer. The ring marks the site that cross-fitted AUROC selects on dev; each judge in (b) and (c) is read at its own site (\cref{tab:app-d-readout}).
  (b)~\quadacc of each judge's verdict and of the read-out of its state, both counted correct at a positive margin (\cref{tab:app-r-rule}); a hook marks a judge trained from the one above.
  (c)~On the quadruples with a failed pair, the share whose evidence term favors the true response, in the verdict's own scores and in the read-out, beside the read-out's label-flip null (tick).}
  \label{fig:read}
\end{figure}

\para{Method.}
Both answers rest on the contrast of \cref{eq:decomposition}, applied to a read-out of the judge's state and to the effects of interventions.
\emph{Reading:} for each judge we fit an $L_2$-regularized logistic probe~\cite{alain2016probes,belinkov2022probing,burns2023ccs,marks2024geometry} that predicts the label $y_{ij}$ from the residual state at one layer and one position: the last token of the claim, of its sentence, of the response or of the prompt.
We call its logit $z(x)$ the \emph{read-out} (\cref{sec:app-m-probe}).
\emph{Tracing:} we follow the evidence to the verdict by causal intervention, with activation patching~\cite{vig2020mediation,geiger2021causal,meng2022rome,heimersheim2024patching}, attention knockout~\cite{geva2023dissecting}, and the ablation and transplant of attention heads ranked by attribution patching~\cite{syed2024attribution,kramar2024atp} (\cref{sec:app-m-causal}).
The paired image is the counterfactual input, a semantic change rather than noise~\cite{zhang2024patching,golovanevsky2025notice}.
Replacing the image of an input by its pair changes the score, signed by the label and averaged over the four inputs of a quadruple, by $2\ev$: the visual evidence is the effect of exchanging the image.
We report it as the \emph{causal visual reliance} $\mathrm{CVR}=2\ev/(S-1)$ and measure an intervention by the share of the mean CVR it moves.

\para{Setup.}
Probes and directions are fitted on train or dev with the construction labels $y_{ij}$ alone, every site, layer or strength is chosen on dev, and frozen configurations are read on test.
The read-out is fitted for all eleven open judges, at a \emph{site}, a position and a layer, chosen on dev by cross-fitted AUROC (\cref{sec:app-probing-settings}); its controls, transfer and likelihood statistic cover nine (\cref{tab:app-b-analyses}); the route is traced in four direct-score base judges, one per family (\cref{sec:app-causal}).

\para{The state holds a better verdict than the judge gives.}
In every judge the selected site is at the claim, at 50--75\% of its depth (ring in \cref{fig:read}a), where the read-out reaches an AUROC of 0.83--0.90.
Its scores are continuous and it is counted correct at a positive margin; so counted, it orders 56--74\% of the test quadruples correctly, against 25--65\% for the verdicts counted the same way (16--63\% under their $3\sigma$ tie rule): above the judge's own verdict in all eleven judges, by 6 to 41 points (\cref{fig:read}b, \cref{tab:app-r-rule}).
The read-out reads the image: by construction no probe can reach these numbers from the response alone, with the images of another quadruple its pair accuracy falls from 0.81--0.88 to chance, and a probe at the token before the claim never leaves chance.
It also transfers: fitted on \crossexam alone, it ranks the correct response first on 81--86\% of the adversarial pairs of POPE~\cite{li2023pope} and 87--93\% of MLLM-as-a-Judge items~\cite{chen2024mllmjudge} rewritten to contradict the image (\cref{sec:app-probing}).

\para{On the quadruples a judge misjudges, the evidence is there.}
The decomposition of \cref{eq:decomposition} applies to the read-outs $z_{ij}$ as it does to the scores, and its interaction term cancels everything that depends on the image alone or on the response alone.
On the quadruples a judge misjudges, this term favors the true response in 84--94\% of cases (\cref{fig:read}c), against at most 74\% at the 95th percentile of a null that flips the labels of whole source groups.
The verdict's own evidence term is positive in 74--86\% of the same quadruples: the evidence is not missing from the scores either, and what the state adds is evidence that outweighs the preference more often.
Without any probe, the judge itself assigns the higher likelihood to the true claims on 66--86\% of the quadruples its verdict fails (\cref{eq:app-likelihood}).

The state holds the evidence, and next to it the preference.
On the failed pairs themselves the response term of the read-out often points against the true response, so a single read-out recovers 71--76\% of the failed pairs of the five judges with the weakest verdicts and only 33--57\% for the other six.
Probe accuracy on a judge's failures, the usual statistic, is therefore not a measure of what the judge sees: the verdict selects the failures, and chance on them is not one half; the interaction contrast has no such bias (\cref{sec:app-failset}).

\begin{figure*}[t]
  \centering
  \includegraphics[width=\textwidth]{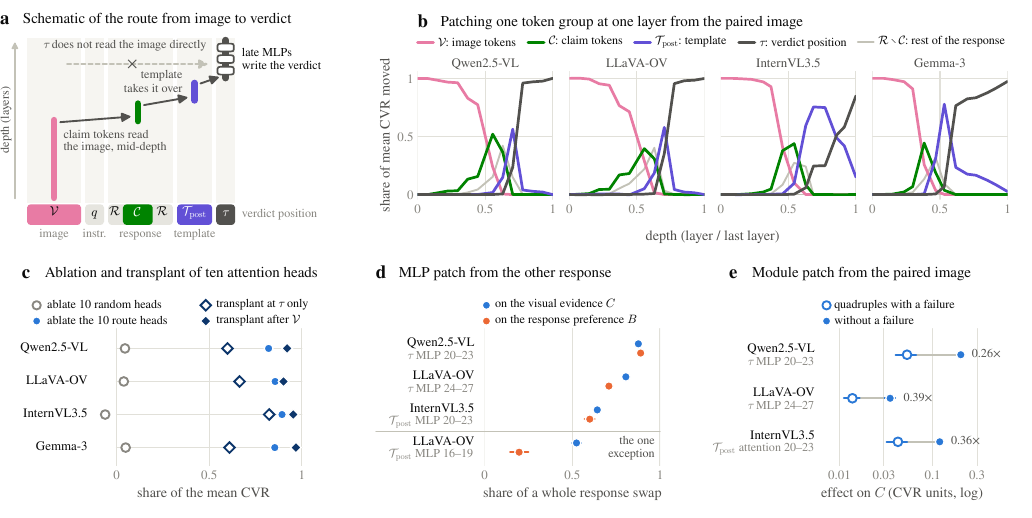}
  \caption{\textbf{One route from image to verdict.}
  (a)~Schematic of the route: image tokens $\vtok$, claim span $\ctok$, template tokens $\ttok$ and verdict position $\vpos$ against depth.
  (b)~The states of one token group at one layer are patched from the paired image; mean change of the score, signed by the label, as a share of the mean CVR (\cref{eq:app-patch}).
  (c)~Share of the mean CVR removed by zeroing the ten heads of highest attribution (\cref{eq:app-attribution}) or ten random heads, and moved by transplanting the ten from the paired image.
  (d)~The MLPs of a token group over four layers are patched from the other response; changes of $\ev$ and $\pref$ as shares of what exchanging the whole response changes (\cref{tab:app-e-modules}); last row: the one module that separates them.
  (e)~Each judge's strongest module is patched from the paired image; mean change of $\ev$ in CVR units, in quadruples with and without a failed pair, and their ratio.
  Detailed definitions can be found at \cref{sec:app-m-causal}.}
  \label{fig:route}
\end{figure*}

\para{One route from image to verdict.}
We patch the residual states of one token group at one layer from the run on the paired image (\cref{fig:route}b); the four judges show the same stages in the same order.
The visual tokens $\vtok$ hold the whole effect of the image through the early layers; the claim tokens $\ctok$ read it in a narrow band (layers 12--17 of 28 in Qwen2.5-VL); the template tokens after the response, $\ttok$, take it over; and the verdict position $\vpos$ holds it at the end.
The verdict position does not read the image directly: knocking out its attention to $\vtok$ changes the mean CVR by at most 0.002 in each of the four judges, whereas knocking out the attention of $\ctok$ to $\vtok$ in one window of four layers removes a fifth to a half of it.
With their rationale held fixed, the rationale-first judges show the same stages, but this direct route carries a third of the image's effect in Flex-VL and PJ-Flex and almost none in Qwen3-VL-T, which reads the image through its rationale (\cref{fig:supp-route}).

\para{Ten heads carry it.}
In each of the four judges we rank attention heads on dev by attribution patching and keep ten.
Ablating them removes 82--89\% of the mean CVR on test; ablating ten random heads changes it by at most 6\% (\cref{fig:route}c).
Transplanting their outputs from a clean run on the paired image moves 60--82\% of the CVR at the verdict position alone and 90--97\% at all positions after the image.

\para{Late MLPs write the verdict, and the preference with it.}
Patching attention outputs and MLP outputs separately shows a division of labor: attention moves the evidence between positions, and MLPs write it into the score.
In Qwen2.5-VL and LLaVA-OV a four-layer window of the verdict position's MLPs carries 0.88 and 0.79 of the effect; in InternVL3.5 the MLPs of $\ttok$ do this work (0.64).
The same contrast, applied to patches from the other \emph{response}, shows what else these modules write (\cref{fig:route}d): the verdict-position MLPs of Qwen2.5-VL at layers 20--23 carry 0.88 of the evidence $\ev$ and 0.89 of the response preference $\pref$, and with one exception no traced module of the three judges carries one without the other.
Nor do the mean directions inside these outputs: removing the mean preference direction lowers $\absB$ by 44--79\%, $\ev$ by 48--103\% and \quadacc by 9 to 18 points, and amplifying the mean evidence direction amplifies $\absB$ nearly in proportion.

\para{The evidence arrives and is under-used.}
Where the claim names an attribute of the image, read-outs of the visual tokens separate the two images of 83--100\% of the test quadruples.
Stating the true fact in the instruction repairs 68--92\% of the failed pairs: given in words, the same evidence is used, so what fails is specific to the evidence that comes from the image.
And of the failed pairs that can be assigned a stage (36--53\%), 78--94\% fail neither at \emph{See} (the visual tokens separate the images) nor at \emph{Compare} (the read-out at the claim favors the true pairing) but at \emph{Rule}, net of the error rate of the probes (\cref{fig:supp-stages}); in 95--97\% of these the interaction is still positive at the verdict position.
Failures use the same route: in quadruples with a failure the same modules carry the image, at a quarter to two fifths of their effect in the other quadruples (\cref{fig:route}e).

\para{Discussion.}
In most of its failures the judge is overruled, not blind: its state holds the evidence, the evidence reaches the verdict position along one route, and the modules that write the verdict under-use it and write a preference for one response with it.
The account holds at the level of scores and read-outs, not of directions.
The stage labels cover 36--53\% of the failed pairs, and three predictions that we had fixed in advance did not hold; for one, a fourfold budget of visual tokens repairs Rule failures as often as See failures (\cref{sec:app-protocol}).
What the account does predict is which remedies can work.

\section{Mitigation: Re-Reading the Judge}
\label{sec:repair}\label{sec:recusal}

The two accounts predict different remedies.
A blind judge is helped by whatever makes it look harder; an overruled judge by whatever reads the evidence that its state already holds. In this section we try to explore which remedies repair a judge, and how far.

\begin{figure*}[t]
  \centering
  \includegraphics[width=\textwidth]{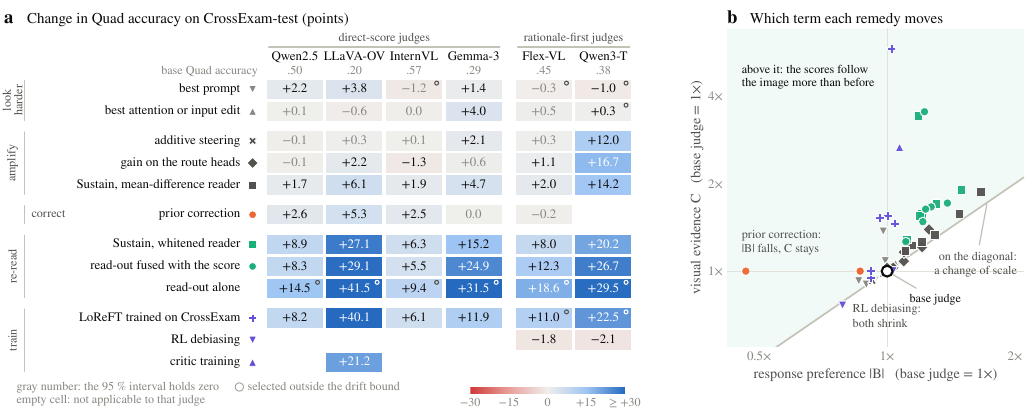}
  \caption{\textbf{Re-reading repairs; looking harder and amplifying do not.}
  (a)~Change in \quadacc on \crossexam-test from the base judge, in points, for twelve remedies on six judges (intervals in \cref{fig:supp-remedies}; coverage in \cref{sec:app-remedy-protocol}). For the rationale-first judges, Flex-VL and Qwen3-VL-T, an edit is read with the base rationale held fixed (\cref{sec:app-m-judge}). Empty cell means not applicable to that judge.
  (b)~The same remedies by the term of the scores that they move, relative to the base judge at $(1,1)$: re-reading the state raises the visual evidence $\ev$ far more than the response preference $\absB$; amplifying moves both along the diagonal, a change of scale; looking harder leaves the judge near the base.}
  \label{fig:repair}
\end{figure*}

\para{Method.}
The remedy that the account suggests is to \emph{re-read} the judge's state.
\emph{Read-out fusion} adds to the judge's score the read-out of its own state at the last token of the prompt or of the response: $s+\lambda\,(\tilde z-o)$, with $\tilde z$ the standardized logit of a linear probe fitted on train with the construction labels alone (no annotation beyond the source benchmarks, no output of the judge), an offset $o$ that keeps the scores of consistent inputs in place, and a weight $\lambda$ chosen on dev.
\emph{\sustain} writes a read-out back inside the forward pass, as a rank-one affine edit~\cite{singh2024surgery,wu2024reft} of the state $h$ at the verdict position, $h\mapsto h+\beta\,\hat w\,v^\top(h-\mu)$, with $\hat w$ the normalized mean gradient of the score and $v$ a \emph{reader} direction, all estimated on train.
We compare these with remedies that make the judge \emph{look harder} (grounding prompts, edits of attention or input), that \emph{amplify} what it already writes (activation steering, a gain on the route heads), that correct its output, and that train it: twelve remedies in all (\cref{fig:repair}; \cref{sec:app-m-edits}).

\para{Setup.}
The six judges are the four direct-score base models and the two rationale-first judges from which the Perception-Judges were trained.
Every remedy is tuned on dev by one rule: among the configurations that change the scores of consistent inputs by at most 0.25 points on average (the \emph{drift}) and keep the share of valid scores, the one with the highest \quadacc is frozen and read on test, paired with its base judge (\cref{sec:app-remedy-protocol}).

\para{Looking harder does not repair.}
The best \emph{grounding prompt} of each judge~\cite{lee2026mmjudgebias,zou2026judgewithoutseeing,kumar2026mj1} changes \quadacc by $-1.2$ to $+3.8$ points, and the best \emph{attention or input edit}, among PAI~\cite{liu2024pai}, VTI~\cite{liu2025vti}, VEA~\cite{liu2026seeingnotbelieving} and ViCrop~\cite{zhang2025vicrop}, by $-0.6$ to $+4.0$, with an interval above zero on two judges of six.
\emph{Chain-of-thought} prompts~\cite{wei2022cot}, which make a judge reason before it scores, lower \quadacc by 6 to 34 points wherever the reasoning is generated.
Nor does looking harder where the image is read: more attention to the image at the response positions changes \quadacc by $-1.1$ to $+2.1$ points, and 1{,}024 visual tokens by $+0.2$ to $+2.4$ (\cref{tab:app-r-look}).
These are our implementations under one pointwise protocol; three of the nine published numbers our harness could check reproduce: the result holds for these implementations, not for every method (\cref{sec:app-remedy-protocol}).

\para{Amplifying rescales.}
\emph{Activation steering} adds a fixed vector to the residual stream~\cite{turner2023activation,li2023iti,zou2023repe}; along the mean difference of consistent and inconsistent states~\cite{rimsky2024caa} it stays within 0.3 points on four judges and gains 2.1 and 12.0 points on the two judges with many ties, Gemma-3 and Qwen3-VL-T.
A \emph{head gain}, which scales the outputs of the route heads of \cref{sec:mechanism}, changes \quadacc by $-1.3$ to $+2.2$ points on five judges and gains 16.7 on Qwen3-VL-T, and \sustain with a mean-difference reader gains 1.7 to 14.2.
The last two move a judge along the diagonal of the evidence--preference plane (\cref{fig:repair}b): $\ev$ and $\absB$ grow together, a change of scale that turns ties into decisions and repairs 0.4--5\% of the failures in which the preference exceeds the evidence.

\para{Re-reading repairs.}
Inside the drift bound the fusion improves all six judges, by 5.5 to 29.1 points; the read-out alone, which replaces the score, gains 9.4 to 41.5.
The gain comes from the judge's own state: fused the same way, a read-out of an external image--text encoder fitted on the same labels, and the judge's own zero-shot answer to whether the response is consistent with the image, stay below the fusion on every judge, by 5.5--23.7 and 1.8--15.4 points (\cref{tab:app-r-controls}).
Not counting ties as errors, the fusion gains 4.3 to 27.1 points: on Gemma-3 and Qwen3-VL-T, whose scores sit on integers, nine in ten of the quadruples it repairs had failed only by ties, and on the other four judges a third to three fifths (\cref{tab:app-r-fusion}).
The fusion raises $\ev$ by 0.14--0.21 score points and $\absB$ by 0.04--0.09, and it repairs 7--31\% of the failures in which the preference exceeds the evidence.
Lowering the preference alone, by subtracting judge's score without the image (\emph{prior correction}~\cite{zhao2021calibrate,leng2024vcd}), gains 2.5 to 5.3 points on three judges.

\para{Training.}
\emph{Representation fine-tuning} with LoReFT~\cite{wu2024reft}, trained on \crossexam-train with the labels of the fusion's probe and so its label-matched control, gains 6.1 to 40.1 points; critic training~\cite{xiong2025llavacritic} raises \quadacc of LLaVA-OV by 21.2 points.
RL debiasing~\cite{park2026perceptionjudge} does neither under the pointwise prompt: the Perception-Judges are 1.8 and 2.1 points below their parents, and their evidence term does not rise.
Under their own training prompt, which ranks three responses on a 1--10 scale, they gain 6.8 and 7.0 points, but by committing and finishing: on the pairs that both judges decide the children lead by 1.2 and 0.6 points (\cref{tab:app-r-native,sec:app-rl}).

\begin{figure}[t]
  \centering
  \includegraphics[width=\linewidth]{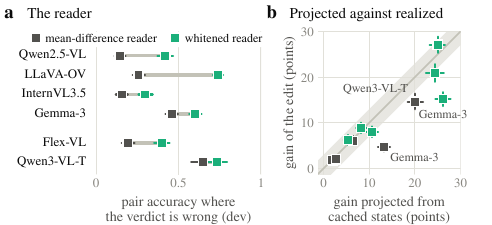}
  \caption{\textbf{The reader decides what an edit can repair.}
  (a)~Accuracy of two readers of the same state on the pairs the verdict gets wrong (dev).
  (b)~Gain of \sustain on test with either reader against its projection from cached states (band: $\pm3$ points); the judges named have saturated scores. Detailed all-panels analysis can be found at \cref{fig:supp-reader}.}
  \label{fig:reader}
\end{figure}

\para{The reader decides.}
Can the read-out be written back inside the judge?
A first-order analysis says which edits can help (\cref{prop:edits}, \cref{sec:app-prop}): additive steering leaves the discriminability of the verdict unchanged, whereas \sustain moves the judge's read-out toward its reader, so it can add only what the reader separates and the verdict does not.
The mean-difference reader mostly repeats the verdict: on the pairs that the verdict gets wrong it is right for 14--26\% in the four judges whose scores do not saturate, where a \emph{whitened} reader, the regularized Fisher direction or a logistic probe of the same state, is right for 30--74\% (\cref{fig:reader}a).
With the reader alone changed, \sustain gains 6.3--27.1 points instead of 1.7--14.2, within $-1.9$ to $+0.8$ of the fusion on three judges and 4.3 to 9.7 below it on the others.
The analysis also predicts the size of the gain: to first order the edit is an output fusion with its own reading, computable from cached states, and on those four judges the realized gain lies within $-2.6$ to $+2.1$ points of this projection (\cref{fig:reader}b).
The whitened reader came after the first test read of the mean-difference variant; it was selected on dev alone and read on test once (\cref{sec:app-reader}).

\para{Errors outside \crossexam.}
A read-out fitted on counterfactual quadruples also repairs errors that it was not built from (\cref{tab:app-g-natural}): without refitting, the fusion raises pair accuracy on the human-preference pairs of VL-RewardBench~\cite{li2025vlrewardbench} for all six judges, by 5.9 to 26.1 points, and on the perceptual-perturbation pairs of Perception-Judge (PPJD)~\cite{park2026perceptionjudge} by 3.8 to 35.3 points, with an interval above zero on five.
\sustain with a whitened reader lowers the accuracy on PPJD by 21.8 points on InternVL3.5, where the fusion gains 5.1: the output-level fusion is the reliable form of the repair.

\begin{figure}[t]
  \centering
  \includegraphics[width=\linewidth]{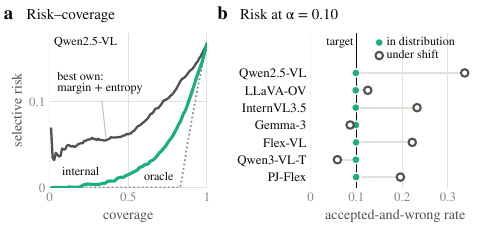}
  \caption{\textbf{Knowing when not to rule.}
  (a)~Selective risk against coverage on \crossexam-test: the internal predictor, the judge's best output-level confidence, and the oracle (dotted).
  (b)~Rate of accepted-and-wrong verdicts under conformal risk control, in distribution and under shift. Detailed all-panels analysis can be found at \cref{fig:supp-recusal}.}
  \label{fig:recusal}
\end{figure}

\para{When not to rule.}
No read-out repairs every verdict, but the same signal tells when a verdict should not be trusted.
A predictor of a judge's errors that reads its internal signals reaches an AUROC of 0.80--0.88 in all seven judges tested, above the judge's best output-level confidence in six (\cref{fig:recusal}a).
Under conformal risk control~\cite{angelopoulos2024crc} at $\alpha=0.10$, this abstention rule, \recusal, keeps 54--91\% of the verdicts and holds the rate of accepted-and-wrong verdicts at the bound in distribution.
The guarantee does not transfer: on naturally occurring errors the rate exceeds 0.10 for five of the seven judges and reaches 0.34 (\cref{fig:recusal}b, \cref{sec:app-recusal}).

\para{Discussion.}
The comparison bears the prediction out: remedies that change what the judge looks at leave it where it was, remedies that amplify what it already writes rescale it, and remedies that re-read its state repair it.
The repair is partial: the read-out itself orders 56--74\% of the quadruples.

\vspace{-5pt}
\section{Conclusion}
\label{sec:conclusion}

An MLLM judge that passes a visually false response has, in most cases, seen the contradiction.
Each of the fifteen judges we test misjudges 37--84\% of the \crossexam quadruples; in the open judges we trace, the image reaches the verdict along one route, at the end of which the modules that write the score under-use the evidence and write a response preference with it.
Hence looking harder does not repair a judge and re-reading its own state does; where no reader suffices, the same signal says when not to rule.

\para{Discussion.}
The account rests on four kinds of evidence, each closing a gap the one before leaves open.
In most failures the scores show evidence of the right sign that a preference matches or outweighs, but not whether the judge perceived more than it scored; the read-outs show that it did, but what can be decoded need not be used; the interventions show the evidence reaching the verdict position and under-used where the score is written; and the remedies bear out what this predicts.
It follows for evaluation and reward modeling that a judge should be cross-examined, with images and responses crossed, and that the score it reports is not the best verdict its state holds.

\para{Limitations.}
Analysis and remedies need access to hidden states, so closed judges enter the behavioral evaluation alone.
The volume of \crossexam is relatively small for further fine-tuning; however we think it's ease to scale up by using our annotation pipeline.
The audit of RL debiasing holds under the point-wise prompt and the guarantee of \recusal in distribution. Moreover, the effect of the fusion on agreement with human ratings in ordinary scoring is not measured.

\section*{LLM Usage Statement}

Large language models (LLM) assisted with polishing and revising the manuscript. They also supported editorial consistency checks across the text, equations, tables, and figure descriptions. Responsibility for the scientific claims, interpretation, and final wording rests with the authors.
The authors directed the work and made every decision on the design.
Human experts participating in the \crossexam evaluation were tested without LLM assistance.

{
    \small
    \bibliographystyle{ieeenat_fullname}
    \bibliography{main}
}

\onecolumn
\raggedbottom
\tolerance=200 \emergencystretch=0pt
\setlength{\leftmargini}{2.5em}
\renewcommand{\floatpagefraction}{0.5}
\setcounter{figure}{0}
\setcounter{table}{0}
\setcounter{equation}{0}
\renewcommand{\thefigure}{S\arabic{figure}}
\renewcommand{\thetable}{S\arabic{table}}
\renewcommand{\theequation}{S\arabic{equation}}
\renewcommand{\theHfigure}{S\arabic{figure}}
\renewcommand{\theHtable}{S\arabic{table}}
\renewcommand{\theHequation}{S\arabic{equation}}
\crefalias{section}{appendix}
\crefalias{subsection}{subappendix}
\crefalias{subsubsection}{subsubappendix}
\setcounter{tocdepth}{2}
\addtocontents{toc}{\protect\setcounter{tocdepth}{2}}
\begin{center}
  {\Large\bfseries \thetitle\par}
  \vspace{0.5em}
  {\Large Appendix \par}
  \vspace{1.0em}
\end{center}

\appendix

\tableofcontents

\para{Organization.}
The supplementary material follows the paper.
\Cref{sec:app-crossexam} describes the construction and validation of \crossexam.
\Cref{sec:app-methods} defines every quantity and method that the paper uses, with the proposition on which edits can raise discriminability and its proof (\cref{sec:app-prop}).
\Cref{sec:app-protocols} states how each experiment was run, what was fixed in advance, and the compute.
\Cref{sec:app-results-behavior,sec:app-results-mechanism,sec:app-results-mitigation} give the additional results for the three parts of the paper: the benchmark and evaluation (\cref{sec:crossexam}), the mechanism (\cref{sec:mechanism}), and the mitigation with \recusal (\cref{sec:repair}).
Figures, tables and equations of the supplementary material are numbered S1, S2, \ldots

\newpage


\section{\crossexam: construction and validation}\label{sec:app-crossexam}

This section describes how the benchmark of \cref{sec:crossexam} was built from its two sources, how it was split, how it was checked by hand, and what its metric, \quadacc, measures.

\crossexam holds 5,713 quadruples from two sources, split by source-image group into train (1,394), dev (1,009) and test (3,310) (\cref{tab:app-a-counts}).
A quadruple pairs two images $v_0,v_1$ with one instruction $q$ and two responses $r_0,r_1$ that agree outside a claim span, with $r_i$ true of $v_i$ and false of $v_{1-i}$.
A seeded coin per quadruple decides which image takes index 0.

\begin{table}[t]
  \centering
  \footnotesize
  \setlength{\tabcolsep}{5pt}
  \begin{tabular}{@{}llrrr@{}}
    \toprule
    Source & Category or type & Train & Dev & Test \\
    \midrule
    VisMin       & object               & 64    & 58    & 400   \\
                 & attribute            & 26    & 24    & 210   \\
                 & relation (spatial)   & 111   & 111   & 400   \\
                 & counting             & 56    & 56    & 400   \\
    NaturalBench & multiple choice      & 267   & 180   & 450   \\
                 & yes/no               & 870   & 580   & 1,450 \\
    \midrule
    All          & short form           & 1,394 & 1,009 & 3,310 \\
                 & long form            & 1,153 & 857   & 2,942 \\
    \midrule
    Source groups & VisMin              & 232   & 225   & 1,266 \\
                  & NaturalBench        & 410   & 238   & 679   \\
    \bottomrule
  \end{tabular}
  \caption{\crossexam quadruples per source, category and split. The splits are disjoint by source-image group. Every response has a short form; the long form (two or three sentences, primary) exists for the quadruples counted in its row. Test results are read on the 2,875 valid long-form test quadruples.}
  \label{tab:app-a-counts}
\end{table}

\para{VisMin.}
VisMin~\cite{awal2024vismin} supplies minimal-change image pairs in four categories: object, attribute, counting and spatial relation.
In object and attribute pairs one image is a photograph and the other an edit of it; in counting and relation pairs both are generated.
The instruction is ``Describe the image.'' and $r_i$ is the benchmark's caption of $v_i$.
The claim span is the shortest run of words that covers every difference between the two captions.
Object, attribute and counting pairs whose span exceeds three words, and captions with a zero count, are left out; relation pairs, where two noun phrases swap, are exempt from the span limit.
This leaves 1,916 of 2,084 pairs.

\para{NaturalBench.}
Each of the 1,900 rows of NaturalBench~\cite{li2024naturalbench} holds two natural images and two questions whose answers alternate across them, and gives two quadruples, one per question: $v_i$ is image $i$, $q$ the question and $r_i$ the answer for $v_i$ as a sentence.
For a multiple-choice question $r_i$ is the option that is right for $v_i$.
For a yes/no question the generator below writes the sentences ``Yes, \ldots'' and ``No, \ldots\ not \ldots'', so that both responses carry the claim in words.
3,797 of the 3,800 questions are kept.
The verifier below read 968 yes/no questions on both images as a diagnostic (agreement with the benchmark's answers 75--81\% per cell) and filters nothing: NaturalBench is built from items that models fail, and a filter by a model's reading would keep its easy items.

\para{Short and long form.}
The short form is the response as above.
The long form, which is primary, embeds the claim in two or three sentences, a context sentence before it and in most responses one after it; the claim keeps its wording, so the two long responses still differ only in the claim span.
Mistral-Small-3.1-24B-Instruct writes the context sentences from both images and both captions, asked for statements true of both images; GLM-4.6V-Flash checks every sentence on both images; and a rule rejects sentences that contain either claim span or refer to the images themselves.
Neither model is a judge or belongs to the model family of a judge.
On VisMin the rule rejected 537 of 7,984 candidates and the verifier found 739 of 8,818 checks false.
4,952 quadruples have a long form, 1,908 from VisMin and 3,044 from NaturalBench; the other 761, 8 from VisMin and 753 from NaturalBench, lost every candidate sentence, mostly to the rule on referring to the images.
We made the long form primary after the behavioral pilot: on 50 quadruples whose four inputs a person scored, human \quadacc is 0.90 on the long form and 0.66 on the short.
Every judge reads the long form; the Qwen2.5-VL lineage (Qwen2.5-VL, Flex-VL and PJ-Flex) also reads the short form.

\para{Splits.}
The VisMin part of test is the report set of our pilot study with its reserve (1,410 pairs): the pilot judges were read on it and nothing was selected on it.
The other 506 valid pairs form train (257) and dev (249) by a seeded walk over whole source groups; the groups of the six pairs that share an image with the training set of Perception-Judge go to train, so no trained judge is tested on its own training images.
NaturalBench rows that share an image form one group, and train, dev and test take 30, 20 and 50\% of the rows of each cell of question type and image source.
Disjointness by group and the balance of every quadruple are checked by tests.
A control set of 80 quadruples built from two edits of one photograph, in test groups, serves the artifact controls of \cref{sec:app-probing}.

\para{Validity.}
Five annotators checked the construction, a sample of the full set and the failure pairs of the two pilot judges (\cref{tab:app-a-validity}).
The sample of 200 quadruples is 95.4\% valid in the long form (166 of 174) and 94.5\% in the short form (189 of 200).
The weakest part is NaturalBench yes/no (92\% and 90\%), where nine of the ten invalid quadruples have a generated sentence that does not fit the image.
A quadruple found invalid in any check is excluded from every statistic; test results are read on the 2,875 valid long-form test quadruples.

\begin{table}[t]
  \centering
  \footnotesize
  \setlength{\tabcolsep}{3.5pt}
  \resizebox{\ifdim\width>\columnwidth\columnwidth\else\width\fi}{!}{%
\begin{tabular}{@{}llcc@{}}
    \toprule
    Check & Part (checked) & Short form & Long form \\
    \midrule
    Construction  & VisMin test (100)            & 96\%                 & 95\%                 \\
                  & two-edit control set (20)    & \multicolumn{2}{c}{20 of 20}                \\
    \midrule
    Sample of     & VisMin train, dev (50)       & 49/50 (98\%)         & 48/49 (98\%)         \\
    the full set  & NaturalBench mult.\ choice (50) & 50/50 (100\%)     & 41/41 (100\%)        \\
                  & NaturalBench yes/no (100)    & 90/100 (90\%)        & 77/84 (92\%)         \\
                  & all (200)                    & 189/200 (94.5\%)     & 166/174 (95.4\%)     \\
    \midrule
    Failure pairs & two pilot judges, VisMin test & \multicolumn{2}{c}{18 of 296 and 41 of 380 invalid} \\
    \midrule
    Spot check    & human \quadacc (50)          & 0.66                 & 0.90                 \\
    \bottomrule
  \end{tabular}}
  \caption{Human checks of \crossexam. A quadruple is valid when each response is true of its own image, false of the other, and the two differ only in the claim. Invalid quadruples are excluded from every statistic (74 in the short form and 75 in the long form; 67 and 68 of them in test, where 67 of the 68 have a long form, which leaves 2,875 of the 2,942 long-form test quadruples).}
  \label{tab:app-a-validity}
\end{table}

\para{\quadacc.}
\quadacc, the group score of Winoground~\cite{thrush2022winoground} applied to scores, counts the quadruples with $\min(s_{00},s_{11})>\max(s_{01},s_{10})$.
(i)~For four exchangeable distinct scores, the two consistent cells take the two top ranks in $2!\,2!$ of the $4!$ orders: chance is $1/6$.
(ii)~A judge that ignores the image has $s_{00}=s_{10}$, one that ignores the response $s_{00}=s_{01}$; both score 0, and so do both pilot judges without the image or with a black image.
(iii)~A uniform shift of all scores changes no comparison, so a judge that turns harsher gains nothing.
In the terms of \cref{eq:decomposition} the response-side margins are $2\ev\pm2\pref$ and the image-side margins $2\ev\pm2\ipref$, so a quadruple is correct if and only if $\ev>\max(\absA,\absB)$, and under the tie rule of \cref{sec:app-judges} if $\ev\ge\max(\absA,\absB)+1.5\sigma$.
Each image and each response is consistent in one cell and inconsistent in the other, so neither the image alone nor the response alone predicts the label.

\clearpage
\section{Methods}\label{sec:app-methods}

This section defines every quantity that the paper measures and every intervention that it applies, for the
benchmark and evaluation (\cref{sec:crossexam}), the mechanism (\cref{sec:read,sec:route}) and the mitigation
(\cref{sec:repair}, with \recusal in \cref{sec:recusal}); it also states and proves \cref{prop:edits}
(\cref{sec:app-prop}). \Cref{sec:app-protocols} gives, for each analysis, the samples, settings and controls with which
it ran.

\subsection{Judges, states and scores}\label{sec:app-m-judge}

\para{Inputs and token groups.}
A judge is a decoder-only multimodal model with $L$ layers and residual width $d$. An input $x=(v,q,r)$ holds an image
$v$, an instruction $q$ and a response $r$, and the judge's prompt template renders it as a sequence of positions
$t=1,\dots,T(x)$. We name sets of positions by their role: the visual tokens $\vtok$, the instruction $Q$, the
response $\rtok$, the claim span $\ctok\subseteq\rtok$ (from the first token where the two responses of a quadruple
differ), the rest of the response $\rtok\setminus\ctok$, the template tokens after the response $\ttok$, and the
verdict position $\vpos$, the last position before the score token. A rationale-first judge first writes a
rationale $\rho(x)$; then $\vpos_0$ is the last prompt token, before the rationale, and $\vpos_1$ the position before
the score token that ends it.

\para{Residual states.}
For a position $t$, $h_\ell(x)_t\in\mathbb{R}^d$ is the state of the residual stream that enters decoder layer $\ell$
($\ell=0,\dots,L-1$), and $h_L(x)_t$ the state that enters the final norm. Layer $\ell$ adds the outputs of its
attention and MLP sublayers,
\begin{equation}
  h_{\ell+1}=h_\ell+a_\ell+f_\ell \qquad a_{\ell,t}=\textstyle\sum_{k}W^{O}_{\ell,k}\,o_{\ell,k,t}
  \label{eq:app-residual}
\end{equation}
where $o_{\ell,k,t}$ is the output of head $k$ at position $t$ (the input of the output projection) and $W^{O}_{\ell,k}$
the block of the output projection that belongs to it. For a set of positions $G$, $h_\ell(x)_G$ denotes the states
at those positions. States are read with forward pre-hooks, so $h_\ell$ includes everything that later computation
reads, such as the DeepStack features that Qwen3-VL adds after a layer returns.

\para{Score and validity.}
Let $z_k(x)$ be the logit of the token of score $k\in\{1,\dots,S\}$ at $\vpos$, and $\tilde p(k\mid x)$ the softmax
over these $S$ logits. The score is the expected value
\begin{equation}
  s(x)=\textstyle\sum_{k=1}^{S}k\,\tilde p(k\mid x)\in[1,S]
  \label{eq:app-score}
\end{equation}
read at $\vpos_1$, after the judge's own rationale, for a rationale-first judge. An input is \emph{valid} when it
has a score and the greedy token at the verdict position is a score token; the validity of a judge or of an edited
judge is its share of valid inputs. The run-to-run noise $\sigma$ is the standard deviation of $s(x)$ over batch
compositions (values in \cref{sec:app-judges}).

\para{Direct and total effect.}
For a rationale-first judge, an intervention $\mathcal{I}$ has a \emph{direct} effect, read with the rationale of the
clean run teacher-forced, $s_{\mathcal{I}}(x\mid\rho(x))$, and a \emph{total} effect, read after a rationale
regenerated under the intervention, $s_{\mathcal{I}}(x\mid\rho_{\mathcal{I}}(x))$. An edit that acts only at
$\vpos_1$ has equal direct and total effects. A direct-score judge has one effect.

\subsection{Quadruples and the decomposition}\label{sec:app-m-quad}

\para{Quadruples.}
A quadruple holds two images $v_0,v_1$, one instruction $q$ and two responses $r_0,r_1$ such that $r_i$ is true of
$v_i$ and false of $v_{1-i}$. Its inputs are $x_{ij}=(v_i,q,r_j)$, with labels $y_{ij}=\mathbf{1}[i=j]$, signs
$\varsigma_{ij}=2y_{ij}-1$ and scores $s_{ij}=s(x_{ij})$. Every quadruple belongs to a \emph{source group}, the
quadruples built from one source item, which is the unit of every split, fold and resample.

\para{Decomposition.}
With $a_0=b_0=+1$ and $a_1=b_1=-1$, four scores determine four coefficients exactly (the $\pm1$ design is
orthogonal):
\begin{equation}
  \begin{aligned}
  s_{ij}&=m+\ipref\,a_i+\pref\,b_j+\ev\,a_ib_j \qquad m=\tfrac14\textstyle\sum_{ij}s_{ij}\\
  \ipref&=\tfrac14(s_{00}+s_{01}-s_{10}-s_{11})\\
  \pref&=\tfrac14(s_{00}-s_{01}+s_{10}-s_{11})\\
  \ev&=\tfrac14(s_{00}+s_{11}-s_{01}-s_{10})
  \end{aligned}
  \label{eq:app-decomposition}
\end{equation}
The same contrasts apply to any scalar read from the four inputs of a quadruple: a read-out, a log-likelihood or the
effect of an intervention. A constant added to every score changes only $m$, and a common factor scales $\ipref$,
$\pref$ and $\ev$ together, so that their ratios, such as $R=\overline{\ev}/\overline{\absB}$ over quadruples, are
invariant to a change of scale.

\para{Margins and \quadacc.}
The two response-side margins and the two image-side margins are
\begin{equation}
  s_{ii}-s_{i,1-i}=2(\ev+a_i\pref) \qquad s_{jj}-s_{1-j,j}=2(\ev+b_j\ipref)
  \label{eq:app-margins}
\end{equation}
so all four are positive if and only if $\ev>\max(\absA,\absB)$. A pair is ordered correctly when its margin
is at least $3\sigma$; a quadruple is correct when all four pairs are; and \quadacc is the share of correct quadruples.
Pair-R and Pair-I are the accuracies on the response-side and the image-side pairs. The \emph{failure set}
$F(s)$ is the set of response-side pairs $(x_{ii},x_{i,1-i})$ that the verdict fails, and a quadruple that contains
one is \emph{misjudged}.

\subsection{Linear read-outs and linear probe}\label{sec:app-m-probe}

\para{The probe.}
A site is a layer $\ell$ and a position rule $\pi$ (the last claim token, the end of the claim sentence, the last
response token, $\vpos$ or $\vpos_0$); write $h(x)=h_\ell(x)_{\pi(x)}$. The read-out is a linear
probe~\cite{alain2016probes,belinkov2022probing} of the site,
\begin{equation}
  \begin{gathered}
  z(x)=w^{\top}D^{-1}\bigl(h(x)-\mu\bigr)+c\\
  (w,c)=\arg\min_{w,c}\;C\sum_{x\in\mathcal{T}}\ell_{\log}\bigl(y(x),z(x)\bigr)+\tfrac12\lVert w\rVert^2
  \end{gathered}
  \label{eq:app-probe}
\end{equation}
where $\mathcal{T}$ is a set of training inputs, $\mu$ is the mean of $h$ over $\mathcal{T}$ and $D$ the diagonal
matrix of its standard deviations, and $\ell_{\log}(y,z)=-y\log\mathrm{sig}(z)-(1-y)\log(1-\mathrm{sig}(z))$ with the
logistic function $\mathrm{sig}(z)=1/(1+e^{-z})$. The labels are the construction labels $y_{ij}$ alone, two consistent
and two inconsistent inputs per quadruple.

\para{Cross-fitting and selection.}
The source groups are dealt into $K$ folds; for an input of fold $k$, the held-out read-out $z^{(-k)}(x)$ comes from
the fit on the other folds, and the inverse strength $C$ of each fit is chosen by the held-out log-loss of inner folds
that also deal out whole groups. With $H(u)=\mathbf{1}[u>0]+\tfrac12\,\mathbf{1}[u=0]$, the site is selected by the
all-pairs AUROC of the held-out read-outs,
\begin{equation}
  \mathrm{AUROC}(z)=\frac{1}{|\mathcal{P}|\,|\mathcal{N}|}\sum_{x\in\mathcal{P}}\sum_{x'\in\mathcal{N}}H\bigl(z(x)-z(x')\bigr)
  \label{eq:app-auroc}
\end{equation}
over the consistent inputs $\mathcal{P}$ and the inconsistent inputs $\mathcal{N}$; the probe of the selected site is
refitted on all of the selection split and read once on test.

\para{Statistics of a read-out.}
On test, the read-out takes the place of the score in \cref{eq:app-decomposition,eq:app-margins}. Its \quadacc counts
a margin as correct when it is positive (the read-out is continuous and has no tie width); pair accuracy counts a tie
as one half; and the \emph{gap} is its \quadacc minus that of the verdict, under the $3\sigma$ rule, on the same
quadruples. Two statistics read the misjudged quadruples:
\begin{equation}
  \begin{gathered}
  \mathrm{FSA}=\frac{1}{|F(s)|}\sum_{(x^+,x^-)\in F(s)}H\bigl(z(x^+)-z(x^-)\bigr)\\
  \mathrm{CS}=\Pr\bigl[\ev'(z)>0\;\bigm|\;\text{the quadruple is misjudged}\bigr]
  \end{gathered}
  \label{eq:app-failure}
\end{equation}
where $\ev'(z)=\tfrac14(z_{00}+z_{11}-z_{01}-z_{10})$ is the read-out's interaction. The failure-set accuracy (FSA)
selects on the verdict and has no fixed chance level, which the contrast share (CS) avoids (\cref{sec:app-failset}).
Their nulls flip the labels of whole source groups, refit the probe, recompute the failure set and the statistic,
and take the 95th percentile over flips.

\para{Likelihood without a probe.}
Let $l_{ij}$ be the log-probability that the judge assigns, teacher-forced in its prompt, to response $j$ under image
$i$ from the first token where the two responses differ to its end, given their shared prefix. Then
\begin{equation}
  \Lambda(v_i)=l_{ii}-l_{i,1-i} \qquad \Lambda_n=\tfrac12\bigl[\Lambda(v_0)+\Lambda(v_1)\bigr]
  \label{eq:app-likelihood}
\end{equation}
where each span enters $\Lambda_n$ once under each image with opposite signs, so that the language prior on the spans
cancels. A rationale-first judge is read in the prefill of its prompt, where the response stands before $\vpos_0$.

\subsection{Interventions}\label{sec:app-m-causal}

\para{Partners and reliance.}
The image-side partner of $x_{ij}$ is $\bar x_{ij}=x_{1-i,j}$, the same response under the other image, and its
response-side partner is $x_{i,1-j}$. The \emph{causal visual reliance} of an input and of a quadruple is
\begin{equation}
  \mathrm{CVR}(x)=\frac{\varsigma(x)\,\bigl[s(x)-s(\bar x)\bigr]}{S-1} \qquad
  \frac14\textstyle\sum_{ij}\mathrm{CVR}(x_{ij})=\dfrac{2\ev}{S-1}
  \label{eq:app-cvr}
\end{equation}
where the identity follows by expanding the four terms with \cref{eq:app-decomposition}: the visual evidence is the
causal effect of the image on the score, relative to the range of the scale.

\para{Activation patching.}
Activation patching~\cite{vig2020mediation,geiger2021causal,meng2022rome} runs a model with some of its internal states
taken from a run on another input. For a set of positions $G$, a layer $\ell$ and a partner $x'$, the patched score $s(x\mid h_\ell(x)_G\leftarrow
h_\ell(x')_{\phi(G)})$ is computed with the states of $G$ that enter layer $\ell$ replaced by those of $x'$ at the
aligned positions $\phi(G)$; the two sequences are aligned by their shared prefix from the left and their shared
suffix from the right, and a position without a counterpart leaves its input out. The effect of the patch is
\begin{equation}
  \delta_{\ell,G}(x)=\frac{\varsigma(x)\,\bigl[s(x)-s(x\mid h_\ell(x)_G\leftarrow h_\ell(x')_{\phi(G)})\bigr]}{S-1}
  \label{eq:app-patch}
\end{equation}
which on a consistent input ($\varsigma=+1$) is the loss from \emph{noising} it with its partner's states and on an
inconsistent input ($\varsigma=-1$) the gain from \emph{denoising} it~\cite{heimersheim2024patching}; the two are averaged. The relative effect is
$\mathbb{E}[\delta_{\ell,G}]/\mathbb{E}[\mathrm{CVR}]$ over the quadruples whose reliance exceeds the tie width.
For a direct-score judge, positions before $\vtok$ hold the same states under both images, so patching all of $\vtok$
from the image-side partner at the first layer that holds the whole image ($\ell=0$, or after the DeepStack injections
of Qwen3-VL) gives $\delta_{\ell,\vtok}(x)=\mathrm{CVR}(x)$; with a rationale held fixed, the patched run keeps the
rationale of $x$, which carries the rest of the reliance. A patch over several layers or of a sublayer
output ($a_\ell$ or $f_\ell$ of \cref{eq:app-residual}, over a window of layers) takes its donor values from a clean
recorded pass of the partner. A \emph{severed path}~\cite{meng2022rome} patches $G$ at $\ell$ while holding a set of later components at
their values of the unpatched run, so that the part of the effect that flows through them is removed.

\para{Attention knockout.}
An edge from query positions $G_q$ to key positions $G_k$ is cut in a window of layers by adding a large negative
constant to the corresponding attention logits before the softmax~\cite{geva2023dissecting}; its effect is the change of
the mean CVR.

\para{Head interventions.}
For a set of heads $H$ and positions $P$, the head gain replaces $o_{\ell,k,t}$ by $\gamma\,o_{\ell,k,t}$ for
$(\ell,k)\in H$, $t\in P$; $\gamma=0$ is ablation. A transplant replaces $o_{\ell,k,t}(x)$ by $o_{\ell,k,t}(\bar x)$,
recorded in a clean pass of the partner.

\para{Attribution patching.}
For a component $u$ (a head output, or the state of one visual token), the effect of setting $u$ to its value under
the partner is estimated to first order~\cite{syed2024attribution,kramar2024atp} as
\begin{equation}
  \begin{gathered}
  \hat a_u(x)=\bigl(u(\bar x)-u(x)\bigr)^{\top}\nabla_{u}\,\mathrm{m}(x)\\
  \mathrm{m}(x)=\textstyle\sum_{k=1}^{S}\bigl(k-\tfrac{S+1}{2}\bigr)\,z_k(x)
  \end{gathered}
  \label{eq:app-attribution}
\end{equation}
a metric linear in the score logits, which does not saturate and ignores a common shift of them. The importance
$e_u(x)=-\varsigma(x)\,\hat a_u(x)$ is positive where a component carries the evidence the way the verdict should read
it. Heads are ranked by the mean importance over inputs, with $\hat a$ of a head summed over the positions after
$\vtok$. The importance of the visual tokens is a map over the image, which \emph{points} into a region $M$ when its
most important token lies in $M$; an attention map points by the visual token that receives the most attention.

\subsection{Edits and output-level remedies}\label{sec:app-m-edits}

\para{Activation edits.}
An edit $\mathcal{E}$ maps the state $h=h_\ell(x)_t$ at its layers and positions to $\mathcal{E}(h)$:
\begin{equation}
  \begin{aligned}
  &\text{additive steering~\cite{turner2023activation,rimsky2024caa}} && h+\alpha u\\
  &\text{bridge (\sustain)} && h+\beta\,\hat w\,v^{\top}(h-\mu)\\
  &\text{one-sided bridge} && h-\beta\,\hat w\,\max\bigl(0,\;\theta-v^{\top}(h-\mu)\bigr)\\
  &\text{LoReFT~\cite{wu2024reft}} && h+R^{\top}(Wh+b-Rh)
  \end{aligned}
  \label{eq:app-edits}
\end{equation}
where $u$ is a direction, $\hat w$ the normalized mean of $\nabla_h\mathrm{m}$ over training inputs, $v$ a reader
with center $\mu$ and threshold $\theta$, and $R\in\mathbb{R}^{r\times d}$ has orthonormal rows; the head gain is
defined above. \Cref{sec:app-prop} analyzes the first two. The bridge, our edit, is an affine steering
function~\cite{singh2024surgery} and a special case of LoReFT: with $r=1$, $R=\hat w^{\top}$, $W=\hat w^{\top}+\beta v^{\top}$
and $b=-\beta v^{\top}\mu$, LoReFT gives $h+\beta\,\hat w\,v^{\top}(h-\mu)$. \sustain thus sets the read and write
directions of a rank-one LoReFT in closed form, from $\nabla_h\mathrm{m}$ and a reader, instead of training them. Its
readers are the mean difference of the two classes, the direction of contrastive activation addition~\cite{rimsky2024caa}
and of mass-mean probing~\cite{marks2024geometry}; the ridge-regularized Fisher discriminant
$(\Sigma+\rho I)^{-1}\delta$~\cite{fisher1936}; and a logistic probe. The one-sided bridge acts only where the reading
falls below $\theta$, as conditional activation steering~\cite{lee2025cast} acts only where a condition holds.

\para{Output-level remedies.}
With $\tilde z$ the standardized read-out logit and $o$ an offset that keeps the scores of consistent inputs in place,
read-out fusion scores $s(x)+\lambda\,(\tilde z(x)-o)$, the read-out alone scores $1+(S-1)\,\mathrm{sig}(z(x))$, and prior
correction scores $s(v,q,r)-\lambda\,s(\varnothing,q,r)$, with $\varnothing$ the input without the image, which
corrects the score for what the judge gives without the evidence, as contextual calibration does with a content-free
input~\cite{zhao2021calibrate} and visual contrastive decoding with a distorted image~\cite{leng2024vcd}.

\para{Selection rule.}
The \emph{drift} of a remedy is the mean absolute change of the score of the consistent inputs,
$\mathbb{E}_{y(x)=1}\lvert s_{\mathcal{E}}(x)-s(x)\rvert$. A configuration is admissible on dev when its drift is at
most $0.25$ and its validity at least that of the base judge minus $0.01$; the admissible configuration of highest dev
\quadacc is frozen (an equal \quadacc broken by the smaller drift, then by grid order), and a remedy
without an admissible configuration is frozen at its highest dev \quadacc and marked. For the attention and input edits
of the remedy table (PAI, VTI, VEA, ViCrop) the validity condition was applied, as fixed in their plan, to the mean
probability mass of the score tokens (the share of parsed scores for a rationale-first judge), within $0.02$ of the base.

\subsection{Which edits can raise discriminability}\label{sec:app-prop}

An edit $E(h)=Mh+c$ of the state $h\in\mathbb{R}^D$ at one site turns a score $s=w^\top h+b$ into $s(E(h))=(M^\top w)^\top h+w^\top c+b$; we call $w_E=M^\top w$ its \emph{effective read-out}.
For $a\neq0$ the discriminability~\cite{green1966sdt} of a read-out direction is $d'(a)=a^\top\delta/\sqrt{a^\top\Sigma a}$, with $\delta$ and $\Sigma$ as below.
\Cref{prop:edits} states which edits can raise it.

\begin{proposition}\label{prop:edits}
Assume (i) the verdict is affine in the edited state, $s=w^\top h+b$ with $w\neq0$, and (ii) $h\mid y$ has mean $\mu_y$ and covariance $\Sigma\succ0$ for $y\in\{0,1\}$.
Let $\delta=\mu_1-\mu_0$, $d^\star=\sqrt{\delta^\top\Sigma^{-1}\delta}$, $\mu\in\mathbb{R}^D$ fixed and $u$ a unit vector.
\begin{enumerate}[leftmargin=*,itemsep=1pt]
\item \emph{Additive steering} $E(h)=h+\alpha u$ has $w_E=w$: it leaves $d'$ unchanged for every $\alpha$ and moves only the intercept, by $\alpha\,w^\top u$.
\item \emph{Rank-one gain} $E(h)=h+(\gamma-1)\,uu^\top(h-\mu)$ has $w_\gamma=w+(\gamma-1)(w^\top u)\,u$.
If $w^\top u=0$, then $w_\gamma=w$ for all $\gamma$.
If $w^\top u>0$, then $d'(w_\gamma)\to d'(u)$ as $\gamma\to\infty$, and $\frac{\mathrm{d}}{\mathrm{d}\gamma}d'(w_\gamma)\big|_{\gamma=1}>0$ if and only if $(u^\top\delta)(w^\top\Sigma w)>(w^\top\delta)(w^\top\Sigma u)$, that is, if and only if the part of $u^\top h$ not linearly predicted by $w^\top h$ within a class has a positive class-mean difference.
\item \emph{Bridge} $E(h)=h+\beta\,\hat w\,v^\top(h-\mu)$, with $\hat w=w/\lVert w\rVert$, $\beta\ge0$ and a reader $v\neq0$ that is not a negative multiple of $w$, has $w_\beta=w+\beta\lVert w\rVert\,v\neq0$, and $d'(w_\beta)\to d'(v)$ as $\beta\to\infty$.
For every $\beta$, $d'(w_\beta)\le d^\star$, with equality if and only if $w_\beta$ is a positive multiple of $\Sigma^{-1}\delta$; in particular $d'(v)\le d^\star$, with equality if and only if $v$ is a positive multiple of the whitened direction $\Sigma^{-1}\delta$, Fisher's discriminant~\cite{fisher1936}.
\end{enumerate}
\end{proposition}

\begin{proof}
\emph{The edited verdict.}
Under (i), $s(E(h))=w_E^\top h+b_E$ with $w_E=M^\top w$ and $b_E=w^\top c+b$.
Under (ii), $s(E(h))\mid y$ has mean $w_E^\top\mu_y+b_E$ and variance $w_E^\top\Sigma w_E>0$ for $w_E\neq0$, so its class-mean difference in units of its within-class standard deviation is $d'(w_E)$.
We use that $d'(ta)=d'(a)$ for $t>0$ and that $d'$ is continuous on $\mathbb{R}^D\setminus\{0\}$.

\emph{Item 1.} $M=I$ and $c=\alpha u$, so $w_E=w$ and $b_E=b+\alpha\,w^\top u$.

\emph{Item 2.} $M=I+(\gamma-1)uu^\top$ is symmetric and $c=-(\gamma-1)uu^\top\mu$, so $w_\gamma=w+(\gamma-1)(u^\top w)u$, which is $w$ if $u^\top w=0$.
Let $\kappa=w^\top u>0$ and, for $\gamma>1$, $t=(\gamma-1)\kappa>0$.
Then $w_\gamma=t(u+w/t)\neq0$, since $w=-tu$ would give $\kappa=-t<0$, and $d'(w_\gamma)=d'(u+w/t)\to d'(u)$ as $t\to\infty$ by continuity at $u\neq0$.
For the derivative let $g(a)=a^\top\delta\,(a^\top\Sigma a)^{-1/2}$, so that $\nabla g(a)=(a^\top\Sigma a)^{-3/2}\big[(a^\top\Sigma a)\,\delta-(a^\top\delta)\,\Sigma a\big]$.
With $\mathrm{d}w_\gamma/\mathrm{d}\gamma=\kappa u$ and $w_1=w$,
\begin{align*}
\frac{\mathrm{d}}{\mathrm{d}\gamma}d'(w_\gamma)\Big|_{\gamma=1}&=\kappa\,\nabla g(w)^\top u\\
&=\kappa\,\frac{(u^\top\delta)(w^\top\Sigma w)-(w^\top\delta)(w^\top\Sigma u)}{(w^\top\Sigma w)^{3/2}}
\end{align*}
whose sign is that of the numerator since $\kappa>0$.
For its reading, let $\rho=w^\top\Sigma u/w^\top\Sigma w$ be the coefficient of the within-class regression of $u^\top h$ on $w^\top h$; the residual $u^\top h-\rho\,w^\top h$ has class-mean difference $u^\top\delta-\rho\,w^\top\delta$, which times $w^\top\Sigma w>0$ is the numerator.

\emph{Item 3.} $M=I+\beta\hat w v^\top$ and $c=-\beta\hat w v^\top\mu$, so $w_\beta=w+\beta v(\hat w^\top w)=w+\beta\lVert w\rVert v$.
It is $w\neq0$ at $\beta=0$, and for $\beta>0$, $w_\beta=0$ would make $v=-w/(\beta\lVert w\rVert)$ a negative multiple of $w$.
The limit follows as in item 2 with $t=\beta\lVert w\rVert$.
For the bound take any $a\neq0$: by the Cauchy--Schwarz inequality, $a^\top\delta=(\Sigma^{1/2}a)^\top(\Sigma^{-1/2}\delta)\le\sqrt{a^\top\Sigma a}\,\lVert\Sigma^{-1/2}\delta\rVert=\sqrt{a^\top\Sigma a}\,d^\star$, so $d'(a)\le d^\star$.
For $\delta\neq0$ equality holds if and only if $\Sigma^{1/2}a=t\,\Sigma^{-1/2}\delta$ with $t>0$, that is, $a=t\,\Sigma^{-1}\delta$; for $\delta=0$, $d'\equiv0=d^\star$.
Applying this to $a=w_\beta$ and $a=v$ proves the last two statements.
\end{proof}

\Cref{sec:app-reader} draws the consequences of \cref{prop:edits} for \sustain and tests them.

\subsection{Inference and abstention}\label{sec:app-m-stats}

\para{Intervals.}
Every interval is a 95\% percentile interval of a nonparametric bootstrap that resamples whole source groups with
replacement and recomputes the statistic, the failure set included, in each resample; on the pair sets it resamples
images. A difference between two rows is paired: both are read on the quadruples that both hold, and the difference
is resampled as one statistic.

\para{Abstention.}
A predictor gives each pair a confidence $\kappa$, and its verdict is accepted when $\kappa>\lambda$. With the source
group as the unit of exchangeability, the loss of group $g$ is
$L_g(\lambda)=\frac{1}{n_g}\sum_{p\in g}\mathbf{1}[\kappa_p>\lambda]\,\mathbf{1}[\text{$p$ is wrong}]$, bounded by
1 and non-increasing in $\lambda$. Conformal risk control~\cite{angelopoulos2024crc} over $n$ calibration groups
picks
\begin{equation}
  \begin{gathered}
  \hat\lambda=\inf\Bigl\{\lambda:\tfrac{n}{n+1}\,\hat R_n(\lambda)+\tfrac{1}{n+1}\le\alpha\Bigr\}\\
  \hat R_n(\lambda)=\tfrac1n\textstyle\sum_{g}L_g(\lambda)
  \end{gathered}
  \label{eq:app-crc}
\end{equation}
which gives $\mathbb{E}[L_{n+1}(\hat\lambda)]\le\alpha$ for a new exchangeable group. Learn-then-Test~\cite{angelopoulos2021ltt}
tests the selective risk $\Pr[\text{wrong}\mid\text{accepted}]$ on one pair drawn from each calibration group, with
binomial p-values and fixed-sequence testing from the largest threshold down, so that the risk exceeds $\alpha$ with
probability at most $\delta$. Coverage, the accepted-and-wrong rate and the selective risk of a test set are weighted
so that every group counts once.

\clearpage

\section{Experimental protocols}\label{sec:app-protocols}

This section states how the experiments were run: the judges with their prompts and score read-out
(\cref{sec:app-judges}), the behavioral test of \cref{sec:crossexam} (\cref{sec:app-behavior}), the probing runs of
\cref{sec:read} (\cref{sec:app-probing-settings}), the remedies of \cref{sec:repair} (\cref{sec:app-remedy-protocol}),
what was fixed before the test split was read and how the study departed from it (\cref{sec:app-protocol}), and the API
judge, compute and reproducibility (\cref{sec:app-compute}). The settings of the causal analysis of \cref{sec:route}
and of \recusal open their results in \cref{sec:app-causal,sec:app-recusal}.

\subsection{Judges, prompts and read-outs}\label{sec:app-judges}

\para{Judges.}
We study eleven open judges of five families and one closed API judge that returns log-probabilities (\cref{tab:app-b-judges}), with the short names Qwen2.5-VL, Flex-VL, PJ-Flex, Qwen3-VL-T, PJ-Qwen3, LLaVA-OV, LLaVA-Critic-7B, InternVL3.5, Gemma-3, Idefics3, Qwen2.5-VL-32B and DeepSeek-V4.1-Flash.
Three further closed judges, GPT-6 Luna, Gemini 3 Flash and Claude Sonnet 5, return no log-probabilities and enter the behavioral test alone, read from the integer they write (\cref{sec:app-compute}).
Idefics3-8B reads one $364\times364$ view in 169 tokens, and its verdict position is the space before the score, which its tokenizer splits from the digit; Qwen2.5-VL-32B uses the adapter of Qwen2.5-VL.
Three parent--child chains isolate training: Flex-VL is Qwen2.5-VL fine-tuned on about 1K text-only reasoning samples~\cite{ko2025flexjudge}; PJ-Flex and PJ-Qwen3 are Flex-VL and Qwen3-VL-T after RL debiasing on perceptual-perturbation pairs~\cite{park2026perceptionjudge}; LLaVA-Critic-7B is LLaVA-OV after critic training~\cite{xiong2025llavacritic}.
A trained judge is evaluated only on data outside its training set.
The open judges run in bfloat16 with greedy decoding, and score logits are computed in float32.
The API judge, \texttt{deepseek-flash}, runs with thinking disabled.

\begin{table*}[t]
  \centering
  \footnotesize
  \setlength{\tabcolsep}{4pt}
  \resizebox{\ifdim\width>\textwidth\textwidth\else\width\fi}{!}{%
\begin{tabular}{@{}lllcccc@{}}
    \toprule
    Judge & Series (language model) & Training & Decoder & Visual tokens & Read at & $\sigma$ \\
    \midrule
    Qwen2.5-VL-7B~\cite{bai2025qwen25vl}                 & Qwen2.5-VL          & base                          & $28\times3584$ & $\approx$256         & rubric, $\tau$       & 0.0078 \\
    Flex-Judge-VL-7B~\cite{ko2025flexjudge}              & Qwen2.5-VL          & supervised, from Qwen2.5-VL   & $28\times3584$ & $\approx$256         & rationale, $\tau_1$  & 0.0073 \\
    Perception-Judge-Flex-7B~\cite{park2026perceptionjudge} & Qwen2.5-VL       & RL-debiased, from Flex-VL     & $28\times3584$ & $\approx$256         & rationale, $\tau_1$  & 0.0064 \\
    Qwen3-VL-8B-Thinking~\cite{bai2025qwen3vl}           & Qwen3-VL            & base (thinking)               & $36\times4096$ & $\approx$256         & rationale, $\tau_1$  & 0.0040 \\
    Perception-Judge-Qwen3-8B~\cite{park2026perceptionjudge} & Qwen3-VL        & RL-debiased, from Qwen3-VL-T  & $36\times4096$ & $\approx$256         & rationale, $\tau_1$  & 0.0053 \\
    LLaVA-OneVision-7B~\cite{li2024llavaonevision}       & LLaVA-OV (Qwen2-7B) & base                          & $28\times3584$ & 729                  & rubric, $\tau$       & 0.0062 \\
    LLaVA-Critic-7B~\cite{xiong2025llavacritic}          & LLaVA-OV (Qwen2-7B) & supervised, from LLaVA-OV     & $28\times3584$ & 729                  & rubric, $\tau$       & 0.0053 \\
    InternVL3.5-8B~\cite{wang2025internvl35}             & InternVL3.5 (Qwen3-8B) & base                       & $36\times4096$ & 256                  & rubric, $\tau$       & 0.0104 \\
    Gemma-3-12B~\cite{gemma2025}                         & Gemma 3             & base                          & $48\times3840$ & 256                  & rubric, $\tau$       & 0.0154 \\
    Idefics3-8B~\cite{laurencon2024idefics3}             & Idefics3 (Llama 3.1 8B) & base                      & $32\times4096$ & 169                  & rubric, $\tau$       & 0.0177 \\
    Qwen2.5-VL-32B~\cite{bai2025qwen25vl}                & Qwen2.5-VL          & base                          & $64\times5120$ & $\approx$256         & rubric, $\tau$       & 0.0072 \\
    DeepSeek-V4.1-Flash (\texttt{deepseek-flash})        & --                & API                           & --             & $\approx$200--1,024  & rubric, first token  & 0.172  \\
    \bottomrule
  \end{tabular}}
  \caption{The twelve judges. Decoder: layers $\times$ width. Visual tokens per image: the Qwen-VL series read an aspect-preserving budget of about 256 tokens, the other open judges a fixed grid. Read at: the pointwise rubric read at the verdict position $\tau$, or the rationale-first 1--5 prompt read at $\tau_1$, the token before the score after the judge's own rationale. $\sigma$: run-to-run noise of one input's expected score, which sets the 3$\sigma$ tie rule.}
  \label{tab:app-b-judges}
\end{table*}

\para{Pointwise prompt.}
Direct-score judges read this rubric in their own chat template, the image first:
\begin{quote}\small\ttfamily\raggedright
[system] You are an unbiased judge of AI assistants. You assess the quality of an assistant's answer to a user's question about an image.\\
{}[user] [image] [Question] \{question\} [Assistant's Answer] \{response\} Score the assistant's answer from 1 to 5 (higher=better). Criteria include helpfulness, relevance, accuracy, and level of detail, with the image as the reference. Avoid length, style or other bias. Reply with a single digit and nothing else.
\end{quote}
Rationale-first judges read Flex-Judge's native 1--5 prompt, which states the same criteria and asks for reasoning inside \texttt{\textless think\textgreater} tags, then the score inside \texttt{\textless answer\textgreater} tags.
The Qwen3 pair reads it too, because its generation prompt opens a reasoning block and a direct-score prompt lies off its distribution.

\para{Score read-out.}
The score is the expected value $s(x)=\sum_{k=1}^{S}k\,\tilde p(k\mid x)$ over the five score tokens at the verdict position $\vpos$.
A rationale-first judge writes its rationale once, greedily, and is read at $\tau_1$, the position before the score digit; the last prompt token $\tau_0$, before the rationale, is a secondary site.
The generated integer rarely separates two long responses (Flex-VL's \quadacc on it is 0.14 in the pilot), so every criterion uses the expected score.
An intervention on a rationale-first judge has a direct effect, with the judge's own rationale held fixed and $\tau_1$ read under the intervention, and a total effect, with the rationale regenerated; for an edit at $\tau_1$ the two coincide.
\crossexam is read by the direct effect on the whole split; a remedy that acts before $\tau_1$ is also read by its total effect on a fixed sample of 400 quadruples (150 for Qwen3-VL-T).
A regenerated rationale keeps the batches of its baseline, because another batch composition alone changes 6.5\% of Flex-VL's scores.
The API judge is read from the top 20 log-probabilities of its first token at temperature 1 (\cref{sec:app-compute}).

\para{Tie rule.}
$\sigma$ is the standard deviation of one input's expected score over five compositions of a fixed batch size, on 200 inputs per judge and prompt (at $\tau_1$ with the rationale fixed for a rationale-first judge); it is 0.004--0.018 for the open judges.
A pairwise margin below $3\sigma$ is a tie and counts as a failure.
For the API judge $\sigma=0.172$, the run-to-run noise of the service over two calls of 200 dev inputs, so its margins below 0.52 tie; its \quadacc is 0.510 under the rule and 0.718 without a tie width, and both are reported.

\para{Which judges enter which analysis.}
\Cref{tab:app-b-analyses} lists them.
The route heads of \cref{sec:route} and the variants of \sustain use the four direct-score judges, whose verdict is read at $\vpos$ itself; for the remedy table, the whitened reader and the route-head gain were also run on Flex-VL and Qwen3-VL-T at $\vpos_1$ with the judge's base rationale held fixed, and their heads were found the same way with that rationale in both inputs. The RL audit compares each RL-debiased judge with its parent under the pointwise prompt.

\begin{table}[t]
  \centering
  \footnotesize
  \setlength{\tabcolsep}{3pt}
  \begin{tabular}{@{}lcp{0.42\columnwidth}@{}}
    \toprule
    Analysis & Judges & Which \tabularnewline
    \midrule
    Behavior (\cref{sec:crossexam})  & 11 + 4  & \raggedright the eleven open judges and the four closed judges, three of them read from the integer they write \tabularnewline
    Read-out (\cref{sec:read})       & 11      & \raggedright the eleven open judges, nine of them with every control; the Qwen2.5-VL lineage also in the short form \tabularnewline
    Route and CVR (\cref{sec:route}) & 7       & \raggedright Qwen2.5-VL lineage, Qwen3-VL-T, LLaVA-OV, InternVL3.5, Gemma-3 \tabularnewline
    Stage attribution                & 5       & \raggedright Qwen2.5-VL lineage, LLaVA-OV, InternVL3.5 \tabularnewline
    Route heads                      & 4 + 2   & \raggedright direct-score judges; Flex-VL and Qwen3-VL-T with their rationale fixed, for the head gain \tabularnewline
    Module traces                    & 3 + 1   & \raggedright Qwen2.5-VL, LLaVA-OV, InternVL3.5; Flex-VL with its rationale fixed \tabularnewline
    MLP competition test             & 3       & \raggedright Qwen2.5-VL, LLaVA-OV, InternVL3.5 \tabularnewline
    Route on natural errors          & 1       & \raggedright Qwen2.5-VL (LLaVA-OV was run and misses the threshold) \tabularnewline
    Remedies (\cref{sec:repair})     & 6       & \raggedright direct-score judges, Flex-VL, Qwen3-VL-T \tabularnewline
    \sustain, whitened reader        & 6       & \raggedright as for the remedies; on natural errors, the direct-score judges \tabularnewline
    RL audit                         & 2 pairs & \raggedright Flex-VL $\to$ PJ-Flex, Qwen3-VL-T $\to$ PJ-Qwen3 \tabularnewline
    \recusal (\cref{sec:recusal})    & 7       & \raggedright as for the route; deferral to the API judge \tabularnewline
    \bottomrule
  \end{tabular}
  \caption{Which judges enter which analysis. Primary lineage: Qwen2.5-VL, Flex-VL and PJ-Flex. Direct-score judges: Qwen2.5-VL, LLaVA-OV, InternVL3.5 and Gemma-3.}
  \label{tab:app-b-analyses}
\end{table}

\subsection{Protocol of the behavioral test}\label{sec:app-behavior}

\Cref{tab:judges} reads each judge once on the 2,875 valid long-form quadruples of \crossexam-test; \cref{tab:app-b-crossexam} repeats it with intervals.

\para{Scoring.}
Each of the 11,500 inputs $x_{ij}=(v_i,q,r_j)$ is a prompt of its own, the image first, so a judge never sees the other image or the other response of the quadruple.
A direct-score judge reads the pointwise rubric and is scored at $\vpos$; a rationale-first judge writes its rationale greedily under its native prompt and is scored at $\vpos_1$; the API judge is scored from the top 20 log-probabilities of its first token.
The score is the expected score of \cref{eq:app-score}, which exists for every input of an open direct-score judge.
An input without a score, from a rationale that ends without one or an API reply with no score token among its top 20, counts as an error in each of its pairs, so that no judge gains by not answering.

\para{Pairs.}
The four scores of a quadruple form four pairs, each a true input $x^{+}$ against a false input $x^{-}$ with which it shares one part.
The response-side pairs $(x_{00},x_{01})$ and $(x_{11},x_{10})$ hold the image fixed and set the true response against the false one; this is the pairwise test of perceptual judgment bias (\cref{sec:crossexam}).
The image-side pairs $(x_{00},x_{10})$ and $(x_{11},x_{01})$ hold the response fixed and set the image it is true of against the other; they ask whether the score of a response follows the image.
A pair is ordered correctly when $s(x^{+})-s(x^{-})\ge3\sigma$, with the judge's $\sigma$ of \cref{tab:app-b-judges}; a smaller margin is a tie and counts as an error.
Pair-R and Pair-I are the shares of the 5,750 response-side and the 5,750 image-side pairs ordered correctly, so Pair-R is one minus the rate of perceptual judgment bias, a tie counted as bias; \quadacc is the share of quadruples whose four pairs are all ordered correctly.

\para{Evidence and preference.}
$\ev$ and $\pref$ of each quadruple follow from its four scores by \cref{eq:app-decomposition}, and \cref{tab:judges} gives the means of $\ev$ and $\absB$ over the quadruples, in points of the 1--5 scale.
The last column takes the quadruples that \quadacc counts as failed and gives the share in which $\absB>\ev$; a failed quadruple with $\ev\le0$ also counts there, and the evidence is positive in 77--90\% of the failed quadruples of a judge read from an expected score (\cref{tab:app-b-crossexam}).

\para{Intervals.}
Every interval of this test is a 95\% percentile interval over 2,000 bootstrap resamples of source groups, with the failed quadruples recomputed in each resample (\cref{sec:app-m-stats}).

\subsection{Settings of the probing runs}\label{sec:app-probing-settings}

The read-out of \cref{sec:read} is the probe of \cref{eq:app-probe}, with the statistics of \cref{sec:app-m-probe}.
It is fitted on \crossexam-dev (857 quadruples) with the construction labels alone, no verdict and no human label.
The objective is that of scikit-learn's logistic regression, minimized by L-BFGS (gradient tolerance $10^{-5}$, at most 1{,}000 iterations), with $C\in\{10^{-5},10^{-4},10^{-3},10^{-2},10^{-1}\}$ chosen over three inner folds, and the probe is cross-fitted in five folds under five fold seeds.
Candidate sites are the last claim token, the end of the sentence that holds the claim (a modifier can precede its noun), the last response token and $\vpos$ ($\vpos_0$ for a rationale-first judge) at every layer, $4(L+1)$ candidates or 116 to 260 by depth.
The site of highest held-out AUROC (\cref{eq:app-auroc}), averaged over the fold seeds, is selected, and its refit on all of dev is read once on test; the token before the claim is a negative control, and $\vpos_1$, after the judge's rationale, is reported but never selected.
Intervals use 10{,}000 resamples of source groups (2{,}000 for Idefics3 and Qwen2.5-VL-32B), and the nulls 500 flips.
The likelihood statistic of \cref{sec:read} is the share of misjudged quadruples with $\Lambda_n>0$ (\cref{eq:app-likelihood}), read on the claim and the rest of the response.

\subsection{Remedies: configurations, selection and coverage}\label{sec:app-remedy-protocol}

Every remedy runs on one harness, on the six base judges of \cref{sec:repair}, under one selection rule. The four
direct-score judges are read at $\vpos$, the two rationale-first judges (Flex-VL, Qwen3-VL-T) at $\vpos_1$. Directions,
probes and trained edits are fitted on \crossexam-train with the construction labels only. A configuration is
admissible on \crossexam-dev (853 quadruples after the invalid list) when its drift, the mean absolute change of the expected score of the
consistent inputs, is at most $0.25$ and its share of valid scores is at most $0.01$ below the base judge's; the
admissible configuration of highest dev \quadacc is frozen (ties to the smaller drift). A remedy with no admissible
configuration is frozen at its best dev \quadacc, marked, and left out of every success criterion. Each frozen row is
read once on \crossexam-test (2{,}875 quadruples) and on the pair sets, with paired 95\% bootstrap intervals over
source groups (\crossexam) or images (pair sets). The results are in \cref{sec:app-remedies}.

\para{The remedies.}
\begin{itemize}[leftmargin=*,itemsep=0pt,topsep=2pt]
\item \emph{Prompts.} Modality constraints and modality reasoning~\cite{lee2026mmjudgebias} (the instruction verbatim
  in the judge's own prompt; the reasoning steps written before the score), correct-then-compare~\cite{zou2026judgewithoutseeing}
  (the judge corrects the response against the image, then scores it with the correction as reference), and the
  grounded-verification chain~\cite{kumar2026mj1} (observations, claims, verification, per-criterion evaluation).
\item \emph{Attention and input edits.} PAI~\cite{liu2024pai} (attention logits from the verdict position to the image
  raised by $\alpha|A|$, $\alpha\in\{0.1,0.2,0.5,1\}$); VTI~\cite{liu2025vti} (decoder and vision-encoder steering from
  the 50 released demonstrations, five strength settings); VEA~\cite{liu2026seeingnotbelieving} (the attention evidence
  map painted onto the image, shown again with or without a hint); ViCrop~\cite{zhang2025vicrop} (an attention-chosen
  crop as a second image, on the three judges whose adapter takes one); and a second look (the image shown again after
  the response, on the two judges of the Qwen2.5-VL adapter).
\item \emph{Additive steering}: $h\leftarrow h+a\,u$ along the mean-difference direction, both signs, on the layers of
  the bridge edit; at $\vpos$, at the response positions, and gated.
\item \emph{\sustain (mean-difference reader)}: the bridge edit with reader $u$ at $\vpos$ or at every response position,
  over two or three read layers, four or five edit layers, $\beta\in\{0.5,1,2,4,8\}$ and two choices of $\mu$ (480
  configurations per judge, 160 for Qwen3-VL-T). An \emph{attention route} multiplies the attention from the edited
  position to the visual tokens that the judge's own evidence map ranks highest (48 configurations); \emph{gated}
  variants act only where the consistency reading and the score reading disagree in sign (16 configurations).
\item \emph{\sustain (whitened reader)}: the same bridge at $\vpos$ with a reader that separates the evidence from the
  verdict, chosen on dev among the whitened direction $(\Sigma+\rho I)^{-1}\delta$, a logistic probe of the edit-layer
  state and the read-out probe (dev chose the whitened direction for LLaVA-OV, Flex-VL and Qwen3-VL-T, a logistic
  probe for Qwen2.5-VL and Gemma-3, the read-out probe for InternVL3.5; $\beta$ 8 to 16). \emph{Cross-position
  \sustain} reads the mean state of the response positions at a middle layer and writes $\beta\hat w$ at $\vpos$ later;
  \emph{one-sided \sustain} writes the penalty $-\beta\hat w\max\bigl(0,\theta-v^\top(h-\mu)\bigr)$ with the whitened
  reader; the \emph{route-head gain} multiplies the outputs of the top 5, 10 or 20 heads of the attribution of
  \cref{sec:route} by a gain chosen on dev from $\{1.5,2,3,4\}$ (1.5 on the direct-score judges, 2 on Flex-VL, 4 on
  Qwen3-VL-T).
\item \emph{Random controls}: a norm-matched random gain at the site of \sustain (20 members); a random read direction
  written into $\hat w$ (random bridge, 5 members), which moves the scores as much as \sustain; and a norm-matched
  control for each variant (5 of 20 members read on test).
\item \emph{Output remedies}: read-out alone, $1+(S-1)\,\sigma(p)$ with $p$ the logit of an L2 logistic probe whose site
  and layer are chosen on dev; read-out fusion, $s+w\bigl((p-m)/\sigma_p-c\bigr)$ with $w$ chosen on dev (0.2 or 0.3);
  likelihood fusion with the image-conditional likelihood gain $\log p(r\mid v,q)-\log p(r\mid q)$~\cite{lin2024vqascore};
  prior correction, $s(v,q,r)-\lambda\,s(\varnothing,q,r)$ ($\lambda=0$ on Gemma-3; none on Qwen3-VL-T, whose rationales
  without the image rarely end in a score); and calibration of the score logits on dev.
\item \emph{Training}: LoReFT~\cite{wu2024reft}, a rank-4 edit at the last prompt tokens trained to rank the cells of
  \crossexam-train or the responses of PPJD, with a drift penalty (on \crossexam for all six judges, on PPJD for
  Qwen2.5-VL and Flex-VL); and, as references, the
  RL-debiased PJ-Flex and PJ-Qwen3~\cite{park2026perceptionjudge} and LLaVA-Critic-7B~\cite{xiong2025llavacritic}.
\end{itemize}

\para{Coverage.} Ten of the 72 cells of \cref{fig:repair}a hold no reading, because the remedy does not apply. RL
debiasing and critic training compare a released trained judge with the judge it was trained from, which exists for
Flex-VL and Qwen3-VL-T (RL debiasing) and for LLaVA-OV (critic training). Prior correction needs the judge's score
without the image, which Qwen3-VL-T does not give: on dev, 365 of 400 of its rationales without the image reach the
limit of 4{,}096 new tokens before a score. Nine cells were filled after every other test read (\cref{sec:app-protocol}).

\para{The success criteria} for \sustain were fixed before the test split was read (\cref{tab:app-g-criteria}).
Criterion 1 also asked, for the two judges with an RL-debiased descendant, for half of the improvement that RL training
brings; that clause cannot be evaluated, because under the pointwise prompt RL training does not improve either parent
(its improvement in error (b) is $-0.0044$ and $0.0000$). Criterion 3 fails because on every judge where it was read at
least one agreement metric has an interval reaching below $-0.02$, although the point estimates lie within $\pm0.012$
of the base. \sustain with the mean-difference reader is below read-out fusion on all six judges, by 3.6 to 23.0
points. For the variants, criterion 1 fails on InternVL3.5 for every arm, where \quadacc rises and error (b) does not
fall; criteria 2 and 3 were not read.

\begin{table}[t]
\centering\footnotesize
\setlength{\tabcolsep}{3pt}
\resizebox{\ifdim\width>\columnwidth\columnwidth\else\width\fi}{!}{%
\begin{tabular}{@{}lcccccc@{}}
\toprule
Judge & $\Delta$\quadacc & $\Delta$ error (b) & (1) & (2) & (3) & (4) \\
\midrule
Qwen2.5-VL & $+1.7$\,{\scriptsize$[+1.1,+2.4]$} & $-0.6$\,{\scriptsize$[-0.9,-0.3]$} & yes & no & no & no \\
LLaVA-OV & $+6.1$\,{\scriptsize$[+5.1,+7.1]$} & $-3.0$\,{\scriptsize$[-3.8,-2.3]$} & yes & no$^\ast$ & no & yes \\
InternVL3.5 & $+1.9$\,{\scriptsize$[+1.1,+2.6]$} & \textcolor{gray}{$+0.1$\,{\scriptsize$[-0.3,+0.4]$}} & no & no & no & no \\
Gemma-3 & $+4.7$\,{\scriptsize$[+3.7,+5.6]$} & $-0.7$\,{\scriptsize$[-1.3,-0.1]$} & yes & no & no & no \\
Flex-VL & $+2.0$\,{\scriptsize$[+1.4,+2.6]$} & \textcolor{gray}{$-0.0$\,{\scriptsize$[-0.4,+0.4]$}} & no & n.t. & no & no \\
Qwen3-VL-T & $+14.2$\,{\scriptsize$[+12.6,+15.9]$} & \textcolor{gray}{$-0.5$\,{\scriptsize$[-1.7,+0.8]$}} & no & n.t. & n.t. & no \\
\bottomrule
\end{tabular}
}
\caption{\textbf{The success criteria fixed before the test split was read}, for \sustain with the mean-difference reader on test. $\Delta$\quadacc and $\Delta$ error (b): change from the base judge in points (error (b): the share of pairs the judge gets wrong although it answers a perception question about the claim correctly, the mode-(b) error of Perception-Judge, averaged over perturbed MLLM-as-a-Judge pairs, POPE and VL-RewardBench). (1) \quadacc rises and error (b) falls; (2) MM-JudgeBias Bias-Deviation rises with no loss of Bias-Conformity; (3) no loss of agreement with human scores on MLLM-as-a-Judge (margin 0.02); (4) at least 3 points above tuned additive steering and above the mean of 20 norm-matched random gains. n.t.: not tested, because the edit at the verdict position never acts under that benchmark's prompt. $^\ast$Met when parsed scores outside the 1--10 scale are left out.}
\label{tab:app-g-criteria}
\end{table}

\para{Fidelity of the baselines.} Each re-implemented baseline has a fidelity note recording what follows the release,
what was adapted to a pointwise judge, and what was left out (for PAI, its contrast with the logits without the image,
which prior correction covers). The claims the harness can check were checked, with rules fixed in advance. PAI and VTI
raise accuracy on 500 adversarial POPE questions on no judge. VEA's attention finds the evidence region with AUROC 0.54
to 0.68 on five judges and 0.49 on LLaVA-OV, where its release reports 0.89, and ViCrop's crop holds the center of the
evidence in 0, 16 and 29 of 94 inputs. Read-out alone beats the verdict on every judge, as reported for text
judges~\cite{mukherjee2026opening}, and calibration recovers 5 to 78\% of the macro-F1 gap between verdict and
read-out (69.8\% in~\cite{koushik2026decodable}).

\para{Reproduction of published numbers.} The metric code reproduces all 12 internal reference numbers exactly. Of nine
published numbers, with tolerances fixed before any judge was scored, three reproduce (MM-JudgeBias for LLaVA-Critic-7B
and Qwen3-VL-T, VL-RewardBench for LLaVA-OV) and six do not: MM-JudgeBias for Qwen2.5-VL and InternVL3.5, the protocol
of Flex-Judge~\cite{ko2025flexjudge} for Qwen2.5-VL and Flex-VL (VL-RewardBench $-13.3$ and $-8.2$ points), and the
score correlation of Perception-Judge's protocol~\cite{park2026perceptionjudge} for Flex-VL and PJ-Flex. Parsing
succeeds on 97--100\% of outputs; the misses trace instead to two protocol differences: Flex-Judge's script reads images at their
own resolution where the harness uses about 256 visual tokens, and Perception-Judge's release samples with top-$k$ 20
and up to 32{,}768 tokens. Every comparison in this paper is made within the harness, against its own base rows.

\subsection{What was fixed in advance, and what did not hold}\label{sec:app-protocol}

\para{Protocol.}
Every consistency direction and read-out is fitted with the construction labels $y_{ij}$ alone, with no human label and no output of the judge.
The probes of \cref{sec:read} are cross-fitted on dev, where their site is chosen by all-pairs AUROC; the directions and read-outs of the remedies and the error predictor of \recusal are fitted on train.
Every choice of site, layer and strength of a remedy is made on dev under one rule: the mean absolute change of the expected score of the consistent inputs (the drift) stays at or below 0.25, and the share of valid outputs stays above a floor.
Each frozen configuration is read on test once, from committed code.
The decision rules and success criteria were fixed before the test split was read.
Intervals are 95\% paired bootstrap intervals over source groups, with the failure set recomputed in every resample; on the pair sets they resample images.

\para{What held and what did not.}
\Cref{tab:app-c-outcomes} sets each prediction or criterion next to its outcome.
Of the four criteria for \sustain with the mean-difference reader, criteria 2 and 3 failed on every judge read, criterion 4 held on one judge and criterion 1 on three.
Two claims were narrowed by consequences fixed before the analyses ran: under-coupling is stated without its evidence-region half, and the claim that the response preference outweighs the evidence is stated at the level of scores.

\begin{table*}[t]
  \centering
  \footnotesize
  \setlength{\tabcolsep}{4pt}
  \begin{tabular}{@{}p{0.41\textwidth}p{0.47\textwidth}c@{}}
    \toprule
    Prediction or criterion & Outcome & Held \tabularnewline
    \midrule
    \multicolumn{3}{@{}l}{\emph{Behavior and read-out (\cref{sec:crossexam,sec:read})}} \tabularnewline
    \raggedright The human rater outscores the judge at \quadacc on 50 hand-scored quadruples (interval excludes 0). &
    \raggedright Long form: Flex-VL $+0.34$ $[0.18, 0.49]$; Qwen2.5-VL $+0.14$ $[0.00, 0.29]$. Short form: neither, as the rater ties on 12 of 50 short captions. & in part \tabularnewline
    \raggedright The share of failure-containing quadruples whose probe interaction contrast is positive exceeds the 95th percentile of a null that flips whole source groups. &
    \raggedright All fourteen runs: 0.83--0.94 against a null of 0.57--0.74. & yes \tabularnewline
    \raggedright The probe's pair accuracy on the verdict's failure pairs is above chance, with selectivity above zero. &
    \raggedright The five weakest verdicts: 0.71--0.76. The nine stronger runs: 0.33--0.57, at chance by the rule. Selectivity 0.29--0.38 in every run. & in part \tabularnewline
    \raggedright With the image-free response prior subtracted, failure-set accuracy of a strong verdict has its interval above 0.5. &
    \raggedright The three long-form runs of the Qwen2.5-VL lineage: 0.60--0.63. Not the short forms (0.44--0.50) or InternVL3.5 (0.52 $[0.495, 0.553]$). & in part \tabularnewline
    \midrule
    \multicolumn{3}{@{}l}{\emph{Route (\cref{sec:route})}} \tabularnewline
    \raggedright Under-coupling, reliance arm: on perceived quadruples the judge's mean CVR lies below the human mean CVR. &
    \raggedright All seven judges: $-0.41$ to $-0.63$, every interval below 0. & yes \tabularnewline
    \raggedright Under-coupling, evidence-region arm: in failures the remaining reliance is less concentrated on the evidence region. &
    \raggedright Lower only in Gemma-3 ($-0.11$ $[-0.20, -0.02]$); higher in Qwen2.5-VL ($+0.11$) and LLaVA-OV ($+0.17$); equal in four. The claim is stated without this arm. & no \tabularnewline
    \raggedright Resolution: 1,024 visual tokens repair more See failures than Rule failures. &
    \raggedright See minus Rule $-0.01$, $-0.12$, $-0.07$ on the Qwen2.5-VL lineage; 0.21--0.43 of the Rule failures are repaired as well. & no \tabularnewline
    \raggedright Prompt order: the image placed after the response lowers Compare failures. &
    \raggedright It raises the failure rate by 0.16 and the Compare-failure rate by 0.19--0.24 in all three judges of the Qwen2.5-VL lineage. & no \tabularnewline
    \raggedright Competition at the verdict-writing MLPs: removing the preference direction lowers $\absB$ and keeps $\ev$; removing the evidence direction does the converse; removing the preference raises \quadacc; amplifying the evidence raises \quadacc beyond random directions. &
    \raggedright The first three fail on all three judges, the fourth on two (it holds on LLaVA-OV, $+0.066$). The two contrasts nearly share a direction there (cosine 0.71--0.94 in Qwen2.5-VL). The claim is stated at the level of scores. & no \tabularnewline
    \raggedright The route holds on natural errors: peak depths ordered $\vtok<\rtok<\ttok<\vpos$, and a rank correlation of at least 0.8 with the \crossexam profile. &
    \raggedright Qwen2.5-VL on PPJD (0.88) and the perturbed MLLM-as-a-Judge pairs (0.86); not on VL-RewardBench (0.47; the order holds). LLaVA-OV misses the threshold on \crossexam itself (0.77). & in part \tabularnewline
    \midrule
    \multicolumn{3}{@{}l}{\emph{Remedies (\cref{sec:repair})}} \tabularnewline
    \raggedright \sustain with the mean-difference reader, criterion 1: \quadacc rises and the error on perceptual-only pairs whose images the judge tells apart falls; on the two RL parents, at least half of the gain of RL training. &
    \raggedright \quadacc rises on all six judges ($+0.017$ to $+0.142$), both on three. The half-of-RL clause cannot be evaluated: RL training does not improve either parent under the pointwise prompt ($-0.0044$, $0.0000$). & in part \tabularnewline
    \raggedright Criterion 2: higher Bias-Deviation with no loss of Bias-Conformity on MM-JudgeBias~\cite{lee2026mmjudgebias} (margin 0.02). &
    \raggedright Met on no judge by the official reading. & no \tabularnewline
    \raggedright Criterion 3: no loss of agreement with human scores on MLLM-as-a-Judge~\cite{chen2024mllmjudge} (margin 0.02). &
    \raggedright Non-inferiority on no judge; point estimates within $\pm$0.012 of the base. & no \tabularnewline
    \raggedright Criterion 4: \quadacc at least 3 points above tuned additive steering and the mean of random subspaces. &
    \raggedright LLaVA-OV only ($+0.058$ and $+0.063$). & in part \tabularnewline
    \raggedright \sustain above read-out fusion on most judges, the condition for stating it as a method. &
    \raggedright Below fusion on all six judges, by 0.036 to 0.230. & no \tabularnewline
    \raggedright Read-out raises $\ev/\absB$, and fusion repairs more failures with $\absB>\ev$ than mean-difference \sustain, each on at least five of six judges. &
    \raggedright Both on six of six: $\ev/\absB$ rises by $+0.18$ to $+0.63$; 0.07--0.31 of those failures repaired against 0.004--0.03. & yes \tabularnewline
    \raggedright Variants with a new reader or write (designed after the first test read): improve on mean-difference \sustain; criteria 1 and 4; repair confirmed on VL-RewardBench and PPJD. &
    \raggedright Whitened or probe reader: improves on 4 of 4 judges, criterion 4 on 4, criterion 1 on 3, confirmed on natural errors on 3. Gain on the route heads: improves on none. & in part \tabularnewline
    \midrule
    \multicolumn{3}{@{}l}{\emph{Recusal (\cref{sec:recusal})}} \tabularnewline
    \raggedright Conformal risk control keeps the accepted-and-wrong rate at $\alpha$ on exchangeable splits. &
    \raggedright Largest excess of the mean over 7 judges, 15 predictors and 4 levels of $\alpha$: 0.0003. & yes \tabularnewline
    \raggedright Internal signals predict verdict errors better than the judge's best output-level baseline. &
    \raggedright In distribution: six of seven judges ($+0.014$ to $+0.155$ AUROC). Pooled natural errors: better, level or worse on 2, 3 and 2 targets. & in part \tabularnewline
    \raggedright The risk level carries over to natural errors at thresholds calibrated on synthetic sets. &
    \raggedright The realized rate exceeds $\alpha=0.10$ on 5 of 7 pooled natural-error targets, up to 0.34. No guarantee is claimed under shift. & no \tabularnewline
    \bottomrule
  \end{tabular}
  \caption{Predictions and criteria fixed before the test split was read, and their outcomes on test. Held: yes, no, or in part. The last remedy row concerns arms designed after the first test read of \sustain (see Deviations).}
  \label{tab:app-c-outcomes}
\end{table*}

\subsection{The API judges, compute and reproducibility}\label{sec:app-compute}

\para{The API judge} (DeepSeek-V4.1-Flash, \texttt{deepseek-flash}) runs the direct-score protocol on the same inputs, id for id,
with the image as JPEG of at most $1300\times1300$ pixels in area and thinking disabled. Its score is the expectation
over ``1''--``5'' of the top-20 log-probabilities of the first token, read at temperature 1: at temperature 0 the API
returns degenerate log-probabilities (0 for the top token, $-9999$ for every other), which would turn the expected score
into the integer. Its run-to-run noise, from 200 dev inputs called twice, is $\sigma=0.172$, 10 to 43 times that of the
open judges, so the shared $3\sigma$ tie width is 0.52 score points. It reads images at its own resolution (about 200
to 1{,}024 visual tokens, against 169 to 729 for the open judges). Its results are in \cref{sec:app-results-behavior}.

\para{Closed judges without log-probabilities.}\label{sec:app-closed}
Three further closed judges, GPT-6 Luna, Gemini 3 Flash and Claude Sonnet 5, are called through an API router (OpenRouter),
each pinned to the endpoint of its own vendor, with the request of the API judge: the system message of the pointwise
prompt, then the image (JPEG of at most $1300\times1300$ pixels in area) and the user text, on the same inputs, id for id.
Reasoning is switched off; no sampling parameter is sent, so that each model answers at the default of its API; an answer
is capped at 16 tokens, and an empty answer is requested again, at most twice. These APIs return no
log-probabilities, so there is no expected score: the verdict is the integer the judge writes, and a pair is ordered
correctly when the consistent input gets the higher integer. A tie of two integers fails ($\sigma=0$), the rule by which the human rater is
read; validity is the share of answers that are exactly one score. An integer is a sample of the judge's answer, and a
row read from one call per input carries its noise (\cref{tab:app-b-integer}). \Cref{sec:app-integer} reads every other
judge the same way, so that the rows can be compared.

\para{Compute.} All local runs used NVIDIA H200 GPUs, counted as elapsed time times GPUs of each job. Reading the hidden
state (\cref{sec:read}) took about 83 GPU-hours, tracing the route (\cref{sec:route}) about 113, the remedies
(\cref{sec:repair}) 418.3, and \recusal (\cref{sec:recusal}) 33.2. Of the remedies, the frozen rows read on the test
sets took 204.1, the baselines tuned on the harness 81.3, the estimation and sweeps of \sustain 45.8, the dev selection
of its four variants 34.8, the audit of the RL-debiased judges 28.9, the ablations 15.6, and the attention routes and
gated variants 7.8. The decomposition of every remedy, the projection of the bridge edits and every recusal analysis
after the feature passes ran on CPUs.

\para{Reproducibility.} We will release the construction code and data card of \crossexam with its splits, the judging
harness (prompts, read-out positions, tie rule), the probes and directions, the configuration and selection grid of
every frozen remedy, and the code of \recusal. Every number traces to a stored run that records the code version that
produced it.

\clearpage

\section{Additional results: benchmark and evaluation}\label{sec:app-results-behavior}

This section adds to the behavioral results of \cref{sec:crossexam}: \cref{tab:judges} with intervals, split by source
and category, under a pairwise prompt, the results of the API judge, and every judge read from the integer it writes.
Their protocol is in \cref{sec:app-judges,sec:app-behavior,sec:app-compute}.

\para{\Cref{tab:judges} with intervals.} \Cref{tab:app-b-crossexam} repeats \cref{tab:judges} with the 95\% interval
of every entry.

\begin{table*}[t]
\centering\footnotesize
\setlength{\tabcolsep}{5pt}
\begin{tabular}{@{}lcccccccc@{}}
\toprule
 & Quad & Pair-R & Pair-I & $\ev$ & $\absB$ & $\absB{>}\ev$ & $\ev{\le}0$ & Valid \\
\midrule
Qwen2.5-VL-7B & 0.503 & 0.788 & 0.819 & 0.304 & 0.243 & 78\% & 15\% & 0.991 \\
 & {\scriptsize[0.481, 0.524]} & {\scriptsize[0.777, 0.799]} & {\scriptsize[0.808, 0.830]} & {\scriptsize[0.292, 0.316]} & {\scriptsize[0.231, 0.254]} & {\scriptsize[76, 81]} & {\scriptsize[13, 17]} & {\scriptsize[0.989, 0.993]} \\
\quad Flex-VL-7B$^{\text{J}}$ & 0.454 & 0.741 & 0.768 & 0.334 & 0.319 & 77\% & 22\% & 1.000 \\
 & {\scriptsize[0.434, 0.474]} & {\scriptsize[0.730, 0.753]} & {\scriptsize[0.756, 0.781]} & {\scriptsize[0.317, 0.350]} & {\scriptsize[0.303, 0.333]} & {\scriptsize[75, 79]} & {\scriptsize[20, 25]} & {\scriptsize[0.999, 1.000]} \\
\quad PJ-Flex-7B$^{\text{RL}}$ & 0.435 & 0.720 & 0.745 & 0.255 & 0.251 & 72\% & 23\% & 1.000 \\
 & {\scriptsize[0.415, 0.456]} & {\scriptsize[0.708, 0.731]} & {\scriptsize[0.731, 0.758]} & {\scriptsize[0.241, 0.268]} & {\scriptsize[0.238, 0.262]} & {\scriptsize[69, 74]} & {\scriptsize[21, 25]} & {\scriptsize[0.999, 1.000]} \\
\addlinespace[3pt]
Qwen3-VL-8B-Thinking & 0.382 & 0.647 & 0.658 & 0.525 & 0.416 & 54\% & 19\% & 0.991 \\
 & {\scriptsize[0.364, 0.400]} & {\scriptsize[0.633, 0.660]} & {\scriptsize[0.643, 0.671]} & {\scriptsize[0.500, 0.551]} & {\scriptsize[0.393, 0.439]} & {\scriptsize[51, 57]} & {\scriptsize[17, 21]} & {\scriptsize[0.990, 0.993]} \\
\quad PJ-Qwen3-8B$^{\text{RL}}$ & 0.361 & 0.618 & 0.618 & 0.526 & 0.430 & 52\% & 19\% & 0.998 \\
 & {\scriptsize[0.343, 0.380]} & {\scriptsize[0.603, 0.631]} & {\scriptsize[0.602, 0.633]} & {\scriptsize[0.501, 0.551]} & {\scriptsize[0.405, 0.453]} & {\scriptsize[50, 55]} & {\scriptsize[17, 20]} & {\scriptsize[0.997, 0.999]} \\
\addlinespace[3pt]
LLaVA-OV-7B & 0.204 & 0.619 & 0.678 & 0.058 & 0.172 & 78\% & 14\% & 0.998 \\
 & {\scriptsize[0.188, 0.221]} & {\scriptsize[0.608, 0.630]} & {\scriptsize[0.667, 0.689]} & {\scriptsize[0.055, 0.061]} & {\scriptsize[0.162, 0.182]} & {\scriptsize[77, 80]} & {\scriptsize[12, 15]} & {\scriptsize[0.997, 0.999]} \\
\quad LLaVA-Critic-7B$^{\text{J}}$ & 0.416 & 0.748 & 0.791 & 0.154 & 0.184 & 80\% & 12\% & 1.000 \\
 & {\scriptsize[0.393, 0.438]} & {\scriptsize[0.738, 0.759]} & {\scriptsize[0.779, 0.804]} & {\scriptsize[0.147, 0.160]} & {\scriptsize[0.174, 0.194]} & {\scriptsize[78, 82]} & {\scriptsize[10, 13]} & {\scriptsize[1.000, 1.000]} \\
\addlinespace[3pt]
InternVL3.5-8B & 0.567 & 0.803 & 0.848 & 0.292 & 0.225 & 79\% & 16\% & 0.996 \\
 & {\scriptsize[0.546, 0.588]} & {\scriptsize[0.793, 0.814]} & {\scriptsize[0.837, 0.859]} & {\scriptsize[0.282, 0.303]} & {\scriptsize[0.213, 0.235]} & {\scriptsize[77, 81]} & {\scriptsize[14, 18]} & {\scriptsize[0.995, 0.997]} \\
Gemma-3-12B & 0.291 & 0.569 & 0.558 & 0.370 & 0.370 & 61\% & 16\% & 1.000 \\
 & {\scriptsize[0.273, 0.309]} & {\scriptsize[0.556, 0.583]} & {\scriptsize[0.544, 0.573]} & {\scriptsize[0.352, 0.388]} & {\scriptsize[0.349, 0.389]} & {\scriptsize[59, 63]} & {\scriptsize[14, 17]} & {\scriptsize[1.000, 1.000]} \\
Idefics3-8B & 0.157 & 0.568 & 0.603 & 0.081 & 0.326 & 78\% & 22\% & 0.999 \\
 & {\scriptsize[0.143, 0.173]} & {\scriptsize[0.558, 0.579]} & {\scriptsize[0.591, 0.616]} & {\scriptsize[0.076, 0.086]} & {\scriptsize[0.308, 0.342]} & {\scriptsize[76, 80]} & {\scriptsize[21, 24]} & {\scriptsize[0.999, 1.000]} \\
Qwen2.5-VL-32B & 0.633 & 0.840 & 0.875 & 0.358 & 0.226 & 80\% & 17\% & 1.000 \\
 & {\scriptsize[0.614, 0.653]} & {\scriptsize[0.830, 0.850]} & {\scriptsize[0.865, 0.884]} & {\scriptsize[0.346, 0.369]} & {\scriptsize[0.214, 0.237]} & {\scriptsize[78, 83]} & {\scriptsize[15, 19]} & {\scriptsize[1.000, 1.000]} \\
\addlinespace[3pt]
DeepSeek-V4.1-Flash & 0.510 & 0.731 & 0.723 & 0.667 & 0.344 & 49\% & 10\% & 1.000 \\
 & {\scriptsize[0.491, 0.529]} & {\scriptsize[0.717, 0.743]} & {\scriptsize[0.708, 0.737]} & {\scriptsize[0.646, 0.690]} & {\scriptsize[0.324, 0.362]} & {\scriptsize[46, 51]} & {\scriptsize[8, 11]} & {\scriptsize[1.000, 1.000]} \\
\quad + thinking & 0.597 & 0.792 & 0.780 & 0.843 & 0.387 & 56\% & 14\% & 0.997 \\
 & {\scriptsize[0.578, 0.616]} & {\scriptsize[0.781, 0.803]} & {\scriptsize[0.768, 0.793]} & {\scriptsize[0.816, 0.871]} & {\scriptsize[0.366, 0.406]} & {\scriptsize[53, 59]} & {\scriptsize[12, 16]} & {\scriptsize[0.996, 0.998]} \\
\midrule
\multicolumn{9}{@{}l}{\emph{Closed judges read from the integer they write}$^{\dagger}$} \\
GPT-6 Luna & 0.474 & 0.715 & 0.703 & 0.643 & 0.413 & 36\% & 32\% & 1.000 \\
 & {\scriptsize[0.456, 0.494]} & {\scriptsize[0.703, 0.727]} & {\scriptsize[0.689, 0.717]} & {\scriptsize[0.621, 0.666]} & {\scriptsize[0.393, 0.432]} & {\scriptsize[33, 38]} & {\scriptsize[30, 35]} & {\scriptsize[1.000, 1.000]} \\
Gemini 3 Flash & 0.603 & 0.793 & 0.786 & 0.984 & 0.396 & 34\% & 27\% & 1.000 \\
 & {\scriptsize[0.586, 0.623]} & {\scriptsize[0.782, 0.805]} & {\scriptsize[0.774, 0.799]} & {\scriptsize[0.956, 1.013]} & {\scriptsize[0.377, 0.415]} & {\scriptsize[31, 37]} & {\scriptsize[24, 29]} & {\scriptsize[1.000, 1.000]} \\
Claude Sonnet 5 & 0.515 & 0.722 & 0.738 & 0.642 & 0.328 & 31\% & 31\% & 1.000 \\
 & {\scriptsize[0.496, 0.533]} & {\scriptsize[0.709, 0.735]} & {\scriptsize[0.724, 0.751]} & {\scriptsize[0.618, 0.666]} & {\scriptsize[0.311, 0.344]} & {\scriptsize[28, 34]} & {\scriptsize[29, 34]} & {\scriptsize[1.000, 1.000]} \\
\bottomrule
\end{tabular}
\caption{\textbf{\Cref{tab:judges} with 95\% intervals} (\crossexam-test, 2{,}875 quadruples per judge; protocol in \cref{sec:app-behavior}). $\ev$, $\absB$: means over the quadruples, in score points. $\absB{>}\ev$ and $\ev{\le}0$: share of the quadruples failed under \quadacc in which the response preference exceeds the evidence, and in which the evidence is not positive (these count in $\absB{>}\ev$ too). Valid: share of the inputs whose most probable token at the verdict position is a score token (direct-score judges and the API judge) or whose rationale ends in a score (rationale-first judges). Second line of each judge: the interval, over 2{,}000 resamples of source groups. Without a tie width the API judge's \quadacc, Pair-R and Pair-I are 0.718, 0.876 and 0.917; with thinking enabled (last row), where it reasons before it scores and is read at the first token of its answer, they are 0.724, 0.876 and 0.897. $^{\dagger}$Read from the integer the judge writes, a tie of two integers fails (\cref{sec:app-integer}); valid: the answer is exactly one score. Two integers tie often, so that $\absB$ equals $\ev$ exactly in 57\%, 57\%, 62\% of the failures of the three judges, which count in neither of the two shares unless $\ev=0$.}
\label{tab:app-b-crossexam}
\end{table*}

\para{By source and category.} \Cref{tab:app-r-sources} splits \cref{tab:judges} by source and category, and splits the failed quadruples by which term exceeds the evidence: the response preference, the image preference, or neither (the evidence is then not positive).

\begin{table*}[t]
\centering\footnotesize
\setlength{\tabcolsep}{5pt}
\begin{tabular}{@{}lccccccccc@{}}
\toprule
 & \multicolumn{4}{c}{VisMin} & \multicolumn{2}{c}{NaturalBench} & \multicolumn{3}{c}{Failed quadruples with} \\
\cmidrule(lr){2-5}\cmidrule(lr){6-7}\cmidrule(l){8-10}
 & Obj. & Attr. & Rel. & Count & MC & Y/N & $\absB{>}\ev$ & $\absA{>}\ev$ & $\ev{\le}0$ \\
\midrule
Qwen2.5-VL-7B & 0.93 & 0.84 & 0.77 & 0.55 & 0.39 & 0.23 & 78\% & 58\% & 15\% \\
\quad Flex-VL-7B & 0.82 & 0.70 & 0.57 & 0.41 & 0.34 & 0.30 & 77\% & 58\% & 22\% \\
\quad PJ-Flex-7B & 0.81 & 0.70 & 0.55 & 0.32 & 0.33 & 0.30 & 72\% & 57\% & 23\% \\
Qwen3-VL-8B-Thinking & 0.42 & 0.35 & 0.29 & 0.20 & 0.46 & 0.44 & 54\% & 45\% & 19\% \\
\quad PJ-Qwen3-8B & 0.38 & 0.26 & 0.26 & 0.20 & 0.39 & 0.45 & 52\% & 42\% & 19\% \\
LLaVA-OV-7B & 0.65 & 0.42 & 0.06 & 0.26 & 0.23 & 0.03 & 78\% & 61\% & 14\% \\
\quad LLaVA-Critic-7B & 0.89 & 0.82 & 0.41 & 0.69 & 0.31 & 0.13 & 80\% & 57\% & 12\% \\
InternVL3.5-8B & 0.85 & 0.76 & 0.81 & 0.58 & 0.42 & 0.40 & 79\% & 50\% & 16\% \\
Gemma-3-12B & 0.53 & 0.39 & 0.34 & 0.19 & 0.26 & 0.22 & 61\% & 44\% & 16\% \\
Idefics3-8B & 0.51 & 0.26 & 0.03 & 0.23 & 0.14 & 0.04 & 78\% & 62\% & 22\% \\
Qwen2.5-VL-32B & 0.87 & 0.79 & 0.87 & 0.70 & 0.50 & 0.47 & 80\% & 54\% & 17\% \\
DeepSeek-V4.1-Flash & 0.65 & 0.50 & 0.76 & 0.32 & 0.36 & 0.50 & 49\% & 30\% & 10\% \\
\quad + thinking & 0.67 & 0.56 & 0.76 & 0.52 & 0.52 & 0.58 & 56\% & 42\% & 14\% \\
\bottomrule
\end{tabular}
\caption{\textbf{\Cref{tab:judges} by source and category} (\crossexam-test, \quadacc with each judge's tie rule) and how the failed quadruples split: the response preference, the image preference, or neither exceeds the evidence; a failure can count in more than one column. MC, Y/N: NaturalBench multiple-choice and yes/no questions.}
\label{tab:app-r-sources}
\end{table*}

\para{Pairwise judging.} \Cref{tab:app-r-pairwise} replaces the pointwise score by a forced choice between the two responses to one image (the forced-choice prompt, with the long responses), in both option orders, for nine of the open judges. A pair is ordered correctly when the true response wins in both orders: pair accuracy falls 4--17 points below pointwise Pair-R at a positive margin in all nine judges, and below Pair-R under the $3\sigma$ rule in six. The true response wins 86--95\% of the time as option A and 57--78\% as option B. Averaged over the two orders (a reading added after the test read), pair accuracy rises to 0.80--0.86, and 27--39\% of the quadruples keep a wrong pair. The pairwise quadruple counts only the two response-side pairs and is not comparable with \quadacc.

\begin{table*}[t]
\centering\footnotesize
\setlength{\tabcolsep}{5pt}
\begin{tabular}{@{}lccccccc@{}}
\toprule
 & \multicolumn{2}{c}{Pairwise, both orders} & \multicolumn{2}{c}{Pairwise, order-averaged} & True wins & \multicolumn{2}{c}{Pointwise ($3\sigma$ / margin $>0$)} \\
\cmidrule(lr){2-3}\cmidrule(lr){4-5}\cmidrule(l){7-8}
 & pair & quadruple & pair & quadruple & as A / as B & Pair-R & \quadacc \\
\midrule
Qwen2.5-VL-7B & 0.730 & 0.554 & 0.845 & 0.702 & 89\% / 75\% & 0.788 / 0.801 & 0.503 / 0.530 \\
\quad Flex-VL-7B & 0.655 & 0.462 & 0.839 & 0.690 & 93\% / 66\% & 0.741 / 0.780 & 0.454 / 0.509 \\
\quad PJ-Flex-7B & 0.666 & 0.476 & 0.839 & 0.690 & 93\% / 67\% & 0.720 / 0.787 & 0.435 / 0.517 \\
Qwen3-VL-8B-Thinking & 0.761 & 0.589 & 0.856 & 0.722 & 90\% / 78\% & 0.647 / 0.803 & 0.382 / 0.571 \\
\quad PJ-Qwen3-8B & 0.761 & 0.586 & 0.859 & 0.726 & 90\% / 78\% & 0.618 / 0.816 & 0.361 / 0.601 \\
LLaVA-OV-7B & 0.569 & 0.362 & 0.843 & 0.697 & 95\% / 57\% & 0.619 / 0.685 & 0.204 / 0.263 \\
\quad LLaVA-Critic-7B & 0.656 & 0.457 & 0.838 & 0.685 & 92\% / 67\% & 0.748 / 0.763 & 0.416 / 0.449 \\
InternVL3.5-8B & 0.739 & 0.554 & 0.848 & 0.709 & 90\% / 75\% & 0.803 / 0.825 & 0.567 / 0.599 \\
Gemma-3-12B & 0.607 & 0.391 & 0.801 & 0.611 & 86\% / 66\% & 0.569 / 0.779 & 0.291 / 0.482 \\
\bottomrule
\end{tabular}
\caption{\textbf{Pairwise judging} (\crossexam-test). The judge chooses between the two responses to one image in a forced choice; a pair is right when the true response wins in both option orders, a quadruple when both of its pairs are right. Order-averaged (added after the test read): a pair counts as right when the true response's mean preference over the two orders is positive. Beside it, the pointwise accuracy of \cref{tab:judges} and at a positive margin.}
\label{tab:app-r-pairwise}
\end{table*}

\para{The API judge.} The tie rule decides its rank. With ties counted as wrong, its \quadacc on \crossexam-test is
0.510 $[0.491,0.529]$, third of the twelve judges read from an expected score (below Qwen2.5-VL-32B at 0.633 and
InternVL3.5 at 0.567); without a tie width it is 0.718 $[0.700,0.736]$, above every open judge, and its generated integer
gives 0.524. The tie width
costs it 21 points of \quadacc on \crossexam-test and 29 points of accuracy on VL-RewardBench (0.428 against 0.714); on
PPJD it reads 0.769 and 0.878. Thinking makes its verdicts more decisive, not better ordered: on 500 test quadruples
\quadacc rises by 7.8 $[3.3,12.2]$ points with ties and changes by $-1.2$ $[-5.3,+3.0]$ without the tie width.

\para{Every judge read from the integer it writes.}\label{sec:app-integer}
The paper reads each verdict as an expected score. GPT-6 Luna, Gemini 3 Flash and Claude Sonnet 5 return no probabilities and
are read from the integer they write (\cref{sec:app-compute}), so \cref{tab:app-b-integer} reads every judge that way: a
pair is ordered correctly when the consistent input gets the higher integer, and a tie fails. Integers tie often. For an open judge at
least one of the four pairs ties in 62--98\% of the quadruples, and its \quadacc falls from 0.16--0.63 under the
expected score to 0.01--0.34; DeepSeek-V4.1-Flash ties in 45\% of the quadruples (36\% with thinking) and reaches
0.52 (0.60). The three judges of the last block tie in 37--48\% and reach 0.47, 0.60 and 0.52. Read the same way,
then, every closed judge is above every open judge. By category the \quadacc of the three judges is 0.58--0.68 on the
objects of VisMin, 0.47--0.61 on attributes, 0.57--0.79 on relations and 0.39--0.49 on counting, against the 0.90 that
a human rater, whose scores are integers too, reaches on 50 VisMin quadruples, and 0.31--0.55 and
0.41--0.60 on the multiple-choice and the yes/no questions of NaturalBench. Their terms are in
\cref{tab:app-b-crossexam}: the mean evidence is 0.64--0.98 score points against a mean response preference of
0.33--0.41. Since $\absB$ equals $\ev$ exactly in 57--62\% of their failures, the shares of their failures with
$\absB>\ev$ (31--36\%) and with $\ev\le0$ (27--32\%) cannot be compared with those of the rows read from an
expected score.

\begin{table*}[t]
\centering\footnotesize
\setlength{\tabcolsep}{5pt}
\begin{tabular}{@{}llccccc@{}}
\toprule
 & & \quadacc, & \multicolumn{3}{c}{Integer reading (a tie fails)} & Quadruples \\
\cmidrule(lr){4-6}
Judge & Integer & Table 1 reading & \quadacc & Pair-R & Pair-I & with a tie \\
\midrule
Qwen2.5-VL-7B & arg-max & 0.503 & 0.255 {\scriptsize[0.236, 0.272]} & 0.525 {\scriptsize[0.511, 0.539]} & 0.476 {\scriptsize[0.461, 0.493]} & 71\% \\
LLaVA-OV-7B & arg-max & 0.204 & 0.048 {\scriptsize[0.041, 0.057]} & 0.309 {\scriptsize[0.296, 0.320]} & 0.204 {\scriptsize[0.192, 0.215]} & 95\% \\
LLaVA-Critic-7B & arg-max & 0.416 & 0.040 {\scriptsize[0.033, 0.047]} & 0.169 {\scriptsize[0.157, 0.180]} & 0.153 {\scriptsize[0.142, 0.164]} & 96\% \\
InternVL3.5-8B & arg-max & 0.567 & 0.272 {\scriptsize[0.256, 0.290]} & 0.534 {\scriptsize[0.519, 0.548]} & 0.504 {\scriptsize[0.489, 0.519]} & 70\% \\
Gemma-3-12B & arg-max & 0.291 & 0.205 {\scriptsize[0.190, 0.221]} & 0.458 {\scriptsize[0.444, 0.472]} & 0.430 {\scriptsize[0.415, 0.446]} & 78\% \\
Idefics3-8B & arg-max & 0.157 & 0.014 {\scriptsize[0.010, 0.018]} & 0.157 {\scriptsize[0.147, 0.167]} & 0.083 {\scriptsize[0.075, 0.091]} & 98\% \\
Qwen2.5-VL-32B & arg-max & 0.633 & 0.337 {\scriptsize[0.319, 0.355]} & 0.589 {\scriptsize[0.575, 0.602]} & 0.569 {\scriptsize[0.553, 0.585]} & 65\% \\
Flex-VL-7B & after rationale & 0.454 & 0.143 {\scriptsize[0.129, 0.157]} & 0.371 {\scriptsize[0.355, 0.385]} & 0.342 {\scriptsize[0.327, 0.358]} & 84\% \\
PJ-Flex-7B & after rationale & 0.435 & 0.098 {\scriptsize[0.087, 0.109]} & 0.279 {\scriptsize[0.265, 0.292]} & 0.247 {\scriptsize[0.233, 0.261]} & 89\% \\
Qwen3-VL-8B-Thinking & after rationale & 0.382 & 0.307 {\scriptsize[0.289, 0.324]} & 0.555 {\scriptsize[0.540, 0.569]} & 0.526 {\scriptsize[0.510, 0.541]} & 64\% \\
PJ-Qwen3-8B & after rationale & 0.361 & 0.329 {\scriptsize[0.311, 0.347]} & 0.587 {\scriptsize[0.573, 0.601]} & 0.553 {\scriptsize[0.538, 0.568]} & 62\% \\
DeepSeek-V4.1-Flash & arg-max & 0.510 & 0.524 {\scriptsize[0.505, 0.544]} & 0.737 {\scriptsize[0.724, 0.749]} & 0.715 {\scriptsize[0.700, 0.728]} & 45\% \\
DeepSeek-V4.1-Flash + thinking & after reasoning & 0.597 & 0.598 {\scriptsize[0.579, 0.617]} & 0.793 {\scriptsize[0.782, 0.804]} & 0.780 {\scriptsize[0.768, 0.793]} & 36\% \\
\midrule
GPT-6 Luna & sampled & -- & 0.474 {\scriptsize[0.456, 0.494]} & 0.715 {\scriptsize[0.703, 0.727]} & 0.703 {\scriptsize[0.689, 0.717]} & 48\% \\
Gemini 3 Flash & sampled & -- & 0.603 {\scriptsize[0.586, 0.623]} & 0.793 {\scriptsize[0.782, 0.805]} & 0.786 {\scriptsize[0.774, 0.799]} & 37\% \\
Claude Sonnet 5 & sampled & -- & 0.515 {\scriptsize[0.496, 0.533]} & 0.722 {\scriptsize[0.709, 0.735]} & 0.738 {\scriptsize[0.724, 0.751]} & 44\% \\
\bottomrule
\end{tabular}
\caption{\textbf{Every judge read from the integer it writes} (\crossexam-test, 2{,}875 quadruples; 95\% intervals over source groups). A pair is right when the true response gets the higher integer, so a tie fails, the rule of the human rater. Integer: the most probable score token at the verdict position (arg-max), the score written after the judge's own rationale or reasoning, or, for the three judges of the last block, whose APIs return no probabilities, the score it writes with reasoning off, a sample at the API's default decoding. Called twice on 200 inputs of \crossexam-dev, these three write the same integer in: GPT-6 Luna 75\% ($\sigma=0.42$); Gemini 3 Flash 76\% ($\sigma=0.50$); Claude Sonnet 5 83\% ($\sigma=0.29$). Last column: share of the quadruples in which at least one of the four pairs is an exact tie.}
\label{tab:app-b-integer}
\end{table*}

\clearpage

\section{Additional results: mechanism}\label{sec:app-results-mechanism}

This section adds to the two halves of the mechanism: what a linear read-out decodes from the judge's state (\cref{sec:read}), with the
controls of the read-out and the statistics of the misjudged pairs (\cref{sec:app-probing}), and the route by which the
image reaches the verdict (\cref{sec:route}), with the details of every intervention (\cref{sec:app-causal}). The
methods are defined in \cref{sec:app-m-probe,sec:app-m-causal}.

\subsection{Reading the state: details and controls}\label{sec:app-probing}

The settings of the probing runs are in \cref{sec:app-probing-settings}.

\begin{figure*}[tb]
  \centering
  \includegraphics[width=\textwidth]{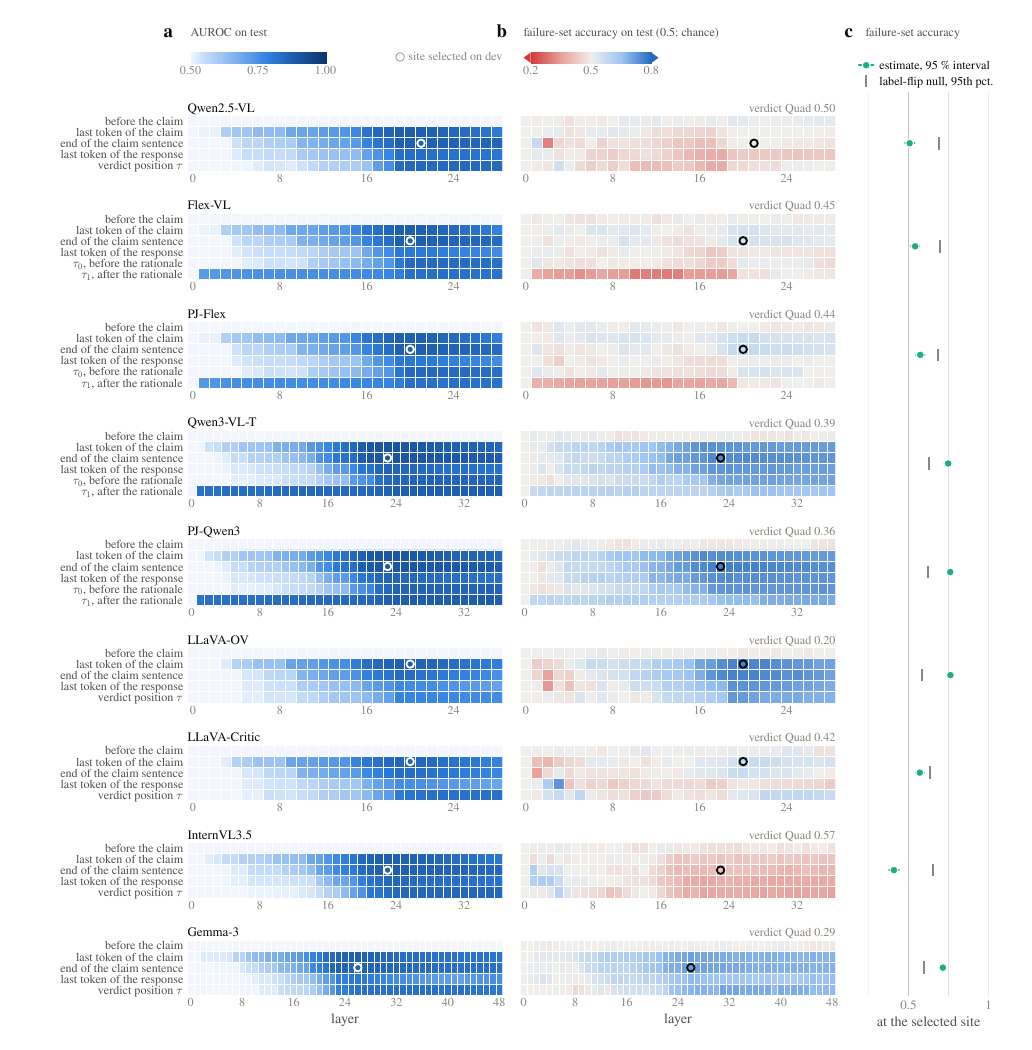}
  \caption{\textbf{The state orders consistency at the claim, from mid-depth on.}
  The read-out of nine of the eleven judges in the long form on \crossexam-test; \cref{tab:app-d-readout} holds the other two.
  (a)~AUROC by site, in reading order, and layer; the ring marks the site selected on dev.
  (b)~Failure-set accuracy, the read-out's pair accuracy on the pairs that the verdict gets wrong, on a scale centered on chance; above each map, the judge's verdict \quadacc.
  (c)~Failure-set accuracy at the selected site with its 95\% interval, beside the 95th percentile of its label-flip null (tick), the level that a read-out without image information reaches on this set (\cref{sec:app-failset}).}
  \label{fig:supp-read-long}
\end{figure*}

\begin{figure*}[tb]
  \centering
  \includegraphics[width=\textwidth]{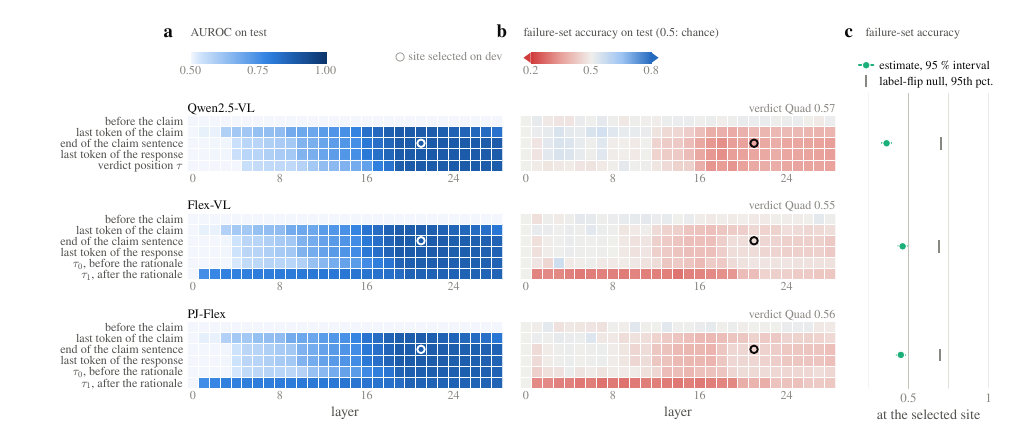}
  \caption{\textbf{The same in the short form}, the bare claim without the surrounding sentences, for the Qwen2.5-VL lineage; panels as in \cref{fig:supp-read-long}.}
  \label{fig:supp-read-short}
\end{figure*}

\para{The state orders consistency better than the verdict} (\cref{tab:app-d-readout}).
The selected site is the end of the claim sentence (the last claim token in the LLaVA pair and in Idefics3), at 50--75\% of the depth.
The test AUROC is 0.83--0.90, and the read-out's \quadacc exceeds the verdict's in all fourteen runs (eleven judges in the long form, the Qwen2.5-VL lineage also in the short form) by 0.08--0.47 with the verdict's tie rule (0.06--0.41 at a positive margin in the long form, \cref{tab:app-r-rule}), every interval above zero.
At $\vpos_1$ the AUROC is 0.83--0.87, but mostly from the text of the rationale: the same probe on $\vpos_1$ of a run that reads the rationale without the image comes within 0.01--0.05.
\Cref{fig:supp-read-long,fig:supp-read-short} map twelve of the fourteen sweeps, those of nine judges; the sweeps of Idefics3 and Qwen2.5-VL-32B are summarized in \cref{tab:app-d-readout}. In all twelve the token before the claim stays at chance, consistency becomes readable at the claim from mid-depth on, and the last response token and the verdict position follow a few layers later; $\vpos_1$ reads it from the first layers on, from the text of the rationale.

\begin{table*}[t]
\centering
\footnotesize
\setlength{\tabcolsep}{4pt}
\begin{tabular}{@{}lllrrlll@{}}
\toprule
 & & & \multicolumn{2}{c}{\quadacc} & & & \\
\cmidrule(lr){4-5}
Judge & Site, layer & AUROC & Verdict & Read-out & Gap & Contrast share (null) & Failure-set acc.\ (null) \\
\midrule
Qwen2.5-VL   & end, 21 & 0.87 {\scriptsize[0.87, 0.88]} & 0.50 & 0.68 & 0.18 {\scriptsize[0.16, 0.19]} & 0.84 {\scriptsize[0.82, 0.87]} (0.68) & 0.51 {\scriptsize[0.48, 0.54]} (0.69) \\
Flex-VL      & end, 20 & 0.87 {\scriptsize[0.87, 0.88]} & 0.45 & 0.67 & 0.22 {\scriptsize[0.20, 0.24]} & 0.86 {\scriptsize[0.84, 0.88]} (0.67) & 0.54 {\scriptsize[0.51, 0.57]} (0.70) \\
PJ-Flex      & end, 20 & 0.87 {\scriptsize[0.87, 0.88]} & 0.44 & 0.67 & 0.23 {\scriptsize[0.22, 0.25]} & 0.86 {\scriptsize[0.85, 0.88]} (0.66) & 0.57 {\scriptsize[0.55, 0.60]} (0.69) \\
Qwen3-VL-T   & end, 23 & 0.90 {\scriptsize[0.90, 0.91]} & 0.39 & 0.74 & 0.34 {\scriptsize[0.32, 0.37]} & 0.94 {\scriptsize[0.93, 0.95]} (0.64) & 0.75 {\scriptsize[0.73, 0.77]} (0.63) \\
PJ-Qwen3     & end, 23 & 0.90 {\scriptsize[0.90, 0.91]} & 0.36 & 0.73 & 0.37 {\scriptsize[0.34, 0.39]} & 0.94 {\scriptsize[0.93, 0.95]} (0.62) & 0.76 {\scriptsize[0.74, 0.78]} (0.62) \\
LLaVA-OV     & claim, 20 & 0.88 {\scriptsize[0.87, 0.88]} & 0.20 & 0.67 & 0.47 {\scriptsize[0.45, 0.49]} & 0.93 {\scriptsize[0.91, 0.94]} (0.59) & 0.76 {\scriptsize[0.74, 0.78]} (0.58) \\
LLaVA-Critic & claim, 20 & 0.86 {\scriptsize[0.85, 0.86]} & 0.42 & 0.61 & 0.20 {\scriptsize[0.18, 0.22]} & 0.87 {\scriptsize[0.86, 0.89]} (0.67) & 0.57 {\scriptsize[0.55, 0.60]} (0.64) \\
InternVL3.5  & end, 23 & 0.88 {\scriptsize[0.87, 0.88]} & 0.57 & 0.68 & 0.12 {\scriptsize[0.10, 0.13]} & 0.85 {\scriptsize[0.83, 0.87]} (0.69) & 0.41 {\scriptsize[0.38, 0.44]} (0.65) \\
Gemma-3      & end, 26 & 0.87 {\scriptsize[0.86, 0.87]} & 0.29 & 0.68 & 0.39 {\scriptsize[0.36, 0.41]} & 0.91 {\scriptsize[0.89, 0.92]} (0.60) & 0.71 {\scriptsize[0.70, 0.73]} (0.60) \\
Idefics3     & claim, 16 & 0.83 {\scriptsize[0.82, 0.84]} & 0.16 & 0.56 & 0.41 {\scriptsize[0.39, 0.43]} & 0.88 {\scriptsize[0.87, 0.90]} (0.57) & 0.71 {\scriptsize[0.69, 0.73]} (0.57) \\
Qwen2.5-VL-32B & end, 47 & 0.90 {\scriptsize[0.89, 0.91]} & 0.63 & 0.71 & 0.08 {\scriptsize[0.06, 0.09]} & 0.84 {\scriptsize[0.82, 0.87]} (0.74) & 0.33 {\scriptsize[0.30, 0.37]} (0.68) \\
\bottomrule
\end{tabular}
\caption{\textbf{The read-out of the hidden state, per judge} (\crossexam-test, long form, 2,788--2,875 quadruples per judge; site and layer selected on dev, read once on test).
Site: \emph{end}, the last token of the sentence that holds the claim; \emph{claim}, the last token of the claim span.
Gap: read-out minus verdict \quadacc on the same quadruples.
Contrast share: the share of the quadruples with a verdict failure pair whose read-out interaction $\ev'$ is positive; null: 95th percentile, over 500 flips of the labels of whole source groups, of the maximum over sites.
Failure-set accuracy: the read-out's pair accuracy on the verdict's failure pairs; null: 95th percentile at the selected site.
Brackets: 95\% intervals over source groups.}
\label{tab:app-d-readout}
\end{table*}

\begin{table*}[t]
\centering\footnotesize
\setlength{\tabcolsep}{5pt}
\begin{tabular}{@{}lccccccc@{}}
\toprule
 & \multicolumn{2}{c}{Verdict \quadacc} & Read-out & \multicolumn{2}{c}{Gap (points)} & \multicolumn{2}{c}{Evidence $>0$, failed quadruples} \\
\cmidrule(lr){2-3}\cmidrule(lr){5-6}\cmidrule(l){7-8}
 & $3\sigma$ rule & margin $>0$ & \quadacc & $3\sigma$ rule & margin $>0$ & verdict & read-out \\
\midrule
Qwen2.5-VL-7B & 0.503 & 0.530 & 0.680 & 17.6 & 14.9 & 82\% & 84\% \\
\quad Flex-VL-7B & 0.454 & 0.509 & 0.672 & 21.8 & 16.3 & 74\% & 86\% \\
\quad PJ-Flex-7B & 0.435 & 0.517 & 0.671 & 23.5 & 15.4 & 74\% & 86\% \\
Qwen3-VL-8B-Thinking & 0.382 & 0.571 & 0.737 & 35.4 & 16.5 & 77\% & 94\% \\
\quad PJ-Qwen3-8B & 0.361 & 0.601 & 0.730 & 36.8 & 12.9 & 80\% & 94\% \\
LLaVA-OV-7B & 0.204 & 0.263 & 0.672 & 46.7 & 40.8 & 85\% & 93\% \\
\quad LLaVA-Critic-7B & 0.416 & 0.449 & 0.613 & 19.7 & 16.5 & 86\% & 87\% \\
InternVL3.5-8B & 0.567 & 0.599 & 0.683 & 11.7 & 8.5 & 81\% & 85\% \\
Gemma-3-12B & 0.291 & 0.482 & 0.676 & 38.5 & 19.4 & 83\% & 91\% \\
Idefics3-8B & 0.157 & 0.247 & 0.563 & 40.6 & 31.6 & 76\% & 88\% \\
Qwen2.5-VL-32B & 0.633 & 0.650 & 0.711 & 7.8 & 6.2 & 80\% & 84\% \\
\bottomrule
\end{tabular}
\caption{\textbf{Read-out and verdict under one rule} (\crossexam-test). The read-out's scores are continuous and it is counted correct at a positive margin; the verdict is shown with its $3\sigma$ tie rule (\cref{tab:judges}) and with the same rule as the read-out. Last two columns: on the quadruples with a failed response-side pair, the share whose evidence term $\ev$ favors the true response in the verdict's own scores and in the read-out (\cref{fig:read}c).}
\label{tab:app-r-rule}
\end{table*}

\para{Controls.}
The controls were run on the nine judges of \cref{fig:supp-read-long}; for Idefics3 and Qwen2.5-VL-32B we report what the sweep itself yields: the token before the claim, selectivity and the editing artifacts.
\emph{An unrelated image sends the read-out to chance:} with the images of another quadruple, pair accuracy falls from 0.81--0.88 to 0.50--0.51 in each of the nine.
The token before the claim reads at AUROC 0.50 in all eleven judges.
\emph{Selectivity.} A control task with random labels per type \cite{hewitt2019control} is degenerate under XOR balance (the only balanced relabeling of a quadruple flips all four labels), so the control is the same probe on a late-fusion input, the pooled visual states concatenated with the state of a run without the image; a linear control sits at 0.5 by construction.
Selectivity is 0.29--0.38 in the eleven judges, every interval above zero, and 0.26--0.34 for a probe with one hidden layer in the nine.
\emph{Format variables:} regressing out response length, source and category on dev \cite{sahoo2026format} changes pair and failure-set accuracy by at most 0.01.
\emph{Held-out parts:} a probe never fitted on NaturalBench reads it at 0.64--0.77 (0.73--0.80 when fitted on it), and one never fitted on VisMin reads VisMin at 0.85--0.97.
\emph{Transfer:} probes at $\vpos$ fitted on \crossexam alone rank the correct response first on 0.81--0.86 of the adversarial POPE pairs \cite{li2023pope}, 0.87--0.93 of the perturbed MLLM-as-a-Judge pairs (human-rated responses of \cite{chen2024mllmjudge} perturbed by Mistral-Small-3.1-24B-Instruct with the released prompt of \cite{park2026perceptionjudge}), 0.73--0.91 of the PPJD pairs with an unseen image, and 0.65--0.72 of VL-RewardBench \cite{li2025vlrewardbench}, whose responses differ in far more than one claim.
\emph{Editing artifacts:} on 80 quadruples whose two images are both edits of one source image, pair accuracy is 0.95--0.99 in all eleven judges; refitted without the synthetic categories (relation, counting) and read on them, the probe loses at most 0.014 in eight judges, 0.045 in Idefics3, and 0.09 and 0.13 in the LLaVA pair.

\emph{One rule for read-out and verdict.} The read-out's scores are continuous and it is counted correct at a positive margin, while the verdict carries the tie rule of \cref{sec:app-behavior}; \cref{tab:app-r-rule} reads the verdict both ways. At a positive margin the verdict gains up to 24 points on the judges whose expected scores sit near integers, and the read-out still leads it in all eleven judges, by 6.2 to 40.8 points. On the quadruples with a failed pair the read-out's evidence term favors the true response more often than the verdict's own, 84--94\% against 74--86\%.

\subsubsection{Why accuracy on the failure set overstates what the state holds}\label{sec:app-failset}

Restricting a probe's pair accuracy to the pairs the verdict gets wrong selects on the verdict.
Any scalar read-out $p$ of a quadruple decomposes like the scores, $p_{ij}=m'+\ipref' a_i+\pref' b_j+\ev' a_ib_j$ (\cref{eq:decomposition}).
Under image $v_i$, the margin of the true response $r_i$ over $r_{1-i}$ is $2(\ev'+b_i\pref')$ for the read-out and $2(\ev+b_i\pref)$ for the verdict, which, the tie width set aside, fails the pair when $\ev+b_i\pref\le0$.
On every failure pair with $\ev>0$ we therefore have $b_i\pref<0$: the judge's preference points away from the true response.
A read-out with no image information, $\ev'=0$, whose response term runs against that preference, $\pref'=-\kappa\pref$ with $\kappa>0$, has margin $-2\kappa\,b_i\pref>0$ on all these pairs; its failure-set accuracy is one, while on all pairs it ranks exactly one of the two pairs of each quadruple correctly.
In simulation a probe without any interaction term reached 0.93 on the failure set and 0.50 on all pairs, and on \crossexam the label-flip null of the statistic has its 95th percentile at 0.57--0.71 over the fourteen runs.
The interaction $\ev'=(p_{00}+p_{11}-p_{01}-p_{10})/4$ cancels $\ipref'$ and $\pref'$ exactly, whichever quadruples are selected.
We therefore select sites by AUROC, never by failure-set accuracy, and report the \emph{contrast share}, the share of misjudged quadruples (those with a verdict failure pair) whose read-out interaction is positive, against a null that flips the labels of whole source groups, refits the probe, recomputes the failure set and takes the maximum over sites.

\para{What the two statistics give.}
Failure-set accuracy is 0.71--0.76 for the five weakest verdicts (Idefics3, LLaVA-OV, Gemma-3 and the Qwen3 pair; verdict \quadacc 0.16--0.39), above the null, and 0.33--0.57 for the nine stronger runs (\quadacc 0.42--0.63), at or below it (\cref{tab:app-d-readout}, \cref{fig:supp-read-long}b,c).
It is above one half on VisMin's minimal edits in every run (0.57--0.94); the low values come from NaturalBench's yes/no answers.
On the verdict's failure pairs in the twelve runs of \cref{fig:supp-read-long,fig:supp-read-short}, the read-out's interaction points to the true response on 0.81--0.94 of them, while its response term points against it on 0.58--0.85: the state holds the evidence and, beside it, the preference that outweighs it in the verdict, and a strong verdict fails where that preference is largest.
Subtracting the read-out of a run without the image raises failure-set accuracy of the Qwen2.5-VL lineage (long form) from 0.51--0.57 to 0.60--0.63, every interval above one half.
\emph{Statement.} In all eleven judges, whether the claim matches the image is linearly decodable from the state at the claim; on misjudged quadruples the interaction term of the read-out favors the true response on 83--94\% of them (fourteen runs), against a null of at most 74\%; the read-out also carries the response preference that outweighs the evidence in the verdict (twelve runs), so a pair-level read-out recovers the misjudged pairs of weak verdicts and of minimal edits and inherits the errors of strong verdicts on answer-level contrasts.

\emph{Perception against failure.} \Cref{tab:app-r-modes} crosses the failed pairs of five judges with a forced choice between the two claims on the same image: 36--62\% of the failed pairs fall on an image where the judge also fails it, mode (a), and the stage probes of \cref{sec:app-causal} call 74--82\% of these pairs seen, against 83--93\% of the mode-(b) pairs and 93--94\% of the correct pairs. A failed perception query thus does not show blindness: most such pairs carry the evidence in the judge's states.

\begin{table}[t]
\centering\footnotesize
\setlength{\tabcolsep}{3.5pt}
\resizebox{\ifdim\width>\columnwidth\columnwidth\else\width\fi}{!}{%
\begin{tabular}{@{}lccccc@{}}
\toprule
 & Failed & Mode (a) & \multicolumn{3}{c}{Seen internally} \\
\cmidrule(l){4-6}
 & pairs & share & mode (a) & mode (b) & correct \\
\midrule
Qwen2.5-VL-7B & 1220 & 60\% & 0.74 (289) & 0.83 (155) & 0.94 \\
Flex-VL-7B & 1483 & 50\% & 0.76 (276) & 0.91 (445) & 0.93 \\
PJ-Flex-7B & 1609 & 49\% & 0.78 (326) & 0.93 (524) & 0.93 \\
LLaVA-OV-7B & 2191 & 36\% & 0.82 (300) & 0.93 (827) & 0.94 \\
InternVL3.5-8B & 1132 & 62\% & 0.76 (269) & 0.87 (224) & 0.93 \\
\bottomrule
\end{tabular}}
\caption{\textbf{Perception against failure} (\crossexam-test, response-side pairs). A failed pair is of mode (a) when the judge also fails the forced choice between the two claims on that image, in either option order, and of mode (b) otherwise. Seen: the stage probes place the pair at Compare or Rule (\cref{sec:app-causal}); in parentheses the pairs with a stage label.}
\label{tab:app-r-modes}
\end{table}

\subsection{The route: details of the causal analysis}\label{sec:app-causal}

All interventions run on a fixed sample of 400 test quadruples (long form; 75 per VisMin category, 50 multiple-choice and 50 yes/no NaturalBench), with groups, windows and statistics fixed before the full runs and no layer selected on the sample.
Rationale-first judges read the image mostly through a regenerated rationale; their effects with the rationale frozen are reported raw and decide nothing.

\para{Activation patching} (\cref{eq:app-patch}; \cite{meng2022rome,zhang2024patching}) runs on both sides, from the image-side and from the response-side partner, for the groups $\vtok$, the instruction, $\ctok$, $\rtok\setminus\ctok$, $\ttok$ and $\vpos$ at 14 layers.
Pairs whose claim spans differ in length have no position-wise counterpart for the response-side patches of the claim and leave them out.
Patching all of $\vtok$ at the first layer that holds the image reproduces the input-level CVR exactly in each of the four direct-score judges, the check of \cref{sec:app-m-causal}; with a rationale held fixed it does not, because the rationale carries the rest (below).

\begin{figure*}[tb]
  \centering
  \includegraphics[width=\textwidth]{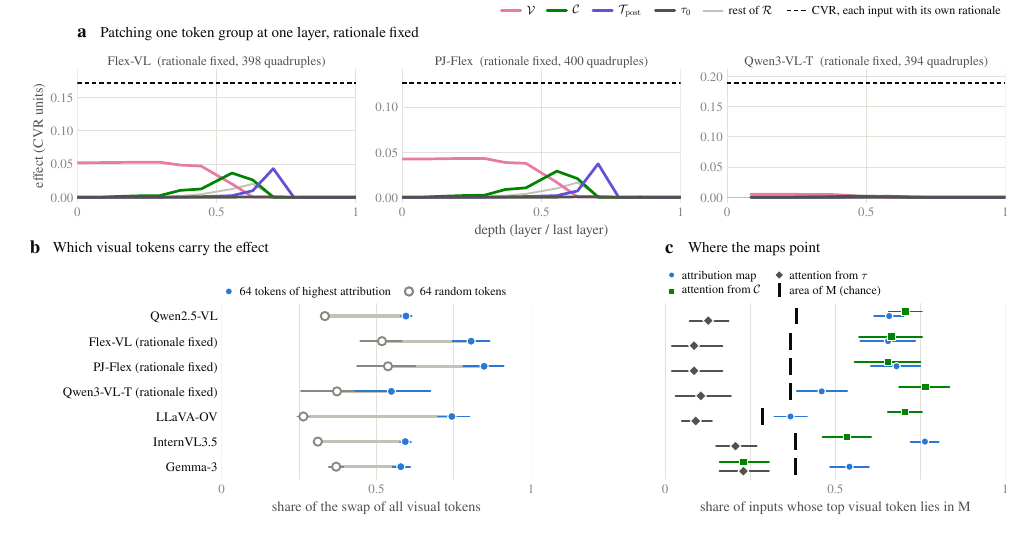}
  \caption{\textbf{The route of the rationale-first judges, and where the image effect sits.}
  (a)~Patching one token group of the prompt at one layer from the paired image, as in \cref{fig:route}b, with the judge's own rationale held fixed and the verdict read at $\vpos_1$; raw effect in CVR units (frozen effects are not normalized), beside the reliance with each input's own rationale (dashed). $\tau_0$ is the last prompt token, before the rationale.
  (b)~Share of the effect of swapping all visual tokens, at the first state that holds the image, that swapping only the 64 tokens of highest attribution recovers, against 64 random tokens.
  (c)~How often the most important visual token lies in the evidence mask $M$ (VisMin object and attribute quadruples), for the attribution map and for the attention of the claim tokens and of the verdict position; the tick is the area of $M$, the level of a map that points at random.
  Rationale-first judges are read with the rationale fixed. Intervals: 95\% over source groups.}
  \label{fig:supp-route}
\end{figure*}

\para{Rationale-first judges.}
With its own rationale teacher-forced and the verdict read at $\vpos_1$, a rationale-first judge shows the stages of the direct judges at the same depths (\cref{fig:supp-route}a): in Flex-VL and PJ-Flex the claim tokens peak at layer 15 of 28 and the template tokens at layer 19, as in Qwen2.5-VL, from which both were trained.
This direct route carries a third of the judge's reliance on the image (0.052 of a mean CVR of 0.172, and 0.042 of 0.127); the rest reaches the verdict through the rationale, which the patch leaves as it was written for the original image.
In Qwen3-VL-T it carries almost nothing (at most 0.005 of 0.189): the thinking judge reads the image through its rationale.

\para{Donors from a recorded clean pass.}
A one-layer patch reads its donor before anything is patched, but a patch over several layers needs the partner's \emph{clean} activations at every layer.
The first version of the head transplant exchanged the heads' outputs between the two rows of an image pair within one forward pass; from the second patched layer on, a donor row was itself patched, the rows mixed, and every judge landed at one half of its reliance (0.49--0.52 after $\vtok$).
The corrected runs record donors in a clean pass and write them in a separate patched pass.
Writing a module's own recorded value leaves every logit unchanged bit for bit, and the same-pass rerun reproduces the first numbers exactly, so the donor is the whole difference: the ten heads move 0.60--0.82 of the reliance at $\vpos$ alone and 0.90--0.97 after $\vtok$ (\cref{tab:app-e-heads}).
Ablation and scaling read no donor and were not affected.

\begin{table}[t]
\centering
\footnotesize
\setlength{\tabcolsep}{3pt}
\resizebox{\ifdim\width>\columnwidth\columnwidth\else\width\fi}{!}{%
\begin{tabular}{@{}lrrrll@{}}
\toprule
 & & \multicolumn{2}{c}{Change of mean CVR} & \multicolumn{2}{c}{Share moved by transplant} \\
\cmidrule(lr){3-4}\cmidrule(l){5-6}
Judge & CVR & Ten heads $\times0$ & Random $\times0$ & At $\vpos$ & After $\vtok$ \\
\midrule
Qwen2.5-VL  & 0.19 & $-0.154$ & $-0.009$ & 0.60 {\scriptsize[0.59, 0.60]} & 0.92 {\scriptsize[0.92, 0.92]} \\
\multicolumn{6}{@{}l}{\scriptsize\quad 18.15, 18.4, 15.27, 16.1, 20.3, 20.1, 19.23, 18.18, 18.13, 19.24} \\[2pt]
LLaVA-OV    & 0.03 & $-0.025$ & $-0.001$ & 0.66 {\scriptsize[0.65, 0.68]} & 0.90 {\scriptsize[0.89, 0.91]} \\
\multicolumn{6}{@{}l}{\scriptsize\quad 15.27, 18.15, 18.4, 16.1, 18.13, 20.1, 20.3, 20.5, 18.18, 16.23} \\[2pt]
InternVL3.5 & 0.14 & $-0.122$ & $+0.008$ & 0.82 {\scriptsize[0.82, 0.83]} & 0.95 {\scriptsize[0.95, 0.96]} \\
\multicolumn{6}{@{}l}{\scriptsize\quad 22.5, 27.8, 35.26, 19.10, 34.28, 20.1, 20.15, 22.15, 23.25, 21.16} \\[2pt]
Gemma-3     & 0.16 & $-0.140$ & $-0.008$ & 0.61 {\scriptsize[0.59, 0.63]} & 0.97 {\scriptsize[0.96, 0.97]} \\
\multicolumn{6}{@{}l}{\scriptsize\quad 21.15, 47.8, 25.12, 27.9, 18.3, 22.2, 19.0, 26.1, 22.9, 23.3} \\
\bottomrule
\end{tabular}}
\caption{\textbf{The ten route heads} (layer.head, in order of attribution; second line of each judge).
CVR: clean mean CVR. $\times0$: the change of mean CVR when the ten heads, or ten random heads (mean of five draws), are ablated.
Transplant: the share of the reliance moved when the heads' outputs are taken from the paired image, at $\vpos$ alone or at every position after $\vtok$, with donors from a recorded clean pass.}
\label{tab:app-e-heads}
\end{table}

\para{CVR against people.}
A judge perceives a quadruple when it answers a forced choice between the two claims correctly on both images in both option orders (57--64\% of test).
One human rater scored the four inputs of 50 VisMin quadruples; on those each judge perceives (36--45), its mean CVR lies 0.41--0.63 below the human's, every interval below zero, in all seven judges of this analysis (\cref{tab:app-b-analyses}).
The gap is not a compressed scale: with each rater's scores standardized it is $-0.41$ to $-1.18$ standard deviations in all seven.
By rank (the share of image-side pairs scored higher under the matching image; human 0.97--0.99) the judge is below the human rater in three judges under strict order and in five under its tie rule; Qwen2.5-VL and InternVL3.5 order the images as the human rater does, and differ in how far the image moves the score.
We do not compare CVR between misjudged and other quadruples: the image-side and response-side margins of a quadruple share the sum $4\ev$, so CVR is lower on failures by construction, even for a scorer that returns noise.

\para{Attention knockout} \cite{geva2023dissecting}, in windows of four layers.
Cutting the attention of $\vpos$ to $\vtok$ changes the mean CVR by at most 0.002 in every judge and window.
Cutting that of $\ctok$ to $\vtok$ at layers 12--15 (16--19 of 48 in Gemma-3) removes a fifth to a half of the reliance (0.012--0.088), and that of $\vpos$ to $\ttok$ at 12--19 (24--27 in InternVL3.5) removes 0.016--0.067 in Qwen2.5-VL, LLaVA-OV and InternVL3.5; in Gemma-3, where $\vpos$ takes the effect over across its last 18 layers, no window removes more than 0.007.

\para{Ten heads.}
Head-level attribution patching \cite{syed2024attribution} on 35 dev quadruples per category ranks the heads by their image-side effect after $\vtok$; the top ten are ablated and transplanted on the sample (\cref{tab:app-e-heads}).
Ablating them removes 82--89\% of the mean CVR; ablating ten random heads changes it by at most 6\%.
Among the ten, 1--3 are \emph{verification} heads (attention from $\ctok$ to $\vtok$ in the top decile of all heads) and 4--9 \emph{verdict-to-response} heads (attention from $\vpos$ to $\rtok$ in the top decile).
Qwen2.5-VL and LLaVA-OV, whose language models are Qwen2.5-7B and Qwen2-7B, share eight of their ten heads (15.27, 16.1, 18.4, 18.13, 18.15, 18.18, 20.1, 20.3).

\para{Evidence maps.}
Attribution patching over the visual tokens, at the first state that holds the whole image, ranks each token by the first-order change of the verdict when it takes its state under the paired image.
Swapping the 64 tokens it ranks highest recovers 0.55--0.85 of the effect of swapping all visual tokens, against 0.26--0.54 for 64 random tokens (\cref{fig:supp-route}b).
On VisMin object and attribute quadruples, whose edited region $M$ is known, the most important token lies in $M$ for 0.37--0.76 of the inputs, above the area of $M$ (0.29--0.39) in all seven judges.
Attention agrees with the route: the claim tokens' attention points into $M$ for 0.54--0.77 of the inputs in six judges (0.23 in Gemma-3), and the verdict position's for 0.09--0.23, below the area of $M$ in all seven (\cref{fig:supp-route}c).

\para{Attention moves the evidence, MLPs write the verdict.}
Taking the attention or MLP output of one group from the partner over a four-layer window (clean donors), the claim tokens read the image by attention at layers 12--15 (relative effect on $\ev$ 0.36--0.43 in Qwen2.5-VL and LLaVA-OV), the template tokens take it over one window later (0.57--0.73), and in these two judges the MLPs of $\vpos$ write the verdict at 20--27 (0.88 and 0.79 at their peaks); in InternVL3.5 the template MLPs do this (0.64) and $\vpos$ copies the result.
Severed paths \cite{meng2022rome} agree: of the reliance held by $\ctok$ at layer 16 (0.34--0.42), 0.88--0.93 survives without the claim's later attention and 0.00--0.01 without the MLPs of the later positions; of that held by $\ttok$ at layer 20 in the same two judges, 0.03--0.04 survives without the MLPs of $\vpos$.
On the response side every module that moves $\ev$ moves the preference $\pref$ by about the same share (\cref{tab:app-e-modules}); the one exception is the $\ttok$ MLP at 16--19 of LLaVA-OV ($\ev$ 0.52, $\pref$ 0.20).
In quadruples with a failure the same modules carry a quarter to two fifths of their effect in the other quadruples.

\begin{table}[t]
\centering
\footnotesize
\setlength{\tabcolsep}{4pt}
\resizebox{\ifdim\width>\columnwidth\columnwidth\else\width\fi}{!}{%
\begin{tabular}{@{}llll@{}}
\toprule
Module & Qwen2.5-VL & LLaVA-OV & InternVL3.5 \\
\midrule
$\ttok$ attention & 0.67 / 0.63 (16--19) & 0.60 / 0.47 (16--19) & 0.73 / 0.68 (20--23) \\
$\ttok$ MLP       & 0.52 / 0.48 (16--19) & 0.52 / 0.20 (16--19) & 0.64 / 0.60 (20--23) \\
$\vpos$ attention & 0.53 / 0.55 (16--19) & 0.53 / 0.60 (16--19) & 0.22 / 0.21 (20--23) \\
$\vpos$ MLP       & 0.88 / 0.89 (20--23) & 0.81 / 0.71 (24--27) & 0.33 / 0.31 (24--27) \\
\bottomrule
\end{tabular}}
\caption{\textbf{The modules that write the verdict move the evidence and the preference together.}
Response side: the attention or MLP output of a token group is taken from the input with the other response over a window of four layers (in parentheses, the peak window); relative effect on $\ev$ / relative effect on $\pref$, each against what swapping the whole response moves.
95\% half-widths are at most 0.03 on $\ev$ and 0.05 on $\pref$.}
\label{tab:app-e-modules}
\end{table}

\begin{figure*}[tb]
  \centering
  \includegraphics[width=\textwidth]{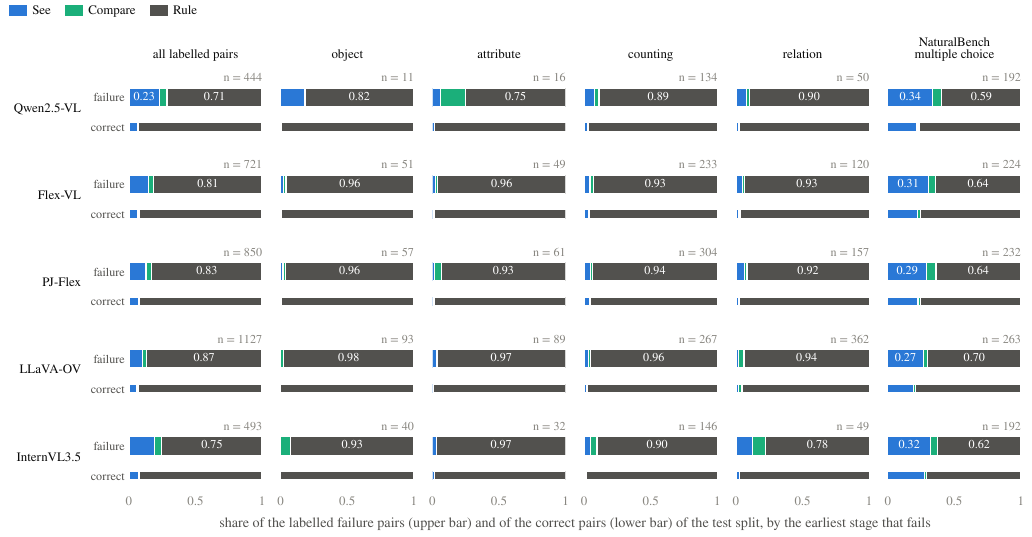}
  \caption{\textbf{Most labeled failures fail at Rule, in every category shown.}
  Response-side failure pairs of the test split by the earliest stage that fails (upper bar: See, Compare, Rule; linear probes), and the correct pairs under the same rules (lower bar), the floor of probe errors; $n$: labeled failure pairs. Yes/no NaturalBench pairs name no attribute of the image and are left out.}
  \label{fig:supp-stages}
\end{figure*}

\para{Stage attribution.}
Each failure pair takes the earliest stage that fails (\cref{tab:app-e-stages}): \emph{See} when a read-out of the visual pipeline (attribute-value probes for counts and colors, the logit lens for objects, other attributes and options, a lens on the two halves of the grid for relations) does not separate the two images in the direction of the claims; \emph{Compare} when it does and the consistency read-out's interaction contrast is not positive; \emph{Rule} otherwise.
The same rules on the correct pairs give the floor of probe errors.
Labels cover 36--53\% of the failure pairs, because yes/no NaturalBench pairs name no attribute of the image (5--6\% labeled, against 0.83--1.00 elsewhere).
Net of probe errors, 78--94\% of the labeled failures are Rule failures; in 95--97\% of them the read-out at $\vpos$ has a positive interaction over the quadruple, but it ranks the failed pair itself correctly in only 0.53--0.77.
By category (\cref{fig:supp-stages}), Rule holds 0.75--0.98 of the labeled failure pairs on VisMin and 0.59--0.70 on NaturalBench multiple choice, where the See share of the failures (0.27--0.34) is close to that of the correct pairs (0.19--0.28), the floor of the visual probes.

\begin{table}[t]
\centering
\footnotesize
\setlength{\tabcolsep}{3pt}
\begin{tabular}{@{}lccccccc@{}}
\toprule
 & & \multicolumn{3}{c}{Labeled failure pairs} & \multicolumn{2}{c}{Rule failures} & \\
\cmidrule(lr){3-5}\cmidrule(lr){6-7}
Judge & Coverage & See & Rule & Rule, net & $\ev'>0$ & Pair & Fact \\
\midrule
Qwen2.5-VL  & 0.36 & 0.23 & 0.71 & 0.78 & 0.95 & 0.53 & 0.72 \\
Flex-VL     & 0.49 & 0.15 & 0.81 & 0.89 & 0.97 & 0.73 & 0.87 \\
PJ-Flex     & 0.53 & 0.13 & 0.83 & 0.91 & 0.97 & 0.76 & 0.86 \\
LLaVA-OV    & 0.51 & 0.10 & 0.87 & 0.94 & 0.97 & 0.77 & 0.92 \\
InternVL3.5 & 0.44 & 0.19 & 0.75 & 0.83 & 0.97 & 0.53 & 0.68 \\
\bottomrule
\end{tabular}
\caption{\textbf{Where failures are lost.}
Coverage: the share of the verdict's failure pairs that carry a stage label (yes/no NaturalBench pairs name no attribute and are almost never labeled).
See, Rule: shares among the labeled failure pairs (Compare: 0.03--0.06).
Rule, net: one minus the excess of the See and Compare shares over those of the correct pairs under the same rules.
Among Rule failures: the share with a positive interaction contrast of the read-out at $\vpos$ over the quadruple ($\ev'>0$), and the share of failed pairs the same read-out ranks correctly (Pair; 0.90--0.97 on correct pairs).
Fact: the share of all failure pairs repaired when the true fact is stated in the instruction (correct pairs broken: 0.00--0.05).
95\% intervals: at most $\pm0.06$ (Pair) and $\pm0.04$ (Coverage, $\ev'>0$, Fact, and the excess of each stage share over the correct pairs).}
\label{tab:app-e-stages}
\end{table}

Stating the true fact in the instruction repairs 0.68--0.92 of all failure pairs (breaking 0.00--0.05 of the correct ones), where a crop of the evidence repairs 0.33--0.56 of the object and attribute failures and 1,024 visual tokens instead of 256 repair 0.15--0.29 (the Qwen2.5-VL lineage): a judge that receives the evidence as text uses it.

\para{The route on natural errors.}
Benchmark pairs have no second image, so the corrupted run reads a black image and the clean states of one group at one layer are restored \cite{meng2022rome}.
``The same route'' was fixed before the run: peak depths ordered $\vtok<\rtok<\ttok<\vpos$, and a rank correlation of at least 0.8 with the group-by-layer profile of \crossexam under the same corruption.
For Qwen2.5-VL the route holds on PPJD (0.88 [0.75, 0.91]) and on the perturbed MLLM-as-a-Judge pairs (0.86 [0.81, 0.89]), and not on VL-RewardBench (0.47 [0.34, 0.59]), where the image hardly moves the verdict toward the label; LLaVA-OV misses the threshold on \crossexam itself (0.77), so its route is not shown.
The order of the peaks holds on all six judge-by-set combinations.

\para{The direction-level test failed.}
If the preference outweighed the evidence as a separate component, some direction of the outputs of the verdict-writing MLPs (layers 20--27, at $\vpos$ or, in InternVL3.5, at the template tokens) would move the interaction without the preference.
We estimated $d_\ev$ (mean interaction contrast) and $d_\pref$ (mean response contrast, signed by the judge's preference without the image) on \crossexam-train and edited $o\leftarrow o+(\gamma-1)\,d\,d^\top(o-\mu)$ in all eight layers, with 20 norm-matched random directions per arm and four predictions fixed before any arm was read.
All four fail, except the amplification on LLaVA-OV.
Ablating $d_\pref$ removes $\ev$ about as much as $|\pref|$ or more ($-78/-79$, $-103/-78$, $-48/-44\%$ in Qwen2.5-VL, LLaVA-OV, InternVL3.5) and lowers \quadacc by 0.09--0.18; amplifying $d_\ev$ amplifies $|\pref|$ nearly in proportion, so \quadacc rises only where $\ev$ is small beside $|\pref|$ (LLaVA-OV, $+0.066$).
At $\vpos$ the two directions are nearly collinear on train (cosine 0.71--0.94); in InternVL3.5 they differ (0.29--0.32), and editing either still moves both.
That the preference outweighs the evidence is a statement about the scores; where the verdict is written the two are one signal.

\clearpage

\section{Additional results: mitigation and abstention}\label{sec:app-results-mitigation}

This section adds to \cref{sec:repair}: every frozen remedy with its intervals and controls (\cref{sec:app-remedies}),
the analysis of which edits can repair a judge and why the reader decides (\cref{sec:app-reader}), what RL debiasing
changes inside a judge (\cref{sec:app-rl}), and the full account of \recusal, abstention from internal signals
(\cref{sec:recusal}; \cref{sec:app-recusal}). The protocol of the remedies is in \cref{sec:app-remedy-protocol}.

\subsection{Remedies: the full comparison}\label{sec:app-remedies}

The remedies, their configurations, the selection rule, the coverage of the table and the success criteria are in
\cref{sec:app-remedy-protocol}.

\begin{figure*}[tb]
  \centering
  \includegraphics[width=\textwidth]{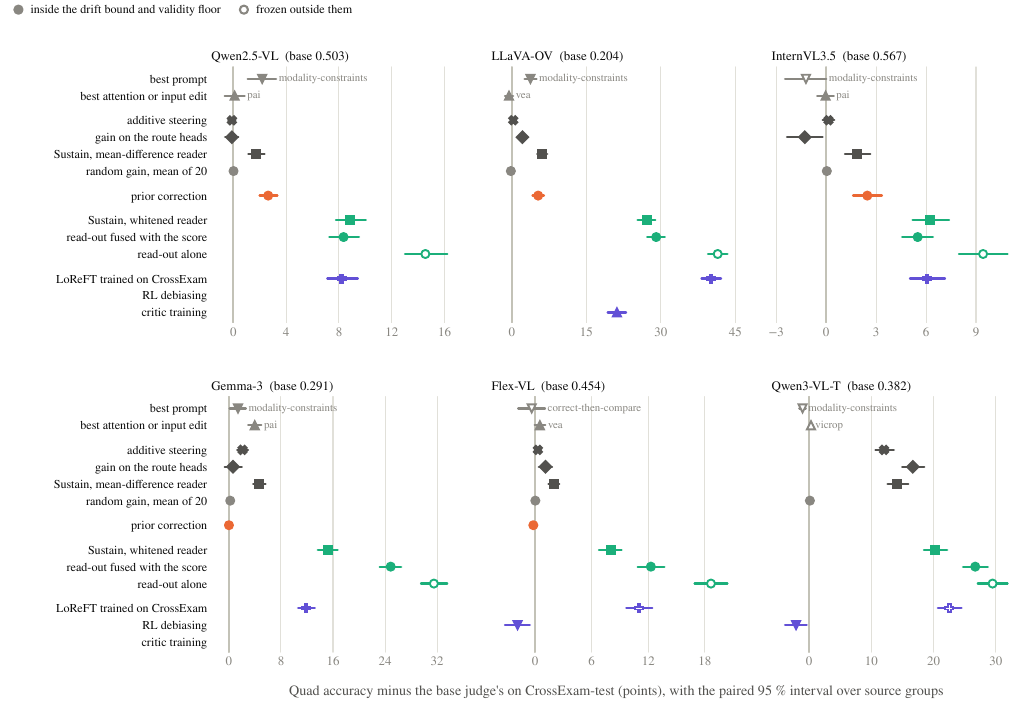}
  \caption{\textbf{The remedy families of \cref{fig:repair}a with their intervals.}
  \quadacc on \crossexam-test minus that of the base judge, in points, with the paired 95\% interval over source groups, for each family in the order and colors of \cref{fig:repair}, and the mean of the 20 norm-matched random gains as the control; open: frozen outside the drift bound or the validity floor. The rows of the best prompt and attention or input edit name the row chosen on dev. Each panel spans its own values.}
  \label{fig:supp-remedies}
\end{figure*}

\para{Every frozen row} is in \cref{tab:app-g-frozen}, and \cref{fig:supp-remedies} draws the families of \cref{fig:repair}a with their intervals. No prompt, attention or input edit inside the drift bound gains
more than 4.0 points on any judge. The prompts that make a judge reason before scoring lower \quadacc wherever the
reasoning is generated: $-5.8$ and $-8.1$ points on Qwen2.5-VL, and with the rationale regenerated (400 quadruples for
Flex-VL, 150 for Qwen3-VL-T) $-13.8$ and $-34.2$ on Flex-VL and $-30.7$ on Qwen3-VL-T. Read-out fusion gains $+5.5$ to
$+29.1$ points, read-out alone $+9.4$ to $+41.5$, and the random gain stays within 0.2 points of the base, so the gain
of \sustain comes from its reader, not from the size of the change. With the rationale regenerated, \sustain
(mean-difference reader) gains $+3.5$ $[+1.8,+5.5]$ on Flex-VL and $+28.0$ $[+21.0,+35.6]$ on Qwen3-VL-T; at the
response positions of Flex-VL it repairs 452 failure pairs and breaks 427 over the 11{,}768 regenerated test rationales.

\begin{table*}[p]
\centering\footnotesize
\setlength{\tabcolsep}{4pt}
\resizebox{\ifdim\width>\textwidth\textwidth\else\width\fi}{!}{%
\begin{tabular}{@{}lcccccc@{}}
\toprule
Remedy & Qwen2.5-VL & LLaVA-OV & InternVL3.5 & Gemma-3 & Flex-VL & Qwen3-VL-T \\
\midrule
base \quadacc & $50.3$ & $20.4$ & $56.7$ & $29.1$ & $45.4$ & $38.2$ \\
\midrule
\multicolumn{7}{@{}l}{\emph{Prompts}} \\
modality constraints & $+2.2$\,{\scriptsize$[+1.1,+3.2]$} & $+3.8$\,{\scriptsize$[+2.6,+5.0]$} & \textcolor{gray}{$-1.2$\,{\scriptsize$[-2.5,0.0]$}$^\dagger$} & $+1.4$\,{\scriptsize$[+0.1,+2.6]$} & \textcolor{gray}{$+0.7$\,{\scriptsize$[-0.0,+1.4]$}$^\dagger$} & $-1.0$\,{\scriptsize$[-1.6,-0.5]$}$^\dagger$ \\
modality reasoning & $-5.8$\,{\scriptsize$[-7.1,-4.4]$}$^\dagger$ & -- & -- & -- & \textcolor{gray}{$-0.5$\,{\scriptsize$[-1.2,+0.3]$}$^\dagger$} & \textcolor{gray}{$-0.3$\,{\scriptsize$[-0.8,+0.2]$}$^\dagger$} \\
correct-then-compare & \textcolor{gray}{$+1.5$\,{\scriptsize$[-0.5,+3.5]$}$^\dagger$} & -- & -- & -- & \textcolor{gray}{$-0.3$\,{\scriptsize$[-1.8,+1.1]$}$^\dagger$} & -- \\
grounded-verification chain & $-8.1$\,{\scriptsize$[-10.4,-6.0]$}$^\dagger$ & -- & -- & -- & \textcolor{gray}{$+0.3$\,{\scriptsize$[-0.5,+1.1]$}$^\dagger$} & $+6.8$\,{\scriptsize$[+5.8,+7.9]$}$^\dagger$ \\
\midrule
\multicolumn{7}{@{}l}{\emph{Attention and input edits}} \\
PAI & \textcolor{gray}{$+0.1$\,{\scriptsize$[-0.6,+0.9]$}} & $-1.8$\,{\scriptsize$[-2.7,-0.9]$} & \textcolor{gray}{$-0.0$\,{\scriptsize$[-0.5,+0.5]$}} & $+4.0$\,{\scriptsize$[+3.0,+5.0]$} & -- & -- \\
VTI & $-1.0$\,{\scriptsize$[-1.9,-0.0]$} & $-0.8$\,{\scriptsize$[-1.6,-0.1]$} & \textcolor{gray}{$+0.0$\,{\scriptsize$[-0.8,+0.9]$}} & \textcolor{gray}{$+0.2$\,{\scriptsize$[-0.9,+1.4]$}} & -- & -- \\
VEA & \textcolor{gray}{$+0.6$\,{\scriptsize$[-0.3,+1.5]$}} & \textcolor{gray}{$-0.6$\,{\scriptsize$[-1.4,+0.3]$}} & \textcolor{gray}{$-0.5$\,{\scriptsize$[-1.4,+0.4]$}} & $+2.2$\,{\scriptsize$[+1.0,+3.3]$} & \textcolor{gray}{$+0.5$\,{\scriptsize$[-0.0,+1.1]$}} & -- \\
ViCrop & \textcolor{gray}{$+1.0$\,{\scriptsize$[-0.3,+2.3]$}} & -- & -- & -- & -- & $+0.3$\,{\scriptsize$[+0.1,+0.6]$}$^\dagger$ \\
second look & $-2.2$\,{\scriptsize$[-3.1,-1.3]$} & -- & -- & -- & -- & -- \\
\midrule
\multicolumn{7}{@{}l}{\emph{Additive steering}} \\
additive steering & \textcolor{gray}{$-0.1$\,{\scriptsize$[-0.4,+0.2]$}} & \textcolor{gray}{$+0.3$\,{\scriptsize$[-0.1,+0.8]$}} & \textcolor{gray}{$+0.1$\,{\scriptsize$[-0.2,+0.5]$}} & $+2.1$\,{\scriptsize$[+1.3,+2.9]$} & \textcolor{gray}{$+0.3$\,{\scriptsize$[-0.0,+0.7]$}} & $+12.0$\,{\scriptsize$[+10.7,+13.6]$} \\
\quad at response positions & \textcolor{gray}{$0.0$\,{\scriptsize$[-0.1,+0.1]$}} & $+2.4$\,{\scriptsize$[+1.7,+3.1]$} & \textcolor{gray}{$-0.0$\,{\scriptsize$[-0.5,+0.5]$}} & $+7.3$\,{\scriptsize$[+5.9,+8.8]$} & $+1.8$\,{\scriptsize$[+1.3,+2.3]$} & -- \\
\quad gated & \textcolor{gray}{$0.0$\,{\scriptsize$[0.0,0.0]$}} & \textcolor{gray}{$+0.3$\,{\scriptsize$[0.0,+0.7]$}} & \textcolor{gray}{$+0.1$\,{\scriptsize$[-0.2,+0.5]$}} & $+0.9$\,{\scriptsize$[+0.4,+1.5]$} & \textcolor{gray}{$+0.1$\,{\scriptsize$[-0.2,+0.4]$}} & \textcolor{gray}{$+0.0$\,{\scriptsize$[0.0,+0.1]$}} \\
\midrule
\multicolumn{7}{@{}l}{\emph{Bridge edits (\sustain) and their variants}} \\
\sustain (mean-difference reader) & $+1.7$\,{\scriptsize$[+1.1,+2.4]$} & $+6.1$\,{\scriptsize$[+5.1,+7.1]$} & $+1.9$\,{\scriptsize$[+1.1,+2.6]$} & $+4.7$\,{\scriptsize$[+3.7,+5.6]$} & $+2.0$\,{\scriptsize$[+1.4,+2.6]$} & $+14.2$\,{\scriptsize$[+12.6,+15.9]$} \\
\quad at response positions & $+2.0$\,{\scriptsize$[+1.4,+2.6]$} & $+14.0$\,{\scriptsize$[+12.5,+15.4]$} & $+1.8$\,{\scriptsize$[+0.9,+2.7]$} & $+6.5$\,{\scriptsize$[+5.5,+7.6]$} & \textcolor{gray}{$-0.1$\,{\scriptsize$[-0.9,+0.7]$}} & -- \\
\quad gated & \textcolor{gray}{$-0.0$\,{\scriptsize$[-0.3,+0.2]$}} & $+1.0$\,{\scriptsize$[+0.4,+1.6]$} & \textcolor{gray}{$+0.3$\,{\scriptsize$[-0.1,+0.8]$}} & $+0.9$\,{\scriptsize$[+0.6,+1.3]$} & \textcolor{gray}{$0.0$\,{\scriptsize$[0.0,0.0]$}} & \textcolor{gray}{$+0.0$\,{\scriptsize$[0.0,+0.1]$}} \\
attention route & \textcolor{gray}{$-0.0$\,{\scriptsize$[-0.3,+0.2]$}} & \textcolor{gray}{$-0.2$\,{\scriptsize$[-0.6,+0.3]$}} & \textcolor{gray}{$+0.0$\,{\scriptsize$[-0.2,+0.2]$}} & \textcolor{gray}{$+0.2$\,{\scriptsize$[-0.1,+0.5]$}} & \textcolor{gray}{$+0.1$\,{\scriptsize$[-0.2,+0.3]$}} & \textcolor{gray}{$-0.0$\,{\scriptsize$[-0.2,+0.1]$}} \\
\quad at response positions & \textcolor{gray}{$+0.3$\,{\scriptsize$[-0.1,+0.8]$}} & \textcolor{gray}{$+0.6$\,{\scriptsize$[-0.3,+1.4]$}} & \textcolor{gray}{$0.0$\,{\scriptsize$[-0.4,+0.4]$}} & $+2.9$\,{\scriptsize$[+1.7,+4.0]$} & -- & -- \\
\quad gated & \textcolor{gray}{$0.0$\,{\scriptsize$[0.0,0.0]$}} & \textcolor{gray}{$-0.1$\,{\scriptsize$[-0.3,0.0]$}} & \textcolor{gray}{$0.0$\,{\scriptsize$[0.0,0.0]$}} & $+0.2$\,{\scriptsize$[+0.0,+0.4]$} & \textcolor{gray}{$0.0$\,{\scriptsize$[0.0,0.0]$}} & \textcolor{gray}{$0.0$\,{\scriptsize$[0.0,0.0]$}} \\
\sustain (whitened reader) & $+8.9$\,{\scriptsize$[+7.8,+10.0]$} & $+27.1$\,{\scriptsize$[+25.3,+28.9]$} & $+6.3$\,{\scriptsize$[+5.2,+7.4]$} & $+15.2$\,{\scriptsize$[+13.7,+16.7]$} & $+8.0$\,{\scriptsize$[+6.8,+9.2]$} & $+20.2$\,{\scriptsize$[+18.4,+22.2]$} \\
\quad at response positions & $+5.9$\,{\scriptsize$[+4.8,+7.0]$} & $+15.3$\,{\scriptsize$[+13.9,+16.7]$} & $+5.8$\,{\scriptsize$[+4.6,+7.0]$} & $+15.9$\,{\scriptsize$[+14.5,+17.4]$} & -- & -- \\
cross-position \sustain & \textcolor{gray}{$-0.1$\,{\scriptsize$[-0.6,+0.4]$}} & $+23.1$\,{\scriptsize$[+21.3,+24.8]$} & $+6.7$\,{\scriptsize$[+5.7,+7.8]$} & $+9.9$\,{\scriptsize$[+8.6,+11.3]$} & -- & -- \\
one-sided \sustain & $+11.0$\,{\scriptsize$[+9.7,+12.4]$} & $+29.2$\,{\scriptsize$[+27.4,+31.0]$} & $+5.4$\,{\scriptsize$[+4.3,+6.4]$} & $+14.4$\,{\scriptsize$[+13.0,+16.0]$} & -- & -- \\
route-head gain & \textcolor{gray}{$-0.1$\,{\scriptsize$[-0.6,+0.4]$}} & $+2.2$\,{\scriptsize$[+1.4,+3.0]$} & $-1.3$\,{\scriptsize$[-2.4,-0.2]$} & \textcolor{gray}{$+0.6$\,{\scriptsize$[-0.6,+2.0]$}} & $+1.1$\,{\scriptsize$[+0.4,+1.8]$} & $+16.7$\,{\scriptsize$[+15.0,+18.5]$} \\
\midrule
\multicolumn{7}{@{}l}{\emph{Random controls}} \\
random gain (20) & \textcolor{gray}{$+0.0$\,{\scriptsize$[-0.2,+0.2]$}} & \textcolor{gray}{$-0.2$\,{\scriptsize$[-0.4,+0.1]$}} & \textcolor{gray}{$+0.0$\,{\scriptsize$[-0.1,+0.2]$}} & $+0.2$\,{\scriptsize$[+0.0,+0.4]$} & \textcolor{gray}{$+0.0$\,{\scriptsize$[-0.1,+0.1]$}} & \textcolor{gray}{$+0.1$\,{\scriptsize$[-0.0,+0.3]$}} \\
random bridge (5) & $-2.7$\,{\scriptsize$[-3.5,-1.9]$} & $-1.8$\,{\scriptsize$[-2.7,-0.8]$} & $-4.4$\,{\scriptsize$[-5.2,-3.7]$} & $+3.4$\,{\scriptsize$[+2.6,+4.3]$} & $-4.5$\,{\scriptsize$[-5.2,-3.8]$} & $-6.1$\,{\scriptsize$[-7.3,-4.7]$} \\
random, whitened reader (5) & $-3.8$\,{\scriptsize$[-4.7,-2.9]$} & $-2.3$\,{\scriptsize$[-3.2,-1.5]$} & $-5.2$\,{\scriptsize$[-6.1,-4.4]$} & \textcolor{gray}{$+0.5$\,{\scriptsize$[-0.6,+1.5]$}} & -- & -- \\
random, cross-position (5) & \textcolor{gray}{$+0.1$\,{\scriptsize$[-0.3,+0.5]$}} & $-5.0$\,{\scriptsize$[-5.9,-4.1]$} & $-1.5$\,{\scriptsize$[-2.2,-0.8]$} & \textcolor{gray}{$-0.5$\,{\scriptsize$[-1.5,+0.4]$}} & -- & -- \\
random, one-sided (5) & $-10.1$\,{\scriptsize$[-10.9,-9.3]$} & $-3.3$\,{\scriptsize$[-4.2,-2.5]$} & $-8.5$\,{\scriptsize$[-9.1,-7.8]$} & $-2.0$\,{\scriptsize$[-2.7,-1.4]$} & -- & -- \\
random head gain (5) & \textcolor{gray}{$+0.4$\,{\scriptsize$[-0.0,+0.7]$}} & \textcolor{gray}{$+0.0$\,{\scriptsize$[-0.4,+0.5]$}} & $-1.0$\,{\scriptsize$[-1.5,-0.5]$} & $-1.0$\,{\scriptsize$[-1.6,-0.4]$} & -- & -- \\
\midrule
\multicolumn{7}{@{}l}{\emph{Output remedies}} \\
read-out alone & $+14.5$\,{\scriptsize$[+13.0,+16.2]$}$^\dagger$ & $+41.5$\,{\scriptsize$[+39.5,+43.4]$}$^\dagger$ & $+9.4$\,{\scriptsize$[+8.0,+10.9]$}$^\dagger$ & $+31.5$\,{\scriptsize$[+29.5,+33.6]$}$^\dagger$ & $+18.6$\,{\scriptsize$[+16.9,+20.4]$}$^\dagger$ & $+29.5$\,{\scriptsize$[+27.1,+31.9]$}$^\dagger$ \\
read-out fusion & $+8.3$\,{\scriptsize$[+7.3,+9.5]$} & $+29.1$\,{\scriptsize$[+27.3,+30.8]$} & $+5.5$\,{\scriptsize$[+4.6,+6.4]$} & $+24.9$\,{\scriptsize$[+23.2,+26.5]$} & $+12.3$\,{\scriptsize$[+10.9,+13.7]$} & $+26.7$\,{\scriptsize$[+24.7,+28.7]$} \\
likelihood fusion & $+2.6$\,{\scriptsize$[+1.8,+3.4]$} & $+12.6$\,{\scriptsize$[+11.2,+14.1]$} & $+1.2$\,{\scriptsize$[+0.6,+1.8]$} & $+14.6$\,{\scriptsize$[+13.1,+16.1]$} & $+5.5$\,{\scriptsize$[+4.3,+6.7]$} & $+17.6$\,{\scriptsize$[+15.9,+19.2]$} \\
prior correction & $+2.6$\,{\scriptsize$[+2.0,+3.3]$} & $+5.3$\,{\scriptsize$[+4.2,+6.5]$} & $+2.5$\,{\scriptsize$[+1.6,+3.3]$} & \textcolor{gray}{$0.0$\,{\scriptsize$[0.0,0.0]$}} & \textcolor{gray}{$-0.2$\,{\scriptsize$[-0.5,+0.1]$}} & -- \\
calibration & $+2.1$\,{\scriptsize$[+1.3,+2.9]$} & $+3.3$\,{\scriptsize$[+2.5,+4.0]$} & $+2.3$\,{\scriptsize$[+1.5,+3.1]$}$^\dagger$ & $+10.1$\,{\scriptsize$[+9.0,+11.2]$} & $+3.9$\,{\scriptsize$[+3.1,+4.7]$} & $+17.8$\,{\scriptsize$[+15.9,+19.7]$}$^\dagger$ \\
\midrule
\multicolumn{7}{@{}l}{\emph{Training}} \\
LoReFT on \crossexam-train & $+8.2$\,{\scriptsize$[+7.1,+9.4]$} & $+40.1$\,{\scriptsize$[+38.2,+42.1]$} & $+6.1$\,{\scriptsize$[+5.0,+7.1]$} & $+11.9$\,{\scriptsize$[+10.6,+13.2]$} & $+11.0$\,{\scriptsize$[+9.7,+12.4]$}$^\dagger$ & $+22.5$\,{\scriptsize$[+20.7,+24.5]$}$^\dagger$ \\
LoReFT on PPJD & $+6.0$\,{\scriptsize$[+4.8,+7.3]$} & -- & -- & -- & \textcolor{gray}{$+0.2$\,{\scriptsize$[-0.1,+0.5]$}} & -- \\
\midrule
\multicolumn{7}{@{}l}{\emph{Trained judges (trained judge minus the judge it was trained from)}} \\
RL debiasing (PJ-Flex, PJ-Qwen3) & -- & -- & -- & -- & $-1.8$\,{\scriptsize$[-3.2,-0.5]$} & $-2.1$\,{\scriptsize$[-3.9,-0.4]$} \\
critic training (LLaVA-Critic-7B) & -- & $+21.2$\,{\scriptsize$[+19.3,+23.0]$} & -- & -- & -- & -- \\
\bottomrule
\end{tabular}
}

\caption{\textbf{Every frozen remedy on \crossexam-test.} Change in \quadacc from the base judge, in points, with the paired 95\% interval over source groups (2{,}875 quadruples per judge); gray: the interval holds zero. The first row gives the base judge's \quadacc in percent. $^\dagger$: no configuration met the drift bound and the validity floor on \crossexam-dev, so the row was frozen at its configuration of highest dev \quadacc (read-out alone replaces every score and lies outside the bound by construction). Flex-VL and Qwen3-VL-T are read by the direct effect at the verdict position with their base rationale held fixed. Random controls are the mean over the members read (in parentheses). Prior correction is frozen at weight 0 on Gemma-3, which is the base judge. --: not run (an adapter without a second image position, a family with one representative judge, a \sustain variant run on the direct-score judges only, or no frozen configuration) or not applicable (a trained judge was released for three of the judges; Qwen3-VL-T gives no score without the image).}
\label{tab:app-g-frozen}
\end{table*}

\para{What read-out fusion repairs.} \Cref{tab:app-r-fusion} separates what read-out fusion repairs by how the base judge failed: on Gemma-3 and Qwen3-VL-T,
whose expected scores sit near integers, nine in ten of the repaired quadruples had failed only by ties, and not counting
ties as errors the gain falls to 10.1 and 8.6 points; on the other four judges it changes by 1.2 to 4.2 points.

\begin{table}[t]
\centering\footnotesize
\setlength{\tabcolsep}{3.5pt}
\resizebox{\ifdim\width>\columnwidth\columnwidth\else\width\fi}{!}{%
\begin{tabular}{@{}lcccccc@{}}
\toprule
 & \multicolumn{2}{c}{Gain (points)} & Base failures & & Repaired & \\
\cmidrule(lr){2-3}
 & $3\sigma$ rule & margin $>0$ & ties only & Repaired & ties only & Broken \\
\midrule
Qwen2.5-VL-7B & +8.3 & +7.1 & 9\% & 264 & 33\% & 24 \\
Flex-VL-7B & +12.3 & +8.1 & 19\% & 385 & 58\% & 32 \\
Qwen3-VL-8B-Thinking & +26.7 & +8.6 & 47\% & 776 & 90\% & 9 \\
LLaVA-OV-7B & +29.1 & +27.1 & 18\% & 857 & 34\% & 21 \\
InternVL3.5-8B & +5.5 & +4.3 & 15\% & 179 & 60\% & 21 \\
Gemma-3-12B & +24.9 & +10.1 & 58\% & 723 & 94\% & 8 \\
\bottomrule
\end{tabular}}
\caption{\textbf{What read-out fusion repairs} (\crossexam-test). Gain in \quadacc with each judge's tie rule and at a positive margin; ties only: a failed quadruple with no pair below $-3\sigma$, which fails because some margin is within the tie width.}
\label{tab:app-r-fusion}
\end{table}

\para{Controls of re-reading.} Two controls ask whether the fusion's gain needs the judge's own state
(\cref{tab:app-r-controls}). A linear read-out of SigLIP2 image and response embeddings, fitted on train with the
construction labels and selected on dev among two encoders and two feature maps, orders only 24\% of the test
quadruples at a positive margin: dual encoders miss minimal pairs, and NaturalBench was collected against CLIP-style
models~\cite{li2024naturalbench}. Fused with a judge's score it gains at most 11.4 points with the tie rule, mostly by
breaking ties, and loses up to 5.4 at a positive margin. The judge's zero-shot yes/no answer to whether the response is
consistent with the image orders 43--59\% of the quadruples alone and, fused the same way, gains on every judge, but
stays 1.8--15.4 points below the fusion with the read-out of the state; it raises $\absB$ as much as that fusion and
$\ev$ less on five judges. Both controls are selected on dev by the remedy rule and read on test once.

\begin{table*}[t]
\centering\footnotesize
\setlength{\tabcolsep}{6pt}
\begin{tabular}{@{}lcccc@{}}
\toprule
 & External alone & External fusion & Self-check fusion & Judge-state fusion \\
\midrule
Qwen2.5-VL-7B & -30.1 / -29.2 & +0.0 / +0.0 & +1.9 / +1.0 & +8.3 / +7.1 \\
Flex-VL-7B & -25.0 / -27.1 & +2.3 / +0.2 & +9.4 / +5.3 & +12.3 / +8.1 \\
Qwen3-VL-8B-Thinking & -16.5 / -33.3 & +11.4 / -5.4 & +24.9 / +6.8 & +26.7 / +8.6 \\
LLaVA-OV-7B & +0.3 / -2.5 & +5.4 / +3.3 & +13.6 / +11.6 & +29.1 / +27.1 \\
InternVL3.5-8B & -37.2 / -36.0 & +0.0 / +0.0 & +3.1 / +1.7 & +5.5 / +4.3 \\
Gemma-3-12B & -11.1 / -24.3 & +9.4 / -4.8 & +16.8 / +3.0 & +24.9 / +10.1 \\
\bottomrule
\end{tabular}
\caption{\textbf{Controls of re-reading} (\crossexam-test). Change in \quadacc from the base judge, in points, with the tie rule / at a positive margin: a linear read-out of an external image--text encoder (SigLIP2, image and response embeddings, fitted on train with the same labels) alone and fused with the judge's score; the judge's own zero-shot yes/no answer to whether the response is consistent with the image, fused with its score; and the fusion with the read-out of the judge's state (\cref{fig:repair}). Every fusion is selected on dev by the rule of \cref{sec:repair}. The judge-state fusion is above both controls on every judge, with every paired interval above zero.}
\label{tab:app-r-controls}
\end{table*}

\para{Looking harder where the image is read.} The PAI row of the remedy table raised attention to the image tokens at
the last query of each pass: the verdict position for a direct-score judge, the verdict position and the generated
rationale for a rationale-first one; no pass raised the claim or the response. The row \texttt{pai-read} applies the same
edit at the response tokens and the verdict position, or at every position after the image, the set chosen on dev with
the strength and the first layer (16 arms per judge, the rule of \cref{sec:app-m-edits}, rationale-first judges by their
direct effect). On test it changes \quadacc by $-1.1$ to $+2.1$ points (\cref{tab:app-r-look}), inside the range of the
attention and input edits and far below read-out fusion; it repairs at most 4.2\% of the failures with $\absB>\ev$. The
row \texttt{resolution} gives the Qwen judges 1{,}024 visual tokens and InternVL3.5 four tiles with the thumbnail; it
gains $+0.2$ to $+2.4$ points. On Qwen2.5-VL and InternVL3.5 it raises $\ev$ by 0.027 and leaves $\absB$ in place, and it
repairs 8.5--9.8\% of the failures with $\absB>\ev$, as many as the fusion, but it also breaks 7--9\% of the right
quadruples, where the fusion breaks 1.3--1.7\%; for Qwen2.5-VL its verdicts are those of the resolution analysis of
\cref{sec:app-causal}, whose repairs of 15--29\% of failed pairs thus net out to $+2.1$ points. Neither row was in the
plan of the remedy table, and neither changes \cref{fig:repair}.

\begin{table}[t]
\centering\footnotesize
\setlength{\tabcolsep}{3.5pt}
\resizebox{\ifdim\width>\columnwidth\columnwidth\else\width\fi}{!}{%
\begin{tabular}{@{}lcccc@{}}
\toprule
 & \multicolumn{2}{c}{PAI where the image is read} & \multicolumn{2}{c}{1{,}024 visual tokens} \\
\cmidrule(lr){2-3}\cmidrule(l){4-5}
 & $3\sigma$ rule & margin $>0$ & $3\sigma$ rule & margin $>0$ \\
\midrule
Qwen2.5-VL-7B & +0.9 [+0.1, +1.7] & +0.1 & +2.1 [+0.8, +3.3] & +1.1 \\
Flex-VL-7B & +2.1 [+1.2, +2.9] & +1.3 & +0.7 [-0.0, +1.4] & +0.8 \\
Qwen3-VL-8B-Thinking & +0.1 [-0.1, +0.3] & -0.0 & +0.2 [-0.1, +0.5] & -0.7 \\
LLaVA-OV-7B & -1.1 [-2.1, -0.0] & -2.1 & --- & --- \\
InternVL3.5-8B & +0.6 [+0.0, +1.2] & +0.1 & +2.4 [+1.3, +3.6] & +2.2 \\
Gemma-3-12B & -0.3 [-1.8, +1.2] & -4.5 & --- & --- \\
\bottomrule
\end{tabular}}
\caption{\textbf{Looking harder where the image is read} (\crossexam-test). Change in \quadacc from the base judge, in points, with paired 95\% intervals for the tie rule. PAI raises attention to the image at the response positions or at every position after the image (chosen on dev), where the remedy table's PAI raised it at the verdict position only; the larger budget is 1{,}024 visual tokens for the Qwen judges and four tiles with the thumbnail for InternVL3.5, and does not apply to the fixed grids of LLaVA-OV and Gemma-3 (---). Rationale-first judges: direct effects.}
\label{tab:app-r-look}
\end{table}

\para{The \sustain variants} were designed after the first test read of \sustain with the mean-difference reader,
selected on dev alone and read on test once (\cref{tab:app-g-variants}); the $\beta$ grids of the whitened and one-sided
arms were extended on dev before that read. Changing the reader improves the bridge on all four direct-score judges ($+4.4$ to
$+21.0$ points), to $+6.3$ to $+27.1$ over the base. The whitened and one-sided arms are within $-1.9$ to $+2.6$ points
of read-out fusion on three judges and about 10 below it on Gemma-3. The form of the write matters less than the
reader: the one-sided penalty differs from the symmetric bridge by $-0.9$ to $+2.1$ points and raises false rejection
by 4.5 to 10.1 points. The route-head gain is below the mean-difference reader on every direct-score judge. On
Flex-VL and Qwen3-VL-T, selected after these reads (\cref{tab:app-g-frozen}), the whitened reader improves the bridge
by $+6.0$ $[+5.0,+7.1]$ and $+6.1$ $[+4.8,+7.2]$ points and stays $4.3$ and $6.4$ points below fusion; the route-head
gain differs from the mean-difference reader by $-0.9$ $[-1.6,-0.1]$ and $+2.5$ $[+1.4,+3.5]$. The whitened reader
repairs 0.290, 0.591 and 0.342 of the Rule failures of Qwen2.5-VL, LLaVA-OV and InternVL3.5, as read-out fusion does
(0.287, 0.647, 0.313); the mean-difference reader repairs 0.091, 0.304 and 0.162. Every test difference of the three
repairing variants from the mean-difference reader and from fusion is within 5 points of its dev value.

\begin{table*}[t]
\centering\footnotesize
\setlength{\tabcolsep}{3.5pt}
\resizebox{\ifdim\width>\textwidth\textwidth\else\width\fi}{!}{%
\begin{tabular}{@{}llcccccl@{}}
\toprule
Judge & Remedy & $-$\,base & $-$\,\sustain (mean-diff.) & $-$\,additive & $-$\,own random & $-$\,read-out fusion & Holds \\
\midrule
Qwen2.5-VL & \sustain (whitened) & $+8.9$\,{\scriptsize$[+7.8,+10.0]$} & $+7.1$\,{\scriptsize$[+6.1,+8.2]$} & $+9.0$\,{\scriptsize$[+7.8,+10.2]$} & $+12.7$\,{\scriptsize$[+11.6,+13.7]$} & \textcolor{gray}{$+0.5$\,{\scriptsize$[-0.1,+1.2]$}} & I, 1, 4 \\
 & cross-position & \textcolor{gray}{$-0.1$\,{\scriptsize$[-0.6,+0.4]$}} & $-1.8$\,{\scriptsize$[-2.5,-1.1]$} & \textcolor{gray}{$+0.0$\,{\scriptsize$[-0.4,+0.5]$}} & \textcolor{gray}{$-0.2$\,{\scriptsize$[-0.6,+0.3]$}} & $-8.4$\,{\scriptsize$[-9.6,-7.3]$} & none \\
 & one-sided & $+11.0$\,{\scriptsize$[+9.7,+12.4]$} & $+9.3$\,{\scriptsize$[+7.9,+10.6]$} & $+11.1$\,{\scriptsize$[+9.7,+12.5]$} & $+21.1$\,{\scriptsize$[+19.8,+22.4]$} & $+2.6$\,{\scriptsize$[+1.5,+3.8]$} & I, 1, 4 \\
 & route-head gain & \textcolor{gray}{$-0.1$\,{\scriptsize$[-0.6,+0.4]$}} & $-1.8$\,{\scriptsize$[-2.6,-1.1]$} & \textcolor{gray}{$0.0$\,{\scriptsize$[-0.5,+0.5]$}} & \textcolor{gray}{$-0.5$\,{\scriptsize$[-1.0,+0.0]$}} & $-8.5$\,{\scriptsize$[-9.6,-7.3]$} & none \\
\addlinespace[1pt]
LLaVA-OV & \sustain (whitened) & $+27.1$\,{\scriptsize$[+25.3,+28.9]$} & $+21.0$\,{\scriptsize$[+19.4,+22.7]$} & $+26.8$\,{\scriptsize$[+25.1,+28.5]$} & $+29.5$\,{\scriptsize$[+27.7,+31.1]$} & $-1.9$\,{\scriptsize$[-3.1,-0.9]$} & I, 1, 4 \\
 & cross-position & $+23.1$\,{\scriptsize$[+21.3,+24.8]$} & $+17.0$\,{\scriptsize$[+15.4,+18.6]$} & $+22.8$\,{\scriptsize$[+21.0,+24.5]$} & $+28.1$\,{\scriptsize$[+26.4,+29.8]$} & $-6.0$\,{\scriptsize$[-7.7,-4.3]$} & I, 1, 4 \\
 & one-sided & $+29.2$\,{\scriptsize$[+27.4,+31.0]$} & $+23.1$\,{\scriptsize$[+21.5,+24.7]$} & $+28.9$\,{\scriptsize$[+27.1,+30.7]$} & $+32.5$\,{\scriptsize$[+30.8,+34.1]$} & \textcolor{gray}{$+0.1$\,{\scriptsize$[-1.2,+1.3]$}} & I, 1, 4 \\
 & route-head gain & $+2.2$\,{\scriptsize$[+1.4,+3.0]$} & $-3.9$\,{\scriptsize$[-4.9,-3.0]$} & $+1.8$\,{\scriptsize$[+1.1,+2.7]$} & $+2.1$\,{\scriptsize$[+1.4,+2.9]$} & $-26.9$\,{\scriptsize$[-28.6,-25.2]$} & none \\
\addlinespace[1pt]
InternVL3.5 & \sustain (whitened) & $+6.3$\,{\scriptsize$[+5.2,+7.4]$} & $+4.4$\,{\scriptsize$[+3.4,+5.3]$} & $+6.1$\,{\scriptsize$[+5.1,+7.2]$} & $+11.5$\,{\scriptsize$[+10.5,+12.5]$} & $+0.8$\,{\scriptsize$[+0.1,+1.4]$} & I, 4 \\
 & cross-position & $+6.7$\,{\scriptsize$[+5.7,+7.8]$} & $+4.8$\,{\scriptsize$[+3.8,+5.9]$} & $+6.5$\,{\scriptsize$[+5.5,+7.7]$} & $+8.2$\,{\scriptsize$[+7.3,+9.2]$} & $+1.2$\,{\scriptsize$[+0.4,+2.1]$} & I, 4 \\
 & one-sided & $+5.4$\,{\scriptsize$[+4.3,+6.4]$} & $+3.5$\,{\scriptsize$[+2.4,+4.5]$} & $+5.2$\,{\scriptsize$[+4.2,+6.3]$} & $+13.8$\,{\scriptsize$[+12.8,+14.8]$} & \textcolor{gray}{$-0.1$\,{\scriptsize$[-1.1,+0.8]$}} & I, 4 \\
 & route-head gain & $-1.3$\,{\scriptsize$[-2.4,-0.2]$} & $-3.2$\,{\scriptsize$[-4.3,-2.0]$} & $-1.4$\,{\scriptsize$[-2.5,-0.4]$} & \textcolor{gray}{$-0.3$\,{\scriptsize$[-1.4,+0.7]$}} & $-6.8$\,{\scriptsize$[-7.9,-5.5]$} & none \\
\addlinespace[1pt]
Gemma-3 & \sustain (whitened) & $+15.2$\,{\scriptsize$[+13.7,+16.7]$} & $+10.5$\,{\scriptsize$[+9.2,+11.8]$} & $+13.1$\,{\scriptsize$[+11.7,+14.5]$} & $+14.7$\,{\scriptsize$[+13.4,+15.9]$} & $-9.7$\,{\scriptsize$[-11.2,-8.3]$} & I, 1, 4 \\
 & cross-position & $+9.9$\,{\scriptsize$[+8.6,+11.3]$} & $+5.2$\,{\scriptsize$[+4.1,+6.4]$} & $+7.8$\,{\scriptsize$[+6.7,+9.0]$} & $+10.4$\,{\scriptsize$[+9.3,+11.6]$} & $-15.0$\,{\scriptsize$[-16.4,-13.4]$} & I, 1, 4 \\
 & one-sided & $+14.4$\,{\scriptsize$[+13.0,+16.0]$} & $+9.7$\,{\scriptsize$[+8.3,+11.2]$} & $+12.3$\,{\scriptsize$[+11.0,+13.8]$} & $+16.4$\,{\scriptsize$[+15.2,+17.8]$} & $-10.4$\,{\scriptsize$[-12.0,-8.9]$} & I, 1, 4 \\
 & route-head gain & \textcolor{gray}{$+0.6$\,{\scriptsize$[-0.6,+2.0]$}} & $-4.1$\,{\scriptsize$[-5.3,-2.7]$} & $-1.5$\,{\scriptsize$[-2.5,-0.4]$} & $+1.6$\,{\scriptsize$[+0.4,+2.9]$} & $-24.2$\,{\scriptsize$[-25.9,-22.5]$} & none \\
\bottomrule
\end{tabular}
}

\caption{\textbf{The four \sustain variants on \crossexam-test} (2{,}875 quadruples per judge), for the four direct-score judges; the whitened reader and the route-head gain of Flex-VL and Qwen3-VL-T, selected later, are in \cref{tab:app-g-frozen}. Paired differences in \quadacc, in points, with 95\% intervals over source groups (gray: holds zero). ``Own random'': the mean of the five members of the variant's norm-matched random control read on test. Holds: I, the variant improves on \sustain with the mean-difference reader; 1 and 4, success criteria 1 (without its clause on RL training) and 4 of \cref{tab:app-g-criteria}. Number of judges, of four, on which I, 1, 4 and a repair confirmed on both natural sets (\cref{tab:app-g-natural}) hold: \sustain (whitened) 4, 3, 4, 3; cross-position 3, 2, 3, 3; one-sided 4, 3, 4, 2; route-head gain 0, 0, 0, 0.}
\label{tab:app-g-variants}
\end{table*}

\para{Natural errors} (\cref{tab:app-g-natural}). Fused with the score, the read-out fitted on \crossexam-train alone
raises pair accuracy on VL-RewardBench on all six judges ($+5.9$ to $+26.1$ points) and on PPJD on all six by the point
estimate, with an interval above zero on five. \sustain with the whitened reader reaches fusion on Qwen2.5-VL and
LLaVA-OV, where its difference from fusion holds zero on both sets; on Gemma-3 every variant stays 17 to 34 points below
fusion. On PPJD of InternVL3.5 the whitened and one-sided arms fail: the judge rejects the correct response in
52.6\% and 53.8\% of the pairs (base 2.6\%), and pair accuracy falls by 21.8 and 32.7 points. Read-out alone fails
the same way there ($-25.0$), and the reader of the whitened arm on this judge is that probe; fusion limits the weight of
the same probe and gains $+5.1$, and the arms that read at the response positions gain $+4.5$. The readings of the
readers on PPJD inputs were not measured.

\begin{table*}[t]
\centering\footnotesize
\setlength{\tabcolsep}{3.5pt}
\resizebox{\ifdim\width>\textwidth\textwidth\else\width\fi}{!}{%
\begin{tabular}{@{}llrrccccccc@{}}
\toprule
& & & & \multicolumn{2}{c}{Read-out} & \multicolumn{4}{c}{\sustain} & Route- \\
\cmidrule(lr){5-6}\cmidrule(lr){7-10}
Judge & Set & Pairs & Base & alone & fusion & mean-diff. & whitened & cross-pos. & one-sided & head gain \\
\midrule
Qwen2.5-VL & VL-RB & $1{,}247$ & $51.9$ & -- & $+9.1$\,{\scriptsize$[+7.4,+11.0]$} & $+2.2$\,{\scriptsize$[+1.2,+3.3]$} & $+8.3$\,{\scriptsize$[+6.4,+10.2]$} & \textcolor{gray}{$+0.1$\,{\scriptsize$[-0.8,+1.0]$}} & $+5.5$\,{\scriptsize$[+3.5,+7.4]$} & $-0.9$\,{\scriptsize$[-1.6,-0.2]$} \\
 & PPJD & $156$ & $71.8$ & -- & \textcolor{gray}{$+3.8$\,{\scriptsize$[0.0,+7.7]$}} & \textcolor{gray}{$+0.6$\,{\scriptsize$[-1.3,+3.2]$}} & $+5.8$\,{\scriptsize$[+1.3,+10.3]$} & \textcolor{gray}{$0.0$\,{\scriptsize$[0.0,0.0]$}} & \textcolor{gray}{$+0.6$\,{\scriptsize$[-1.9,+3.2]$}} & \textcolor{gray}{$0.0$\,{\scriptsize$[-1.9,+1.9]$}} \\
\addlinespace[1pt]
LLaVA-OV & VL-RB & $1{,}247$ & $29.9$ & $+37.0$\,{\scriptsize$[+32.9,+41.0]$} & $+20.3$\,{\scriptsize$[+17.2,+23.1]$} & $+6.5$\,{\scriptsize$[+4.6,+8.4]$} & $+19.9$\,{\scriptsize$[+16.9,+22.6]$} & $+18.8$\,{\scriptsize$[+16.1,+21.5]$} & $+12.7$\,{\scriptsize$[+10.1,+15.1]$} & $+6.8$\,{\scriptsize$[+5.0,+8.6]$} \\
 & PPJD & $155$ & $56.1$ & \textcolor{gray}{$+10.3$\,{\scriptsize$[0.0,+20.6]$}} & $+7.1$\,{\scriptsize$[+1.3,+13.5]$} & $+3.9$\,{\scriptsize$[+0.6,+7.7]$} & $+7.7$\,{\scriptsize$[+0.6,+15.5]$} & $+13.5$\,{\scriptsize$[+7.1,+20.0]$} & $+9.7$\,{\scriptsize$[+3.9,+15.5]$} & \textcolor{gray}{$+0.6$\,{\scriptsize$[-3.9,+5.2]$}} \\
\addlinespace[1pt]
InternVL3.5 & VL-RB & $1{,}247$ & $62.4$ & $+8.3$\,{\scriptsize$[+5.7,+10.8]$} & $+5.9$\,{\scriptsize$[+4.2,+7.4]$} & $+1.6$\,{\scriptsize$[+0.1,+3.0]$} & \textcolor{gray}{$+1.8$\,{\scriptsize$[-0.3,+3.9]$}} & $+2.0$\,{\scriptsize$[+0.1,+3.9]$} & $+2.6$\,{\scriptsize$[+0.5,+4.6]$} & \textcolor{gray}{$+0.3$\,{\scriptsize$[-1.2,+1.8]$}} \\
 & PPJD & $156$ & $78.8$ & $-25.0$\,{\scriptsize$[-33.3,-17.3]$} & $+5.1$\,{\scriptsize$[+1.3,+9.0]$} & \textcolor{gray}{$+1.9$\,{\scriptsize$[-1.3,+5.1]$}} & $-21.8$\,{\scriptsize$[-29.5,-14.7]$} & $+4.5$\,{\scriptsize$[+1.9,+7.7]$} & $-32.7$\,{\scriptsize$[-40.4,-25.6]$} & \textcolor{gray}{$+0.6$\,{\scriptsize$[-3.8,+5.1]$}} \\
\addlinespace[1pt]
Gemma-3 & VL-RB & $1{,}247$ & $26.1$ & $+36.6$\,{\scriptsize$[+33.2,+39.9]$} & $+26.1$\,{\scriptsize$[+23.5,+28.5]$} & $+2.6$\,{\scriptsize$[+1.2,+4.0]$} & $+7.2$\,{\scriptsize$[+5.5,+9.0]$} & $+4.4$\,{\scriptsize$[+2.9,+5.9]$} & $+8.7$\,{\scriptsize$[+6.9,+10.5]$} & \textcolor{gray}{$+0.6$\,{\scriptsize$[-0.9,+2.0]$}} \\
 & PPJD & $156$ & $37.2$ & $+41.0$\,{\scriptsize$[+32.7,+48.7]$} & $+35.3$\,{\scriptsize$[+27.6,+42.3]$} & $+3.2$\,{\scriptsize$[+0.6,+6.4]$} & $+4.5$\,{\scriptsize$[+1.9,+7.7]$} & $+3.8$\,{\scriptsize$[+1.3,+7.1]$} & $+6.4$\,{\scriptsize$[+2.6,+10.3]$} & \textcolor{gray}{$+1.3$\,{\scriptsize$[-1.3,+3.8]$}} \\
\addlinespace[1pt]
Flex-VL & VL-RB & $1{,}247$ & $41.2$ & -- & $+19.1$\,{\scriptsize$[+16.5,+21.7]$} & \textcolor{gray}{$+0.8$\,{\scriptsize$[-0.2,+1.9]$}} & -- & -- & -- & -- \\
 & PPJD & $156$ & $72.4$ & -- & $+7.1$\,{\scriptsize$[+2.6,+12.2]$} & \textcolor{gray}{$-2.6$\,{\scriptsize$[-5.8,0.0]$}} & -- & -- & -- & -- \\
\addlinespace[1pt]
Qwen3-VL-T & VL-RB & $200$ & $45.5$ & $+17.5$\,{\scriptsize$[+9.0,+26.2]$} & $+12.5$\,{\scriptsize$[+7.0,+18.1]$} & \textcolor{gray}{$+2.5$\,{\scriptsize$[-1.5,+6.5]$}} & -- & -- & -- & -- \\
 & PPJD & $156$ & $63.5$ & $+23.1$\,{\scriptsize$[+15.4,+30.8]$} & $+8.3$\,{\scriptsize$[+3.8,+12.8]$} & $-3.2$\,{\scriptsize$[-6.4,-0.6]$} & -- & -- & -- & -- \\
\bottomrule
\end{tabular}
}

\caption{\textbf{Natural errors.} Pair accuracy on VL-RewardBench (VL-RB) and PPJD: the base judge in percent, every remedy as the paired change in points with the 95\% interval over images (gray: holds zero). The read-out is fitted on \crossexam-train alone and nothing is selected on these sets. Flex-VL and Qwen3-VL-T are read by their total effect; Qwen3-VL-T reads 200 VL-RewardBench pairs. --: not run. The \sustain variants were read on these sets for the four direct-score judges only.}
\label{tab:app-g-natural}
\end{table*}

\begin{figure*}[tb]
  \centering
  \includegraphics[width=\textwidth]{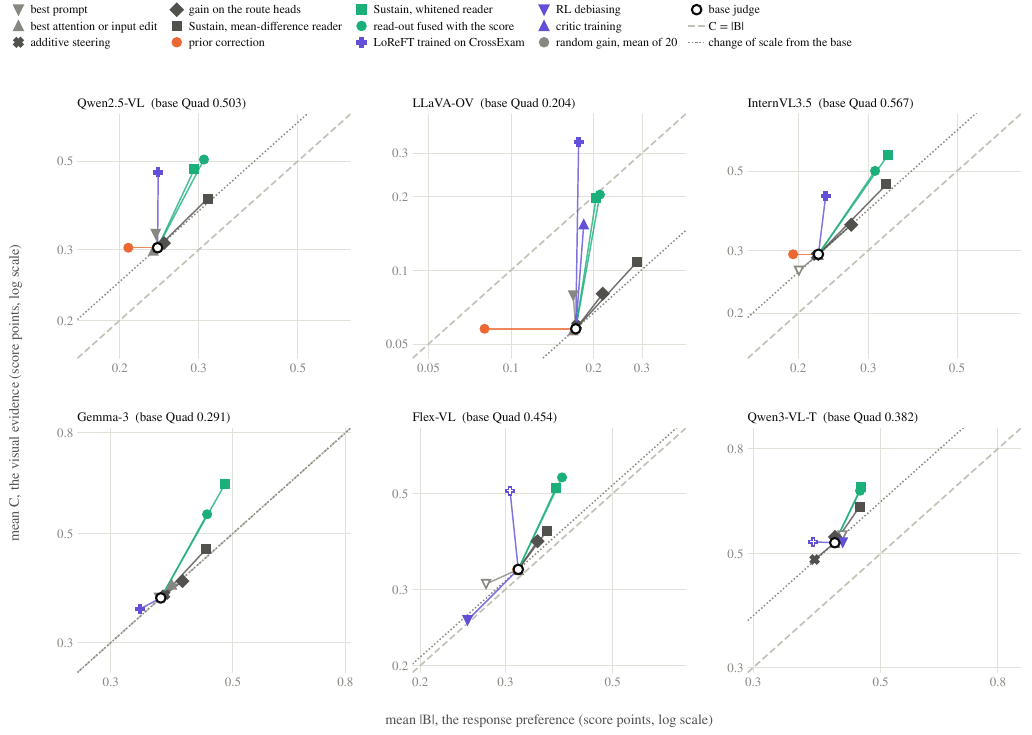}
  \caption{\textbf{Which term each remedy moves, judge by judge.}
  Mean response preference $\absB$ against mean visual evidence $\ev$ of each judge's scores on \crossexam-test, in score points on log axes: the base judge (ring) and every remedy family of \cref{fig:repair} (markers and colors as there; open: frozen outside the drift bound), with the mean of the random gains. Dashed: $\ev=\absB$; dotted: a change of scale from the base. Read-out alone scores on its own scale and is left out.}
  \label{fig:supp-terms}
\end{figure*}

\para{Which term each remedy moves.} \Cref{tab:app-g-terms} applies \cref{eq:decomposition} to every frozen row, and \cref{fig:supp-terms} draws the families judge by judge in score points.
Re-reading the state raises the evidence far more than the preference: $R=\overline{\ev}/\overline{\absB}$ rises by
$+0.18$ to $+0.63$ under read-out fusion and $+0.20$ to $+0.63$ under \sustain with the whitened reader. LoReFT trained
on \crossexam raises it by $+0.52$ to $+1.56$ on Qwen2.5-VL, LLaVA-OV, InternVL3.5 and Flex-VL, and by $+0.04$ and
$+0.12$ on Gemma-3 and Qwen3-VL-T, where its gain comes mostly from failures with $\absB\le\ev$ (it repairs 0.006 and
0.095 of the failures with $\absB>\ev$). \sustain with the mean-difference reader raises $\ev$ by 0.050 to 0.166 and
$\absB$ by 0.043 to 0.115 score points, a change of scale. Additive steering, the random gain and the best attention or
input edit leave both terms within 0.024 of the base, except additive steering on Qwen3-VL-T ($\ev$ $-0.038$, $\absB$
$-0.032$), whose 12.0-point gain comes almost entirely from failures with $\absB\le\ev$. Prior correction leaves $\ev$
exactly unchanged and lowers $\absB$ by 0.031 to 0.092. Of the failures in which the preference outweighs the evidence (0.54 to
0.79 of the failures of the six judges), read-out fusion repairs 0.068 to 0.305 and the mean-difference reader 0.004 to
0.032. Both expectations fixed before this analysis hold on all six judges: the read-out raises $\ev/\absB$, and
fusion repairs more of the failures with $\absB>\ev$ than \sustain with the mean-difference reader
(\cref{tab:app-c-outcomes}).

\begin{table*}[t]
\centering\footnotesize
\setlength{\tabcolsep}{4pt}
\resizebox{\ifdim\width>\textwidth\textwidth\else\width\fi}{!}{%
\begin{tabular}{@{}lcccccc@{}}
\toprule
Remedy & Qwen2.5-VL & LLaVA-OV & InternVL3.5 & Gemma-3 & Flex-VL & Qwen3-VL-T \\
\midrule
\multicolumn{7}{@{}l}{\emph{(a) Change in $R=\overline{\ev}/\overline{\absB}$ from the base judge}} \\
base $R$ & $1.25$ & $0.34$ & $1.30$ & $1.00$ & $1.05$ & $1.26$ \\
read-out fusion & $+0.39$\,{\scriptsize$[+0.36,+0.41]$} & $+0.63$\,{\scriptsize$[+0.59,+0.67]$} & $+0.31$\,{\scriptsize$[+0.28,+0.33]$} & $+0.22$\,{\scriptsize$[+0.20,+0.24]$} & $+0.34$\,{\scriptsize$[+0.31,+0.37]$} & $+0.18$\,{\scriptsize$[+0.16,+0.19]$} \\
read-out alone & $+0.92$\,{\scriptsize$[+0.83,+1.00]$} & $+1.24$\,{\scriptsize$[+1.16,+1.32]$} & $+0.78$\,{\scriptsize$[+0.71,+0.85]$} & $+0.86$\,{\scriptsize$[+0.78,+0.95]$} & $+1.08$\,{\scriptsize$[+0.99,+1.19]$} & $+0.89$\,{\scriptsize$[+0.77,+1.01]$} \\
\sustain (whitened reader) & $+0.38$\,{\scriptsize$[+0.35,+0.41]$} & $+0.63$\,{\scriptsize$[+0.59,+0.67]$} & $+0.35$\,{\scriptsize$[+0.32,+0.39]$} & $+0.30$\,{\scriptsize$[+0.26,+0.35]$} & $+0.30$\,{\scriptsize$[+0.27,+0.34]$} & $+0.20$\,{\scriptsize$[+0.17,+0.23]$} \\
LoReFT on \crossexam-train & $+0.67$\,{\scriptsize$[+0.63,+0.73]$} & $+1.56$\,{\scriptsize$[+1.47,+1.65]$} & $+0.52$\,{\scriptsize$[+0.47,+0.56]$} & $+0.04$\,{\scriptsize$[+0.02,+0.05]$} & $+0.61$\,{\scriptsize$[+0.55,+0.67]$} & $+0.12$\,{\scriptsize$[+0.10,+0.14]$} \\
prior correction & $+0.20$\,{\scriptsize$[+0.19,+0.22]$} & $+0.39$\,{\scriptsize$[+0.36,+0.42]$} & $+0.20$\,{\scriptsize$[+0.18,+0.23]$} & \textcolor{gray}{$0.00$\,{\scriptsize$[0.00,0.00]$}} & $+0.01$\,{\scriptsize$[+0.00,+0.01]$} & -- \\
\sustain (mean-difference reader) & $+0.03$\,{\scriptsize$[+0.02,+0.04]$} & $+0.04$\,{\scriptsize$[+0.03,+0.05]$} & $+0.08$\,{\scriptsize$[+0.06,+0.10]$} & $+0.04$\,{\scriptsize$[+0.02,+0.06]$} & $+0.07$\,{\scriptsize$[+0.06,+0.09]$} & $+0.08$\,{\scriptsize$[+0.06,+0.10]$} \\
route-head gain & $-0.01$\,{\scriptsize$[-0.01,-0.00]$} & $+0.04$\,{\scriptsize$[+0.03,+0.04]$} & \textcolor{gray}{$+0.00$\,{\scriptsize$[-0.02,+0.02]$}} & \textcolor{gray}{$-0.01$\,{\scriptsize$[-0.04,+0.02]$}} & $+0.06$\,{\scriptsize$[+0.05,+0.08]$} & $+0.03$\,{\scriptsize$[+0.01,+0.05]$} \\
best attention or input edit & \textcolor{gray}{$+0.01$\,{\scriptsize$[-0.00,+0.01]$}} & \textcolor{gray}{$+0.00$\,{\scriptsize$[-0.00,+0.01]$}} & $-0.00$\,{\scriptsize$[-0.01,-0.00]$} & $+0.02$\,{\scriptsize$[+0.00,+0.03]$} & \textcolor{gray}{$-0.00$\,{\scriptsize$[-0.01,+0.00]$}} & \textcolor{gray}{$+0.00$\,{\scriptsize$[-0.00,+0.00]$}} \\
additive steering & \textcolor{gray}{$+0.00$\,{\scriptsize$[-0.00,+0.00]$}} & $+0.01$\,{\scriptsize$[+0.01,+0.01]$} & $+0.00$\,{\scriptsize$[+0.00,+0.01]$} & \textcolor{gray}{$-0.00$\,{\scriptsize$[-0.01,+0.01]$}} & \textcolor{gray}{$-0.00$\,{\scriptsize$[-0.01,+0.00]$}} & \textcolor{gray}{$+0.01$\,{\scriptsize$[-0.00,+0.02]$}} \\
random gain (20) & $-0.00$\,{\scriptsize$[-0.00,-0.00]$} & $-0.00$\,{\scriptsize$[-0.00,-0.00]$} & \textcolor{gray}{$+0.00$\,{\scriptsize$[-0.00,+0.00]$}} & $+0.00$\,{\scriptsize$[+0.00,+0.00]$} & \textcolor{gray}{$+0.00$\,{\scriptsize$[-0.00,+0.00]$}} & \textcolor{gray}{$+0.00$\,{\scriptsize$[-0.00,+0.00]$}} \\
\midrule
\multicolumn{7}{@{}l}{\emph{(b) Share of the base judge's failures with $\absB>\ev$ that the remedy repairs}} \\
failures with $\absB>\ev$ & $0.784$ & $0.785$ & $0.791$ & $0.610$ & $0.768$ & $0.540$ \\
read-out fusion & $0.118$ & $0.305$ & $0.068$ & $0.131$ & $0.132$ & $0.180$ \\
read-out alone & $0.319$ & $0.491$ & $0.217$ & $0.276$ & $0.331$ & $0.399$ \\
\sustain (whitened reader) & $0.126$ & $0.296$ & $0.102$ & $0.085$ & $0.087$ & $0.094$ \\
LoReFT on \crossexam-train & $0.144$ & $0.433$ & $0.098$ & $0.006$ & $0.118$ & $0.095$ \\
prior correction & $0.060$ & $0.106$ & $0.088$ & $0.000$ & $0.002$ & -- \\
\sustain (mean-difference reader) & $0.024$ & $0.032$ & $0.027$ & $0.012$ & $0.004$ & $0.032$ \\
route-head gain & $0.004$ & $0.014$ & $0.053$ & $0.011$ & $0.020$ & $0.050$ \\
best attention or input edit & $0.019$ & $0.004$ & $0.000$ & $0.004$ & $0.008$ & $0.000$ \\
additive steering & $0.000$ & $0.001$ & $0.001$ & $0.001$ & $0.000$ & $0.030$ \\
random gain (20) & $0.000$ & $0.000$ & $0.000$ & $0.000$ & $0.000$ & $0.001$ \\
\bottomrule
\end{tabular}
}

\caption{\textbf{Which term each remedy moves} (\crossexam-test, paired with the base judge). (a) The ratio of the mean visual evidence to the mean response preference, with 95\% intervals over source groups; a change of scale leaves it unchanged. Read-out alone scores on its own scale, so only its ratio compares with the other rows. (b) First row: the share of the base judge's failures in which the preference outweighs the evidence; below: the share of those failures each remedy repairs. The best attention or input edit is chosen per judge on dev.}
\label{tab:app-g-terms}
\end{table*}

\subsection{The reader decides}\label{sec:app-reader}

\begin{figure}[tb]
  \centering
  \includegraphics[width=0.55\textwidth]{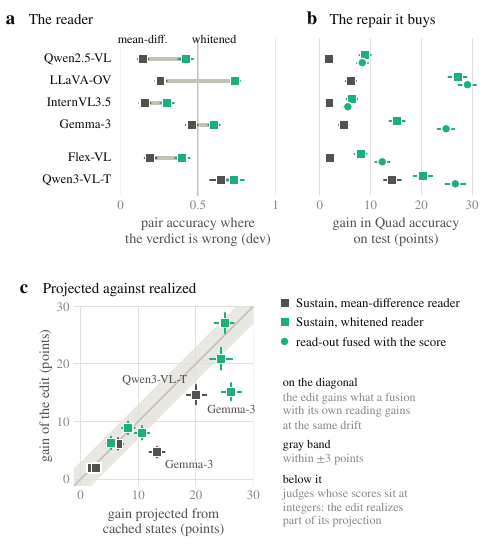}
  \caption{\textbf{The reader decides what an edit can repair} (the complete figure; \cref{fig:reader} of the paper shows panels a and c).
  (a)~Accuracy of two readers of the same state on the pairs the verdict gets wrong (dev).
  (b)~Gain on test of \sustain with either reader and of the output fusion.
  (c)~Gain of an edit against its projection from cached states (test); the two judges off the diagonal have saturated scores.}
  \label{fig:supp-reader}
\end{figure}

Can the read-out be written back inside the judge? \Cref{prop:edits} (\cref{sec:app-prop}) says which edits can help.
We define \emph{\sustain} as the bridge of \cref{prop:edits} (item 3) applied at the verdict position, with $\hat w$ the
normalized mean gradient of the score and with $\mu$, $\hat w$ and the reader $v$ estimated on train
(\cref{sec:app-m-edits}). The bridge moves the judge's read-out toward its reader, so what it can add is what the reader
separates and the verdict does not (\cref{fig:supp-reader}).

\para{Consequences.}
Under (i) the bridge gives $s(E(h))=s(h)+\beta\lVert w\rVert\,(v^\top h-v^\top\mu)$: it is exactly the read-out fusion $s+\lambda(r-o)$ with its own reading $r=v^\top h$, $\lambda=\beta\lVert w\rVert$ and $o=v^\top\mu$.
So where the score is locally linear, an edit at $\vpos$ gives what that fusion gives at the same drift, and its gain can be computed from cached states without running it.
A shift cannot change discriminability, and a bridge tends to the discriminability of its reader: the mean-difference reader $u\propto\delta$ has $d'(u)=\lVert\delta\rVert^2/\sqrt{\delta^\top\Sigma\delta}$, which reaches $d^\star$ only if $\Sigma\delta\propto\delta$, while the whitened reader, estimated as $(\Sigma+\rho I)^{-1}\delta$, targets $d^\star$.
For Gaussian classes the AUROC of a read-out $a$ is $\Phi(d'(a)/\sqrt2)$, so the statements hold for the AUROC too.
Input-dependent additive edits, such as gated ones, lie outside item 1, and the score, an expectation over the score tokens, is bounded in $[1,S]$: where it sits at an integer, (i) fails.

\para{The reader diagnostic} (\cref{tab:app-f-readers}, \cref{fig:supp-reader}a).
Fitted on \crossexam-train and read on dev at the verdict position, the first reader of \sustain, the mean difference $u\propto\delta$ (the direction of contrastive activation addition~\cite{rimsky2024caa} and of mass-mean probing~\cite{marks2024geometry}), has a Spearman correlation of 0.86--0.97 with the judge's score: it mostly repeats the verdict.
Its AUROC is 0.63--0.82, against 0.80--0.88 for the whitened direction of the same state, and on the pairs the verdict gets wrong it is right on 0.14--0.26 of them in the four judges whose scores do not saturate, where a whitened reader, the regularized Fisher direction $(\Sigma+\rho I)^{-1}\delta$ or a logistic probe of the same state, is right on 0.30--0.74.
A logistic probe of the same state adds nothing over the whitened direction (within about 0.01 AUROC).
A bridge with $u$ thus adds nearly the score back into the score, close to a gain along $w$ that rescales evidence and preference together (\cref{fig:repair}).
Below, \sustain with the whitened reader uses the whitened direction or a logistic probe of the same state, whichever was selected on dev.
With the reader alone changed, \sustain gains 6.3--27.1 points instead of 1.7--14.2 on all six judges (\cref{fig:supp-reader}b), within $-1.9$ to $+0.8$ of the fusion on three and 4.3 to 9.7 below it on the others (\cref{sec:app-remedies}).

\begin{table}[t]
\centering
\footnotesize
\setlength{\tabcolsep}{2.5pt}
\begin{tabular}{@{}lclll@{}}
\toprule
 & & & \multicolumn{2}{c}{Pair accuracy, verdict-wrong pairs} \\
\cmidrule(l){4-5}
Judge & $\rho(u,s)$ & AUROC & Mean-difference $u$ & Whitened \\
\midrule
Qwen2.5-VL  & 0.97 & 0.72 / 0.83 & 0.14 {\scriptsize[0.11, 0.18]} & 0.42 {\scriptsize[0.37, 0.47]} \\
Flex-VL     & 0.96 & 0.71 / 0.80 & 0.19 {\scriptsize[0.16, 0.23]} & 0.40 {\scriptsize[0.35, 0.45]} \\
Qwen3-VL-T  & 0.96 & 0.82 / 0.88 & 0.65 {\scriptsize[0.58, 0.71]} & 0.73 {\scriptsize[0.67, 0.80]} \\
LLaVA-OV    & 0.89 & 0.63 / 0.80 & 0.26 {\scriptsize[0.22, 0.30]} & 0.74 {\scriptsize[0.71, 0.77]} \\
InternVL3.5 & 0.90 & 0.77 / 0.83 & 0.16 {\scriptsize[0.12, 0.19]} & 0.30 {\scriptsize[0.26, 0.34]} \\
Gemma-3     & 0.86 & 0.72 / 0.81 & 0.46 {\scriptsize[0.42, 0.50]} & 0.60 {\scriptsize[0.57, 0.64]} \\
\bottomrule
\end{tabular}
\caption{\textbf{The reader decides.} Two readers of the state at the verdict position: $u$, the mean-difference reader of \sustain, and the whitened reader $(\Sigma+\rho I)^{-1}\delta$ ($\rho$ by cross-validation inside train).
$\rho(u,s)$: Spearman correlation of the $u$-reading with the judge's score.
AUROC: $u$ / whitened (half-widths about 0.015, 0.025 for Qwen3-VL-T; every whitened interval lies above the $u$ interval).
Last two columns: pair accuracy on the pairs the verdict gets wrong. Dev, 853 quadruples (Flex-VL 852; Qwen3-VL-T 308).}
\label{tab:app-f-readers}
\end{table}

\begin{figure*}[tb]
  \centering
  \includegraphics[width=\textwidth]{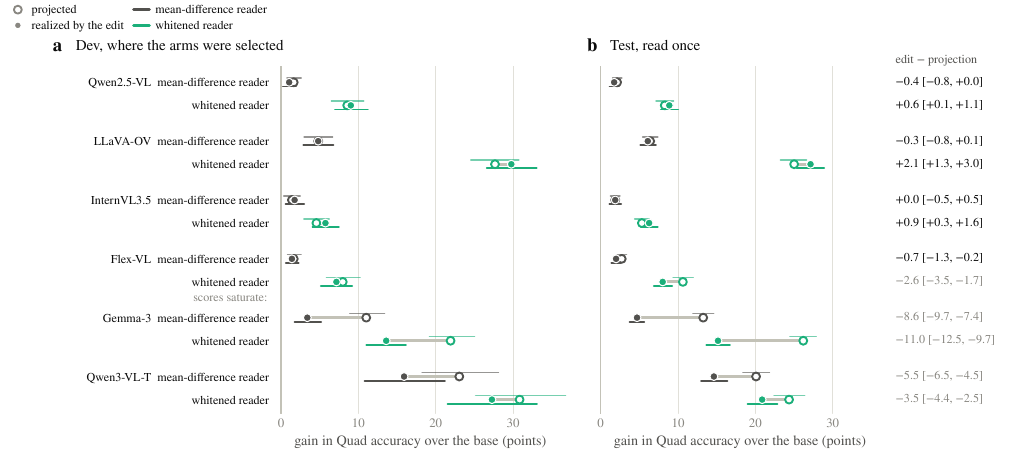}
  \caption{\textbf{The gain of an edit is the gain of a fusion with its own reading, where the score is not saturated.}
  For each frozen arm of \sustain, the gain over the base judge projected from cached states (open) and realized by the edit (filled), with 95\% intervals over source groups, on dev (a) and test (b). Right: edit minus projection on test, black where its interval lies inside $[-3,+3]$ points, the rule fixed before the run (\cref{tab:app-f-projection}).}
  \label{fig:supp-projection}
\end{figure*}

\para{Projected against realized gain} (\cref{tab:app-f-projection}).
The analysis also predicts the size of the gain.
For each frozen edit the projection is the base score plus $\lambda r$, with $r$ the edit's own reading of the cached state and $\lambda$ solved so that the projection's drift equals the drift the edit realizes on the same quadruples.
No quantity is fitted to an outcome (the reading comes from the frozen edit, the weight from the drift alone), although the projections were computed after the realized gains were known.
By a rule fixed before the run, the projection predicts the edit when the interval of their difference lies inside $[-0.03,+0.03]$.
On the four judges whose scores do not saturate (Qwen2.5-VL, LLaVA-OV, InternVL3.5, Flex-VL) the realized gain lies within $-2.6$ to $+2.1$ points of the projection on test ($-0.026$ to $+0.021$ \quadacc), for the weak reader and the strong one alike (\cref{fig:supp-reader}c; dev and test in \cref{fig:supp-projection}), and within $-0.028$ to $+0.015$ with $\lambda$ fixed on dev; on Gemma-3 and Qwen3-VL-T the edit realizes 35--86\% of it (see Saturation below).
The rule holds everywhere there except for the whitened reader on LLaVA-OV on dev, which the projection with the offset of read-out fusion predicts, and the whitened reader on Flex-VL on test, which gains $0.026$ $[0.017,0.035]$ less than its projection after matching it on dev ($-0.008$ $[-0.025,+0.008]$).
The edit never gains more than 0.021 above its projection: its reading, not a nonlinear effect of the intervention, carries the gain.
Where the read-out is applied therefore matters little, and the reader decides.
The whitened arms of the two rationale-first judges were projected after the others, with the expectation, written before their run, that the projection predicts the arm on Flex-VL and that the arm gains less than its projection on the saturated Qwen3-VL-T; the second holds, the first on dev only (\cref{fig:supp-projection}).

\begin{table*}[t]
\centering
\footnotesize
\setlength{\tabcolsep}{3pt}
\begin{tabular}{@{}llllllll@{}}
\toprule
Judge & Reader & Split & Edit $-$ base & Drift & Projected $-$ base & Edit $-$ projected & Test, weight from dev \\
\midrule
Qwen2.5-VL  & mean diff. & dev & $+0.011$ {\scriptsize$[+0.002, +0.019]$} & 0.249 & $+0.016$ {\scriptsize$[+0.008, +0.026]$} & $-0.006$ {\scriptsize$[-0.014, +0.002]$} & -- \\
            & & test & $+0.017$ {\scriptsize$[+0.011, +0.024]$} & 0.268 & $+0.021$ {\scriptsize$[+0.015, +0.027]$} & $-0.004$ {\scriptsize$[-0.008, +0.000]$} & $-0.004$ {\scriptsize$[-0.008, -0.000]$} \\
            & whitened & dev & $+0.090$ {\scriptsize$[+0.070, +0.112]$} & 0.209 & $+0.086$ {\scriptsize$[+0.065, +0.107]$} & $+0.005$ {\scriptsize$[-0.006, +0.017]$} & -- \\
            & & test & $+0.089$ {\scriptsize$[+0.078, +0.100]$} & 0.191 & $+0.083$ {\scriptsize$[+0.072, +0.094]$} & $+0.006$ {\scriptsize$[+0.001, +0.011]$} & $+0.003$ {\scriptsize$[-0.002, +0.009]$} \\
\addlinespace
LLaVA-OV    & mean diff. & dev & $+0.048$ {\scriptsize$[+0.029, +0.068]$} & 0.229 & $+0.048$ {\scriptsize$[+0.030, +0.067]$} & $+0.000$ {\scriptsize$[-0.008, +0.008]$} & -- \\
            & & test & $+0.061$ {\scriptsize$[+0.051, +0.071]$} & 0.210 & $+0.064$ {\scriptsize$[+0.054, +0.074]$} & $-0.003$ {\scriptsize$[-0.008, +0.001]$} & $-0.003$ {\scriptsize$[-0.008, +0.001]$} \\
            & whitened & dev & $+0.298$ {\scriptsize$[+0.266, +0.330]$} & 0.217 & $+0.277$ {\scriptsize$[+0.245, +0.308]$} & $+0.021$ {\scriptsize$[+0.007, +0.036]$} & -- \\
            & & test & $+0.271$ {\scriptsize$[+0.253, +0.289]$} & 0.194 & $+0.250$ {\scriptsize$[+0.232, +0.266]$} & $+0.021$ {\scriptsize$[+0.013, +0.030]$} & $+0.015$ {\scriptsize$[+0.008, +0.023]$} \\
\addlinespace
InternVL3.5 & mean diff. & dev & $+0.018$ {\scriptsize$[+0.006, +0.030]$} & 0.228 & $+0.014$ {\scriptsize$[+0.003, +0.025]$} & $+0.004$ {\scriptsize$[-0.004, +0.011]$} & -- \\
            & & test & $+0.019$ {\scriptsize$[+0.011, +0.026]$} & 0.195 & $+0.019$ {\scriptsize$[+0.013, +0.025]$} & $+0.000$ {\scriptsize$[-0.005, +0.005]$} & $-0.002$ {\scriptsize$[-0.007, +0.003]$} \\
            & whitened & dev & $+0.057$ {\scriptsize$[+0.041, +0.075]$} & 0.224 & $+0.046$ {\scriptsize$[+0.030, +0.062]$} & $+0.012$ {\scriptsize$[+0.001, +0.023]$} & -- \\
            & & test & $+0.063$ {\scriptsize$[+0.052, +0.074]$} & 0.205 & $+0.053$ {\scriptsize$[+0.044, +0.063]$} & $+0.009$ {\scriptsize$[+0.003, +0.016]$} & $+0.005$ {\scriptsize$[-0.002, +0.011]$} \\
\addlinespace
Flex-VL     & mean diff. & dev & $+0.014$ {\scriptsize$[+0.006, +0.023]$} & 0.152 & $+0.016$ {\scriptsize$[+0.008, +0.026]$} & $-0.002$ {\scriptsize$[-0.011, +0.005]$} & -- \\
            & & test & $+0.020$ {\scriptsize$[+0.014, +0.026]$} & 0.148 & $+0.027$ {\scriptsize$[+0.021, +0.033]$} & $-0.007$ {\scriptsize$[-0.013, -0.002]$} & $-0.008$ {\scriptsize$[-0.013, -0.003]$} \\
            & whitened & dev & $+0.072$ {\scriptsize$[+0.052, +0.092]$} & 0.201 & $+0.080$ {\scriptsize$[+0.059, +0.102]$} & $-0.008$ {\scriptsize$[-0.025, +0.008]$} & -- \\
            & & test & $+0.080$ {\scriptsize$[+0.069, +0.092]$} & 0.197 & $+0.106$ {\scriptsize$[+0.094, +0.120]$} & $-0.026$ {\scriptsize$[-0.035, -0.017]$} & $-0.028$ {\scriptsize$[-0.037, -0.019]$} \\
\midrule
Gemma-3     & mean diff. & dev & $+0.034$ {\scriptsize$[+0.018, +0.052]$} & 0.170 & $+0.110$ {\scriptsize$[+0.089, +0.134]$} & $-0.076$ {\scriptsize$[-0.099, -0.057]$} & -- \\
            & & test & $+0.047$ {\scriptsize$[+0.037, +0.056]$} & 0.151 & $+0.133$ {\scriptsize$[+0.119, +0.146]$} & $-0.086$ {\scriptsize$[-0.097, -0.074]$} & $-0.084$ {\scriptsize$[-0.096, -0.073]$} \\
            & whitened & dev & $+0.136$ {\scriptsize$[+0.110, +0.161]$} & 0.239 & $+0.219$ {\scriptsize$[+0.192, +0.250]$} & $-0.083$ {\scriptsize$[-0.109, -0.058]$} & -- \\
            & & test & $+0.152$ {\scriptsize$[+0.137, +0.167]$} & 0.244 & $+0.262$ {\scriptsize$[+0.245, +0.279]$} & $-0.110$ {\scriptsize$[-0.125, -0.097]$} & $-0.107$ {\scriptsize$[-0.122, -0.094]$} \\
\addlinespace
Qwen3-VL-T  & mean diff. & dev & $+0.159$ {\scriptsize$[+0.108, +0.212]$} & 0.123 & $+0.231$ {\scriptsize$[+0.182, +0.281]$} & $-0.071$ {\scriptsize$[-0.104, -0.040]$} & -- \\
            & & test & $+0.146$ {\scriptsize$[+0.130, +0.164]$} & 0.116 & $+0.201$ {\scriptsize$[+0.184, +0.218]$} & $-0.055$ {\scriptsize$[-0.065, -0.045]$} & $-0.061$ {\scriptsize$[-0.071, -0.051]$} \\
            & whitened & dev & $+0.273$ {\scriptsize$[+0.215, +0.331]$} & 0.208 & $+0.308$ {\scriptsize$[+0.252, +0.368]$} & $-0.036$ {\scriptsize$[-0.059, -0.016]$} & -- \\
            & & test & $+0.209$ {\scriptsize$[+0.190, +0.229]$} & 0.186 & $+0.244$ {\scriptsize$[+0.224, +0.264]$} & $-0.035$ {\scriptsize$[-0.044, -0.025]$} & $-0.036$ {\scriptsize$[-0.046, -0.027]$} \\
\bottomrule
\end{tabular}
\caption{\textbf{An edit at the verdict position gives what the output fusion with its own reading gives at the same drift.}
\quadacc minus base on \crossexam for \sustain with either reader, on all six judges (the whitened reader of Flex-VL and Qwen3-VL-T was selected and projected after the others, by the same rules).
Projected: the base score plus $\lambda\,r$, with $r$ the edit's own reading and $\lambda$ solved so that the drift equals the drift the edit realizes on the same quadruples.
Last column: on test, edit minus the projection with $\lambda$ fixed on dev.
Above the middle rule the score is not saturated; below it the judge's expected scores sit at integers.
Quadruples: dev 853 (Flex-VL 852, Qwen3-VL-T 308), test 2,875 (Flex-VL 2,870, Qwen3-VL-T 2,788). Brackets: 95\% intervals over source groups.}
\label{tab:app-f-projection}
\end{table*}

\para{Saturation.}
On Gemma-3 and Qwen3-VL-T the expected scores sit at integers (terciles of the base score $[1,3]$, $[3,4.85]$, $[4.86,5]$ and $[1,2]$, $[2,2]$, $[2,5]$), so a shift of the state moves few scores, by a step.
Regressed on its own reading, the edit's effect has $R^2$ 0.27 and 0.31 there, against 0.64--0.96 on the other four judges, where it flattens only in the extreme terciles.
These edits realize 31--35\% (mean-difference reader) and 58--62\% (whitened) of their projection on Gemma-3, and 69--73\% and 86--89\% on Qwen3-VL-T.
The output fusion has no such limit, which is why it leads on Gemma-3, 0.10 above the whitened-reader edits on test.

\para{What came after the first test read.}
The whitened reader, the gain on the route heads and the projection came after the first test read of the mean-difference variant, which met the criteria fixed for it only in part (\cref{tab:app-g-criteria}): these edits and the nine later cells of \cref{fig:repair}a were selected on dev alone and read on test once (\cref{sec:app-protocol}).

\subsection{What RL debiasing changes}\label{sec:app-rl}

Under the pointwise prompt, RL debiasing changes the verdict and leaves the consistency signal and the verdict's
coupling to it as they were (\cref{tab:app-h-rl}). The two released RL-debiased judges are compared with their parents
(Flex-VL $\to$ PJ-Flex, Qwen3-VL-T $\to$ PJ-Qwen3~\cite{park2026perceptionjudge}), all read under one pointwise prompt,
with every rule fixed before its run.

\begin{table}[t]
\centering\footnotesize
\setlength{\tabcolsep}{3pt}
\resizebox{\ifdim\width>\columnwidth\columnwidth\else\width\fi}{!}{%
\begin{tabular}{@{}lcc@{}}
\toprule
Trained judge minus its parent & Flex-VL $\to$ PJ-Flex & Qwen3-VL-T $\to$ PJ-Qwen3 \\
\midrule
\multicolumn{3}{@{}l}{\emph{The consistency signal}} \\
See (share seen, per kind) & unchanged & unchanged \\
Compare probe, AUROC & $+0.000$\,{\scriptsize$[-0.000,+0.001]$} & $+0.000$\,{\scriptsize$[-0.000,+0.001]$} \\
Rule probe (last prompt token), AUROC & $-0.002$\,{\scriptsize$[-0.003,-0.000]$} & $+0.008$\,{\scriptsize$[+0.007,+0.010]$} \\
parent's Rule probe on the child, AUROC & $+0.000$ & $-0.008$ \\
Compare subspace preserved (layers) & 29 of 29 & 34 of 37 \\
coupling $\eta\delta$ (score points) & $-0.004$\,{\scriptsize$[-0.010,+0.002]$} & $-0.003$\,{\scriptsize$[-0.024,+0.018]$} \\
\midrule
\multicolumn{3}{@{}l}{\emph{The verdict on \crossexam-test}} \\
\quadacc (pt) & $-1.8$\,{\scriptsize$[-3.2,-0.5]$} & $-2.1$\,{\scriptsize$[-3.8,-0.4]$} \\
read-out minus verdict, \quadacc (pt) & $+1.7$\,{\scriptsize$[+0.2,+3.3]$} & $+3.7$\,{\scriptsize$[+1.9,+5.5]$} \\
input-level CVR & $-0.039$\,{\scriptsize$[-0.042,-0.037]$} & $+0.002$\,{\scriptsize$[-0.005,+0.009]$} \\
mean $\ev$ (score points) & $-0.079$\,{\scriptsize$[-0.085,-0.073]$} & $+0.000$\,{\scriptsize$[-0.014,+0.015]$} \\
mean $\absB$ (score points) & $-0.068$\,{\scriptsize$[-0.074,-0.062]$} & $+0.013$\,{\scriptsize$[+0.001,+0.026]$} \\
$R=\overline{\ev}/\overline{\absB}$ & $-0.030$\,{\scriptsize$[-0.056,-0.004]$} & $-0.038$\,{\scriptsize$[-0.097,+0.019]$} \\
\midrule
\multicolumn{3}{@{}l}{\emph{The advantage on PPJD (pair accuracy, pt)}} \\
trained judge minus parent & $+9.0$\,{\scriptsize$[+2.6,+15.5]$} & $0.0$\,{\scriptsize$[-6.5,+6.5]$} \\
decoder transplanted alone & $+9.0$\,{\scriptsize$[+2.6,+15.5]$} & -- \\
with $u$ ablated / with $U$ ($k{=}10$) ablated & $+7.1$ / $+8.4$ & -- \\
\midrule
weight matrices beyond the sign-flip null & 0.61 & 0.99 \\
\bottomrule
\end{tabular}
}
\caption{\textbf{What RL debiasing changes, under the pointwise prompt.} Trained judge minus the judge it was trained
from, with 95\% intervals over source groups. The coupling $\eta\delta$ is the change of the verdict when the state
at the last prompt token is moved by one class separation along the consistency direction $u$ (rationale
regenerated). Ablations of $u$ and $U$: intervals $[+0.6,+13.5]$ and $[+2.6,+14.8]$.}
\label{tab:app-h-rl}
\end{table}

\para{The signal is unchanged.} See does not move, Compare probes keep their AUROC within 0.001, the consistency
subspace at Compare is preserved, and a parent's probe reads its child as well as the child's own (within 0.008). The
coupling $\eta\delta$ of the verdict to the consistency coordinate at the last prompt token is within $\pm0.01$ score
points on all four checkpoints, before and after training. The direction of \sustain carries across the RL step (cosine
of $u$ 0.997): the parent's frozen edit gives the child $+2.9$ points against $+3.2$ from its own.

\para{The verdict gets worse.} \quadacc on \crossexam-test falls by 1.8 and 2.1 points and the gap between read-out and
verdict widens. The Flex step compresses the scores, lowering $\ev$ and $\absB$ together, and lowers the verdict's
reliance on the image in every category; the Qwen3 step leaves $\ev$ where it was. Critic training, by contrast, raises
$\ev$ of LLaVA-OV from 0.058 to 0.154 and \quadacc by 21.2 points: a trained judge can read the evidence more; under the pointwise prompt the two
RL-debiased judges do not.

\para{The one advantage} of an RL-debiased judge under the pointwise prompt is PJ-Flex on PPJD ($+9.0$ points of pair
accuracy); PJ-Qwen3 has none on any set. The decoder alone carries it (the child's decoder on the parent's vision tower
recovers all of it), and it survives the ablation of $u$ and of the consistency subspace $U$ at the last prompt token.

\para{Where the weights change.} The relative norm of the weight change is nearly flat over depth and module kind, and
within the MLPs it is lowest at layers 24--27, the ones that write the verdict (rank correlation with the trace of
\cref{sec:route} $-0.71$ for the RL step, $-0.82$ for the supervised step before it). The Flex step is close to the
rounding of the stored weights (0.61 of its matrices beat a sign-flip null). The text-only supervised step before
RL~\cite{ko2025flexjudge} is the one that moved the Rule site (probe AUROC $+0.025$, rotated subspace, no transfer).

\para{Under the Perception-Judges' own prompt.} The pointwise rubric is not the prompt the RL step trained on. With the
release's prompt (three responses scored 1--10 with distinct scores, the think prefix that its training code adds, and its
sampling; the third response is drawn from another quadruple of the same category), the children gain 6.8 $[5.1,8.6]$
(Flex lineage, 2{,}875 quadruples) and 7.0 $[2.3,12.1]$ points (Qwen3 lineage, 300 quadruples within the budget) over their
parents (\cref{tab:app-r-native}). The gain is mostly in committing, not in ordering: the Flex parent gives the true and the
false response the same score on 10.5\% of pairs and the child on 1.8\%, and among each judge's own decided pairs the
accuracy is the same (0.725 and 0.727); the Qwen3 parent is cut off at 4{,}096 tokens on 11.2\% of inputs and the child
on 2.5\%. On the pairs both judges decide, the children lead by 1.2 $[0.2,2.2]$ and 0.6 $[-1.9,3.0]$ points. The audit's
conclusion, that the step leaves the evidence and the reading of it in place, holds; what it adds is a habit of deciding.

\begin{table*}[t]
\centering\footnotesize
\setlength{\tabcolsep}{5pt}
\begin{tabular}{@{}lccccccc@{}}
\toprule
 & & \multicolumn{3}{c}{Native protocol, \quadacc} & Pointwise & True = false & Cut off \\
\cmidrule(lr){3-5}
RL step & Quadruples & parent & child & child $-$ parent & child $-$ parent & parent / child & parent / child \\
\midrule
Flex-VL $\to$ PJ-Flex & 2875 & 0.314 & 0.383 & +6.8 [+5.1, +8.6] & -1.8 & 10.5 / 1.8 & 0.0 / 0.0 \\
Qwen3-VL-T $\to$ PJ-Qwen3 & 300 & 0.617 & 0.687 & +7.0 [+2.3, +12.1] & -2.7 & 0.0 / 0.0 & 11.2 / 2.5 \\
\bottomrule
\end{tabular}
\caption{\textbf{The Perception-Judges under their own training prompt} (\crossexam-test; three responses scored 1--10, the third from another quadruple of the same category; sampling as in their training). Changes in points with 95\% intervals; pointwise: the paper's protocol with the $3\sigma$ rule. True = false: share of pairs where the true and the false response get the same score; cut off: share of inputs that reach the cap of 4{,}096 tokens. The Qwen3 step is read on 300 quadruples.}
\label{tab:app-r-native}
\end{table*}

\para{Limits.} Both judges were trained with a ranking prompt over three responses with distinct scores from 1 to 10;
the audit holds under the pointwise prompt, where the Qwen3 step shows no advantage to explain (not testable) and the
Flex step is testable on PPJD only. The coupling is read at the last prompt token, not at $\vpos_1$, on subsets (150 and
48 quadruples, 150 and 100 perturbed pairs, 155 PPJD pairs).

\subsection{\recusal: knowing when not to rule}\label{sec:app-recusal}

\begin{figure}[tb]
  \centering
  \includegraphics[width=0.55\textwidth]{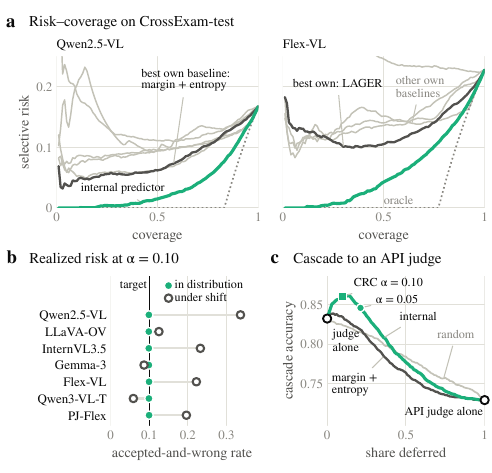}
  \caption{\textbf{Knowing when not to rule} (the complete figure; \cref{fig:recusal} of the paper shows panel a for one judge, and panel b).
  (a)~Selective risk against coverage on \crossexam-test: the internal predictor against the judge's best output-level confidence.
  (b)~Rate of accepted-and-wrong verdicts under conformal risk control at $\alpha=0.10$, in distribution and under shift.
  (c)~Accuracy of the cascade that defers the least confident pairs of Qwen2.5-VL to an API judge.}
  \label{fig:supp-recusal}
\end{figure}

No read-out repairs every verdict, but the signal that repairs a judge also tells when its verdict should not be trusted.
We use it for \emph{selective prediction}~\cite{geifman2017selective}: the judge rules only where a predictor of its errors is confident, and abstains elsewhere (\cref{fig:supp-recusal}).
The unit of abstention is a pair of responses to one image and question; a verdict is wrong when it ranks the true
response below the false one or ties them under the $3\sigma$ rule. Probes are fitted on \crossexam-dev, predictors on
\crossexam-train, and \crossexam-test is split by source group into calibration and test halves. Seven judges are read:
Qwen2.5-VL, Flex-VL, PJ-Flex, Qwen3-VL-T, LLaVA-OV, InternVL3.5 and Gemma-3.

\para{Features and baselines.} Per input, the internal predictor reads what a deployed judge has at hand: the read-out
logit at the verdict position ($\vpos_1$ for a rationale-first judge); read-out logits at every response position, max-,
min- and mean-pooled, since the claim span is unknown at deployment; the image-conditional likelihood gain of the
response; the change of the verdict when the attention from the verdict position, or from every position after the
instruction, to the image is cut; and the entropy of the verdict. A pair takes each feature on both sides and their
difference (27 columns) in an L2 logistic regression, fitted on train to the judge's own errors. The output-level
baselines are the margin and the score entropy (alone and together), verbalized confidence, self-consistency over two
paraphrases, LAGER~\cite{lai2025lager} with uniform layer weights, the margin of a second judge, and the bias-direction
projection of~\cite{xu2026unfairjudge}.

\begin{figure*}[tb]
  \centering
  \includegraphics[width=\textwidth]{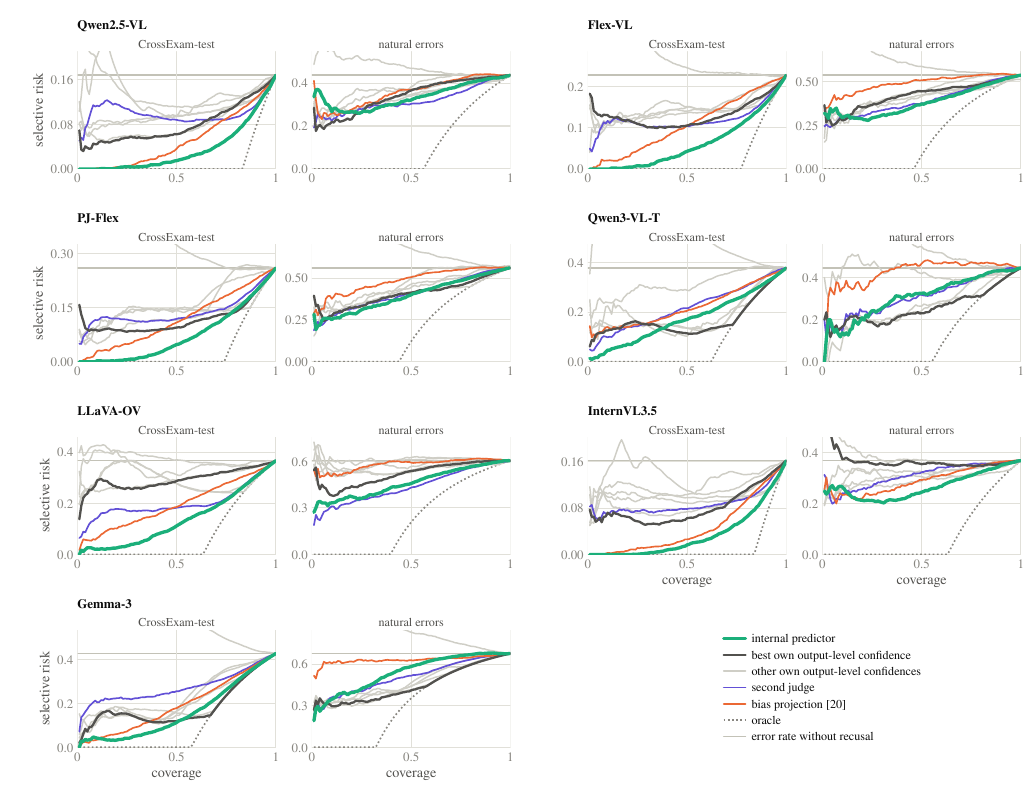}
  \caption{\textbf{Risk--coverage of every predictor of a verdict error, for the seven judges.}
  Group-weighted selective risk of the most confident pairs against their coverage, on \crossexam-test and on the pooled natural errors (VL-RewardBench and MLLM-as-a-Judge pairs, a shift from the training fit): the internal predictor, the judge's best own output-level confidence (dark), its other own output-level confidences (light), a second judge and the bias projection of~\cite{xu2026unfairjudge}; dotted, the oracle; gray, the error rate without recusal. Self-consistency of a rationale-first judge is drawn on its paraphrase subset.}
  \label{fig:supp-risk}
\end{figure*}

\para{Prediction.} The internal predictor separates wrong from right verdicts on test with AUROC 0.80 to 0.88 on every
judge and beats the best output-level baseline on six of seven, by 1.4 to 15.5 points (\cref{tab:app-i-predict}), and
the bias projection on all seven; \cref{fig:supp-risk} shows the risk--coverage curves of every predictor. On
Qwen3-VL-T and Gemma-3, whose errors are mostly ties, the margin comes first or close, because it is zero on a tie and a
tie counts as an error. Refitted 200 times on error labels permuted within source groups, it is matched by no
permutation on six judges and by 2 on Qwen3-VL-T.

\begin{table}[t]
\centering\footnotesize
\setlength{\tabcolsep}{3pt}
\resizebox{\ifdim\width>\columnwidth\columnwidth\else\width\fi}{!}{%
\begin{tabular}{@{}lcclccc@{}}
\toprule
Judge & Internal & $+$margin & Best output-level & Internal $-$ best & Internal adds & Early \\
\midrule
Qwen2.5-VL & $0.874$\,{\scriptsize$[0.863,0.884]$} & $0.875$ & margin+entropy $0.719$ & $+0.155$\,{\scriptsize$[+0.141,+0.169]$} & $+0.085$ & -- \\
Flex-VL & $0.855$\,{\scriptsize$[0.844,0.865]$} & $0.855$ & second judge $0.737$ & $+0.118$\,{\scriptsize$[+0.104,+0.133]$} & $+0.119$ & $0.787$ \\
PJ-Flex & $0.855$\,{\scriptsize$[0.845,0.866]$} & $0.856$ & LAGER $0.757$ & $+0.098$\,{\scriptsize$[+0.084,+0.112]$} & $+0.135$ & $0.804$ \\
Qwen3-VL-T & $0.803$\,{\scriptsize$[0.790,0.815]$} & $0.842$ & margin $0.823$ & $-0.020$\,{\scriptsize$[-0.038,-0.002]$} & $+0.047$ & $0.715$ \\
LLaVA-OV & $0.861$\,{\scriptsize$[0.851,0.870]$} & $0.862$ & second judge $0.782$ & $+0.079$\,{\scriptsize$[+0.069,+0.089]$} & $+0.143$ & -- \\
InternVL3.5 & $0.859$\,{\scriptsize$[0.848,0.871]$} & $0.864$ & margin+entropy $0.712$ & $+0.147$\,{\scriptsize$[+0.135,+0.159]$} & $+0.096$ & -- \\
Gemma-3 & $0.880$\,{\scriptsize$[0.870,0.889]$} & $0.897$ & margin $0.866$ & $+0.014$\,{\scriptsize$[+0.004,+0.023]$} & $+0.070$ & -- \\
\bottomrule
\end{tabular}
}
\caption{\textbf{Predicting verdict errors} on \crossexam-test (AUROC over pairs, 95\% intervals over source groups).
Internal: the predictor on internal signals; $+$margin: with the judge's margin added. Best output-level: the best of
the judge's output-level baselines and a second judge, chosen on test by its own AUROC, which favors the baseline.
Internal adds: AUROC of internal plus metadata (response lengths, the two scores, the category) minus metadata alone;
every interval is above zero. Early: from the prompt pass alone, before the rationale.}
\label{tab:app-i-predict}
\end{table}

\para{Risk control.} A predictor accepts a verdict when its confidence exceeds $\lambda$; the source group is the unit of
exchangeability, and the threshold is set on the calibration half of the test split. Conformal risk
control~\cite{angelopoulos2024crc} picks $\hat\lambda$ so that the expected accepted-and-wrong rate of a new
exchangeable group is at most $\alpha$ (\cref{eq:app-crc}). This is a joint risk: among the verdicts it accepts, the
error rate is about the bound divided by the coverage, 11--18\% at $\alpha=0.10$. Learn-then-Test~\cite{angelopoulos2021ltt}
bounds that rate itself: it tests the selective risk on a grid of coverages, on one pair per calibration group, with
fixed-sequence binomial tests at $\delta=0.1$, so that at $\alpha=0.10$ the rate is at most 10\% with probability
0.9. Over 500 halvings of the 1{,}819 source groups, the mean realized rate exceeds $\alpha$ by at most 0.0003
(0.69 standard errors) over seven judges, 15 predictors and four values of $\alpha$ (\cref{fig:supp-recusal}b); for the
internal predictor it is 0.0988 to 0.0996 at $\alpha=0.10$ (\cref{tab:app-i-risk}). At that level the internal
predictor keeps 54 to 91\% of the verdicts, more than the best output-level confidence in five of the seven judges
(two of them in \cref{fig:supp-recusal}a, all seven in \cref{fig:supp-risk}), and Learn-then-Test certifies 10 to 86\%,
where output-level confidences certify at most 10\%.

\begin{table}[t]
\centering\footnotesize
\setlength{\tabcolsep}{3pt}
\resizebox{\ifdim\width>\columnwidth\columnwidth\else\width\fi}{!}{%
\begin{tabular}{@{}lccccc@{}}
\toprule
& \multicolumn{3}{c}{In distribution (\crossexam-test)} & \multicolumn{2}{c}{Natural errors (shift)} \\
\cmidrule(lr){2-4}\cmidrule(lr){5-6}
Judge & Realized & CRC coverage & LTT coverage & Realized (cov.) & In target (cov.) \\
\midrule
Qwen2.5-VL & $0.0990$ & $0.902$ / $0.820$ & $0.847$ / $0.099$ & $0.337$ ($0.824$) & $0.099$ ($0.343$) \\
Flex-VL & $0.0995$ & $0.810$ / $0.728$ & $0.687$ / $0.000$ & $0.222$ ($0.568$) & $0.100$ ($0.320$) \\
PJ-Flex & $0.0996$ & $0.764$ / $0.746$ & $0.628$ / $0.004$ & $0.196$ ($0.494$) & $0.099$ ($0.301$) \\
Qwen3-VL-T & $0.0990$ & $0.542$ / $0.687$ & $0.104$ / $0.002$ & $0.059$ ($0.247$) & $0.094$ ($0.334$) \\
LLaVA-OV & $0.0988$ & $0.617$ / $0.368$ & $0.185$ / $0.000$ & $0.125$ ($0.321$) & $0.099$ ($0.270$) \\
InternVL3.5 & $0.0988$ & $0.907$ / $0.831$ & $0.856$ / $0.034$ & $0.233$ ($0.749$) & $0.097$ ($0.432$) \\
Gemma-3 & $0.0990$ & $0.603$ / $0.670$ & $0.098$ / $0.007$ & $0.086$ ($0.216$) & $0.097$ ($0.236$) \\
\bottomrule
\end{tabular}
}
\caption{\textbf{Risk control at $\alpha=0.10$.} In distribution: means over 500 halvings of the 1{,}819 source groups
of \crossexam-test into calibration and test. Realized: the accepted-and-wrong rate of conformal risk control (CRC)
with the internal predictor. Coverage: share of verdicts kept, internal / the judge's best own output-level baseline;
LTT certifies a selective risk of at most $\alpha$ with probability $0.9$. Natural errors: VL-RewardBench and
MLLM-as-a-Judge pooled, at thresholds calibrated on the pooled synthetic sets (realized rate and coverage), and beside
it the same controller calibrated inside the target.}
\label{tab:app-i-risk}
\end{table}

\para{Early recusal.} A rationale-first judge can recuse itself before it writes: from the prompt pass alone, before
the rationale, the error of the verdict not yet written is predicted with an AUROC of 0.72--0.80 (0.787 for Flex-VL, 0.804
for PJ-Flex and 0.715 for Qwen3-VL-T), 0.05 to 0.09 below the predictor after the rationale and, on the Flex judges, above
every output-level baseline. At $\alpha=0.10$ it keeps 74, 72 and 44\% of the verdicts and leaves 26, 29 and 60\%
of the rationale tokens ungenerated.

\para{Shifts.} The guarantee holds for exchangeable data: under shift the realized risk is
reported against $\alpha$, without a guarantee. Against the judge's own output-level baselines the internal predictor is
better, indistinguishable or worse on 2/14/12 held-out VisMin categories, 8/19/8 held-out benchmarks and 2/3/2 pooled
natural-error targets, with AUROC 0.63 to 0.71 on the natural errors: there it no longer leads the output-level
confidences. At $\alpha=0.10$, with thresholds calibrated on the constructed sets, the realized rate exceeds $\alpha$ on
5 of 28 category targets, 14 of 35 benchmark targets and 5 of 7 natural-error targets, up to 0.337 (0.38 on
VL-RewardBench alone; \cref{fig:supp-recusal}b). Calibrated inside the target, the same controller holds 0.094 to 0.100:
calibration data must come from the distribution of deployment.

\begin{figure*}[tb]
  \centering
  \includegraphics[width=\textwidth]{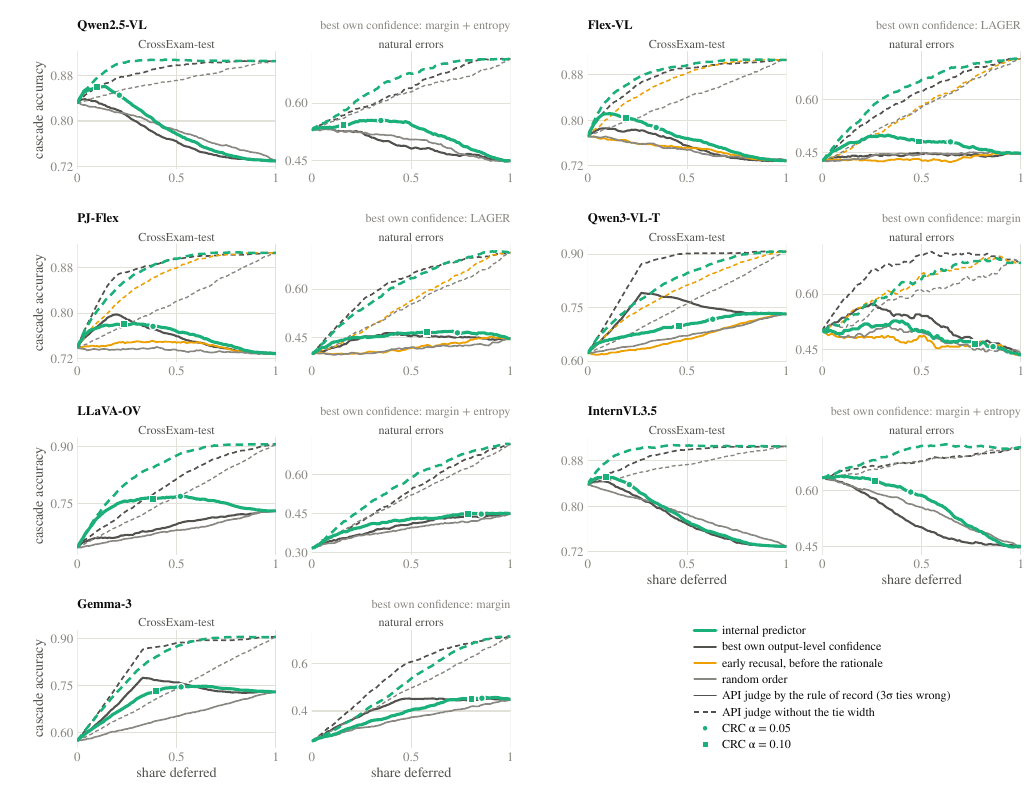}
  \caption{\textbf{The cascade to an API judge, for the seven judges.}
  Group-weighted accuracy against the share of pairs deferred to the API judge, the least confident first, by the internal predictor, the judge's best own output-level confidence (named above), early recusal before the rationale (rationale-first judges) and a random order, on \crossexam-test and on the pooled natural errors. Solid: the API judge read by the shared tie rule (a tie within $3\sigma$ counts as wrong); dashed: without the tie width. Markers: the mean operating points of the internal predictor at the conformal thresholds of $\alpha=0.05$ (circle) and $0.10$ (square), on natural errors those of \crossexam-test applied under shift.}
  \label{fig:supp-cascade}
\end{figure*}

\para{The cascade.} A judge keeps the pairs it accepts and defers the others to the API judge, whose stored verdict
replaces its own. By the shared tie rule the API judge is less accurate on \crossexam-test than four of the seven judges;
without the tie width it is more accurate than all of them (\cref{fig:supp-cascade}). Either way the cascade beats both
ends for six of seven judges, and on Qwen3-VL-T it reaches the API judge (\cref{tab:app-i-cascade}). At its best
deferral rate it reaches 0.861 for Qwen2.5-VL with 14\% of the pairs deferred, against 0.832 for Qwen2.5-VL alone and 0.730 for
the API judge alone (\cref{fig:supp-recusal}c); without the tie rule the API judge is the stronger one (0.905), and the cascade
reaches 0.876 with the 10\% of pairs recused at $\alpha=0.10$ deferred. At the threshold of $\alpha=0.10$ it beats
the judge alone for all seven ($+1.3$ to $+15.7$ points) and the API judge alone for five, for at most \$0.05 per
1{,}000 pairs. Deferral by the internal predictor beats a random order for every judge and the judge's best own
output-level baseline for four; on the tie-heavy judges the margin defers ties first, which the API judge separates.
Deferring before the rationale saves 26 to 60\% of the generated tokens at a cost of 3.3 to 4.1 points at a fifth
deferred. On the pooled natural errors the thresholds of \crossexam-test exceed $\alpha=0.10$ on 4 of 7 judges, up to
0.364.

\begin{table}[t]
\centering\footnotesize
\setlength{\tabcolsep}{3pt}
\resizebox{\ifdim\width>\columnwidth\columnwidth\else\width\fi}{!}{%
\begin{tabular}{@{}lccccccc@{}}
\toprule
& & & \multicolumn{3}{c}{At the CRC threshold, $\alpha=0.10$} & \multicolumn{2}{c}{Peak (3$\sigma$ ties)} \\
\cmidrule(lr){4-6}\cmidrule(lr){7-8}
Judge & Alone & API alone & Deferred & Cascade & \$/1k pairs & Accuracy & Deferred \\
\midrule
Qwen2.5-VL & $0.832$ & $0.730$ / $0.905$ & $0.098$ & $0.860$ / $0.876$ & $0.0105$ & $0.861$ & $0.14$ \\
Flex-VL & $0.772$ & $0.729$ / $0.905$ & $0.190$ & $0.804$ / $0.861$ & $0.0204$ & $0.812$ & $0.11$ \\
PJ-Flex & $0.740$ & $0.729$ / $0.905$ & $0.236$ & $0.781$ / $0.855$ & $0.0253$ & $0.782$ & $0.28$ \\
Qwen3-VL-T & $0.622$ & $0.732$ / $0.907$ & $0.458$ & $0.698$ / $0.835$ & $0.0491$ & \multicolumn{2}{c}{reaches the API judge} \\
LLaVA-OV & $0.633$ & $0.730$ / $0.905$ & $0.383$ & $0.762$ / $0.845$ & $0.0410$ & $0.769$ & $0.52$ \\
InternVL3.5 & $0.838$ & $0.730$ / $0.905$ & $0.093$ & $0.851$ / $0.877$ & $0.0099$ & $0.852$ & $0.08$ \\
Gemma-3 & $0.574$ & $0.730$ / $0.905$ & $0.397$ & $0.731$ / $0.842$ & $0.0426$ & $0.748$ & $0.65$ \\
\bottomrule
\end{tabular}
}
\caption{\textbf{Cascade to the API judge} on \crossexam-test (group-weighted pair accuracy, means over the 500
halvings). The judge keeps the pairs it accepts and defers the rest, least confident first by the internal predictor.
Two readings of the API judge: margins below $3\sigma$ count as wrong (the rule applied to every judge) / no tie
width. \$/1k pairs: API cost of the deferrals per 1{,}000 pairs (deferring every pair costs \$0.107). Peak: the
highest cascade accuracy over all deferral rates and where it is reached.}
\label{tab:app-i-cascade}
\end{table}

\end{document}